\documentclass[10pt,twocolumn,letterpaper]{article}

\usepackage[pagenumbers]{cvpr}      %

\usepackage{subcaption}

\usepackage{amsmath}
\usepackage{amssymb}
\usepackage{pifont} %

\usepackage{booktabs}
\usepackage{multirow}
\usepackage{makecell}

\usepackage{algorithm}
\usepackage{algpseudocode}

\usepackage{enumitem}
\usepackage[margin=1in]{geometry}

\usepackage{url}
\usepackage{graphicx}
\usepackage[export]{adjustbox}

\usepackage{cuted}
\usepackage{currfile}
\usepackage{caption}
\usepackage{dblfloatfix}

\newcommand{\qualw}{0.228\textwidth}
\newcommand{\qualh}{0.132\textwidth}

\usepackage{float}

\definecolor{cvprblue}{rgb}{0.21,0.49,0.74}
\usepackage[breaklinks,colorlinks,allcolors=cvprblue]{hyperref}

\def\confName{CVPR}
\def\confYear{2027}

\title{Robust Open Vocabulary Anomaly Segmentation Across Domain and Semantic Shifts}

\author{Klara Reichard$^{1,2,3}$ \quad
Nikolas Brasch$^{1,2}$ \quad
Nassir Navab$^{1,2}$ \quad
Federico Tombari$^{1,2,4}$\\[3pt]
$^1$ Technical University of Munich \quad
$^2$ Munich Center for Machine Learning\\
$^3$ BMW Group \quad $^4$ Google}

\begin{document}
\maketitle
\begin{abstract}
The ability to instantaneously adapt out-of-distribution segmentation models to entirely new domains at inference time remains a critical bottleneck for robust computer vision. Current state-of-the-art methods require extensive retraining when deployed in distinct settings and struggle significantly with domain generalization, particularly under class-specific subpopulation shifts (such as encountering dirt roads instead of paved highways). To overcome this, we propose an open-vocabulary anomaly segmentation framework designed explicitly for zero-shot domain adaptation. By preserving the broad CLIP~\cite{CLIP} semantic space during out-of-distribution (OOD) training, our unconstrained representation allows the model to perform zero-shot anomaly segmentation in radically different environments, including transitioning from autonomous driving to indoor scenes, simply by dynamically switching the target class vocabulary at inference time. Furthermore, because this approach prevents feature overfitting to the training region, it simultaneously guarantees strong domain generalization, maintaining high robustness to geographic distribution changes and localized per-class appearance shifts.

\end{abstract}

\begin{figure}[t]
    \centering
    \includegraphics[width=\columnwidth]{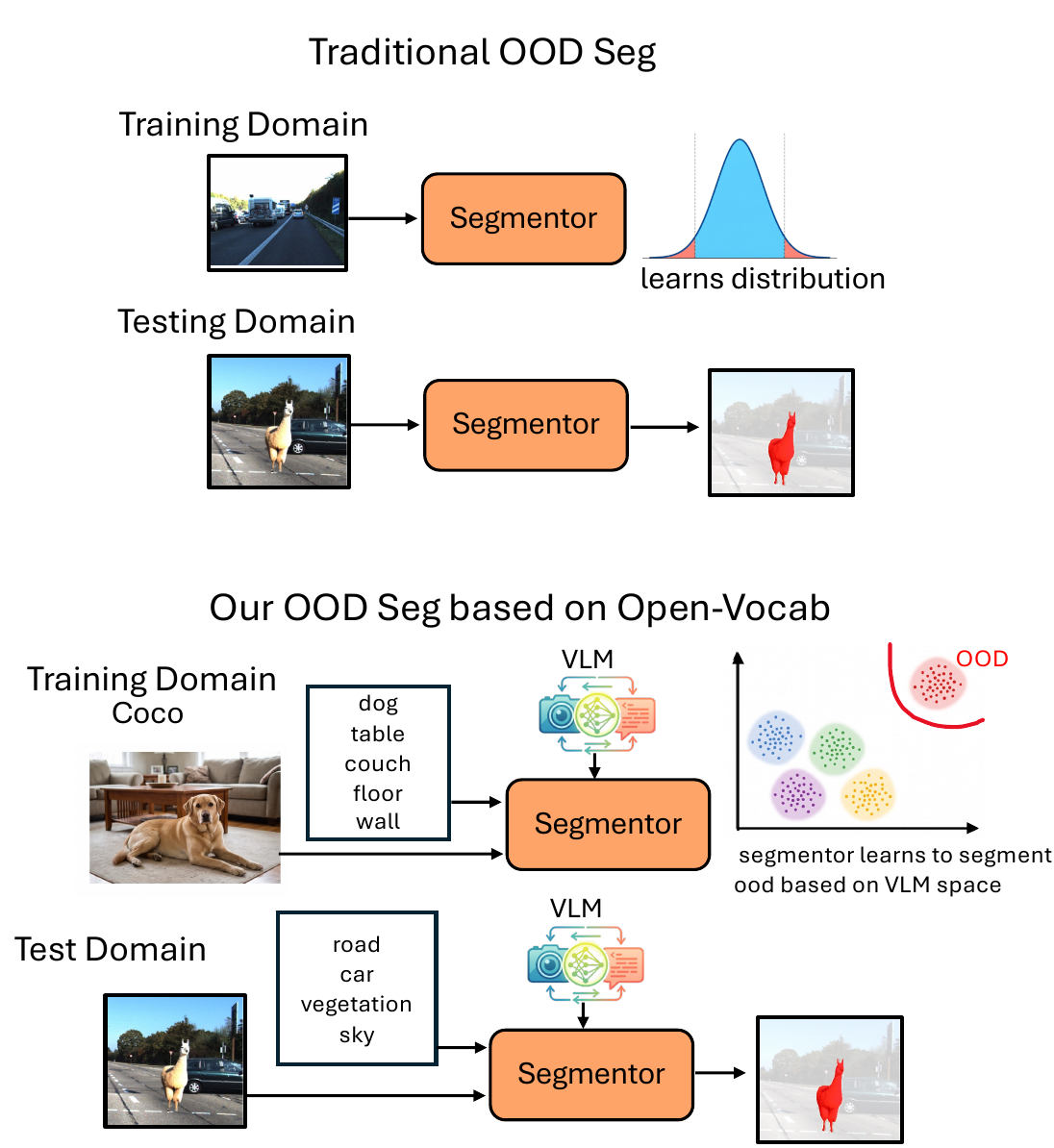}
    \caption{\textbf{Overview of our vision-language-based OOD segmentation approach compared to traditional methods.} While conventional OOD segmentation relies on the inlier distribution learned in the training domain, our approach uses a vision-language model to provide domain-specific open vocabularies to the segmentation model. By exploiting the shared vision-language feature space, our method identifies OOD objects across different domains and semantic contexts. }
    \label{fig:teaser2}
\end{figure}

\section{Introduction}

Autonomous cars and mobile robots rarely operate in a single, static domain. Real-world deployment requires immense versatility, as a vehicle or delivery robot might navigate a well-marked urban street, transition to an unstructured dirt road, and eventually enter an indoor parking garage or warehouse. Closed-set semantic segmentation is a foundational task for scene understanding in these environments. However, standard methods fail when encountering unexpected objects, such as stray animals on a highway or an out-of-place forklift in an indoor corridor. While anomaly segmentation methods like Rba~\cite{Rba} identify these unexpected obstacles, they are typically designed for controlled conditions and struggle to adapt to severe environmental and textural variations, known as covariate shifts.

Standard anomaly segmentation methods struggle to safely distinguish between harmless environmental shifts (e.g. changing from asphalt to dirt, or a rainy street vs. a dry street) and true semantic anomalies. Gao et al.~\cite{detectorgeneral} were the first to point out this limitation. They address it by training on images with synthetically generated covariate shifts, exposing the model to a broader range of environmental variations. This represents an important step towards improving the robustness of anomaly segmentation under diverse environmental conditions. However, we observe in our experiments that their 'Generalize or Detect' approach still struggles when encountering unfamiliar environments. For example, assuming a vehicle trained to operate in Europe, when deployed in a new geographic region might encounter palms or cacti instead of typical European plants. Our results on Mapillary~\cite{mapillary} demonstrate that generalizing to such unfamiliar environments remains challenging, particularly when segmenting previously unseen anomalies. Consequently, distinguishing between unfamiliar but harmless environmental content and genuine semantic anomalies remains an open challenge.

Open-vocabulary segmentation models like CAT-Seg~\cite{CAT-Seg}, SAN~\cite{SAN} and OV-COAST~\cite{OV-COAST} offer a natural solution to this problem. Because their backbones are pre-trained on diverse, internet-scale data, their latent spaces inherently understand a vast amount of environments (from outdoor roads to indoor rooms), and can segment nearly every object. However, adapting these methods for anomaly segmentation introduces a critical tug-of-war between domain-specific performance and open-vocabulary generalization. In driving scenarios, anomalies are exceptionally rare and visually tiny compared to vast backgrounds like roads or skies. Forcing a network to reliably prioritize and flag these rare out-of-distribution objects requires aggressive fine-tuning on highly imbalanced data. This fine-tuning can hurt the semantic space of the VLM backbone and can lead to catastrophic forgetting. 

To break this trade-off, we propose a novel \emph{Decoupled Energy Optimization} strategy. The details of this strategy are described in Section~\ref{ch:method}, Subsection~\ref{subsec:decoupled}. Rather than fine-tuning the entire network, we structurally decouple the gradient flow of the anomaly objective from the representation backbone. We apply a log-sum-exp energy loss specifically targeting the void classes. By isolating these aggressive, pixel-balanced gradients to the segmentation head via a stop-gradient mechanism, we force the head to learn strict boundaries for anomalies without altering the frozen language-vision space of the backbone. Anchored in an open-vocabulary semantic space rather than a restricted anomaly distribution, our model establishes a robust separation between in-distribution classes and out-of-distribution anomalies (see Fig.~\ref{fig:teaser2}). This allows our method to reliably isolate unexpected objects while naturally accommodating arbitrary inference vocabularies.

Our experiments show that this decoupled approach effectively handles severe distribution shifts. 
We show that our model maintains robust performance on domain shifted driving scenarios, such as moving from Cityscapes~\cite{Cityscapes} to Mapillary~\cite{mapillary} dirt roads, without triggering the false positives typical of standard detectors. More importantly, when tested with semantically distant OOD objects pasted into the scene and evaluated on generalized benchmarks like ADE-OOD~\cite{ADEOOD}, our method excels where former anomaly segmentation approaches struggle. We achieve competitive performance without requiring fine-tuning or target-domain retraining. Our core contribution points are:
\begin{itemize}
    \item We propose a novel training strategy that adapts open vocabulary segmentation models for anomaly segmentation. By isolating a pixel-balanced log-sum-exp loss within the segmentation head and training on unconstrained background (void) data, we maximize uncertainty for unknown objects without distorting the foundational CLIP latent space or triggering catastrophic forgetting.
    
    \item We demonstrate that our framework is a versatile and robust anomaly segmentor that supports dynamic inference vocabularies without retraining. A single, zero-shot model achieves state-of-the-art performance across diverse environments, from unconstrained indoor/outdoor scenes (ADE-OOD) to complex driving domains (RoadAnomaly), maintaining robustness even under severe covariate shifts.
    
    \item We establish a comprehensive evaluation protocol to explicitly separate inlier distribution shifts from true object novelty. This evaluation protocol combines in-distribution covariate shifts (e.g., adverse weather, dirt roads) with semantically distant OOD objects.
\end{itemize}
\section{Related Work}
\paragraph{Anomaly Segmentation}
Anomaly segmentation in autonomous driving addresses the challenge of detecting pixels that do not belong to any known class, often corresponding to out-of-distribution (OOD) objects, which is critical for safety.
SML \cite{SML} identifies anomalies by flagging pixels with unusually low standardized logits from a segmentation network. DenseHybrid \cite{DenseHybrid} improves on this by combining generative modeling with a discriminative branch, enhancing robustness in complex scenes. FlowCLAS~\cite{FlowCLAS} uses DINO~\cite{DINO} visual embeddings and a normalizing flow network to compute per-pixel likelihoods, optionally enhanced with contrastive learning. More recent mask-based approaches include Mask2Anomaly~\cite{Mask2Anomaly}, which leverages Mask2Former~\cite{Mask2Former} with global mask attention and contrastive learning to robustly separate anomalies from known classes, and Maskomaly \cite{Maskomaly}, which also uses Mask2Former but relies on softmax logits for simpler anomaly detection. Finally, UNO \cite{UNO} decouples negative samples from the no-object class, proposing a k+2 classifier for unsupervised novel object detection. 
\paragraph{Domain Generalization in Semantic Segmentation}
As categorized by Schwonberg et al.~\cite{survey} there are methods based on \textit{Input-} and \textit{Feature-Augmentation} as well as methods based on finetuning to a new domain with domain invariant Vision Language Features.
Methods like PASTA~\cite{PASTA} and AdaIN~\cite{AdaIn} modify the input space. PASTA uses a Fast-Fourier-Transform followed by augmentations in the amplitude space while AdaIN applies different styles to content images using their mean and variance. 
Similarly, SHADE~\cite{SHADE} achieves domain generalization by using AdaIN-like style transformations to synthesize diverse visual styles and enforcing consistency regularization to learn invariant representations. Differently than AdaIn it uses regularization in feature space. 
Rein~\cite{Rein} uses frozen CLIP features and a reduced amount of fine-tuned parameters to fine-tune to segmentation in the autonomous driving domain. 
\paragraph{Anomaly Segmentation Under Domain Shift}
Anomaly segmentation under domain shift represents a relatively new research direction. Prior work such as ATTA~\cite{ATTA} applies test time domain adaptation to enhance performance in this setting. Traditional anomaly segmentation approaches struggle when encountering covariate domain shifts. Gao et al.~\cite{detectorgeneral} highlight this limitation and formally demonstrate it through evaluations on datasets like ACDC-POC~\cite{ACDCPOC}. To address domain shifts, they leverage diffusion models to generate training images that undergo simultaneous style transformations and incorporate synthesized anomaly objects sampled from the ADE~\cite{ade} dataset. Their designed loss function encourages feature consistency for background pixels across original and style shifted images while forcing anomaly pixels to diverge. Nevertheless, adapting to synthetically generated shifts does not cover the diversity of covariate shifts encountered in real-world deployments, such as changes in geographical location, vegetation, or road appearance. Moreover, segmenting semantically novel OOD objects remains challenging when these objects are not adequately represented by the synthesized anomaly distribution. In this work, we address both challenges and investigate how open-vocabulary semantic representations can enable robust anomaly segmentation across previously unseen environments and OOD objects.
\paragraph{Out-Of Distribution Detection for Semantic Segmentation}
Recently, Galesso et. al~\cite{ADEOOD} have made a huge step towards more general Out-of-Distribution semantic segmentation by collecting the ADE-OOD benchmark. The benchmark uses the 150 ADE classes as inliers and collects images from ADE and OpenImages~\cite{OpenImages} validation set which contain clear outlier and inlier classes each. Moreover, they train a small MLP diffusion model on non-spatial feature vectors extracted from in-distribution data to learn the underlying feature density. It uses the directional error of the estimated score function as the anomaly score during inference. Their method performs well on ADE-OOD which consists of more general images than autonomous driving datasets like RoadAnomaly~\cite{RoadAnomaly}. But still their method is not designed to be robust against domain shifts as the diffusion model learns the statistical manifold of their source training data. 

\paragraph{Open-Vocabulary Segmentation \& Open-Vocabulary Anomaly Methods}
Open-vocabulary segmentation models provide a promising foundation for detecting semantically novel OOD objects while generalizing across domains. Methods such as OV-Seg~\cite{OV-Seg}, SAN~\cite{SAN}, and CAT-Seg~\cite{CAT-Seg} leverage pretrained vision-language models to segment classes beyond their training vocabulary and allow arbitrary vocabularies to be specified at inference time. They differ primarily in how visual and textual representations are associated: OV-Seg~\cite{OV-Seg} matches predicted masks to text embeddings using a fine-tuned CLIP~\cite{CLIP} model, CAT-Seg~\cite{CAT-Seg} establishes dense pixel-to-text similarities, and SAN~\cite{SAN} combines segment proposals with pixel-level features.

However, adapting these models to anomaly segmentation in autonomous driving remains challenging due to the severe spatial imbalance between large background regions and small anomalous objects. Standard area-weighted objectives can overlook such anomalies, while pixel-balanced optimization can interfere with the pretrained semantic representations. Recent zero-shot anomaly methods such as CLIPomaly~\cite{clipomaly} also leverage vision-language embeddings to identify unknown objects, but do not explicitly address this optimization challenge. In contrast, we investigate how to preserve the pretrained semantic space while learning to detect spatially small OOD objects under covariate domain shifts.
\label{sec:related}

\section{Method}
\label{ch:method}

\begin{figure*}[t]
    \centering
    \includegraphics[width=\textwidth]%
    {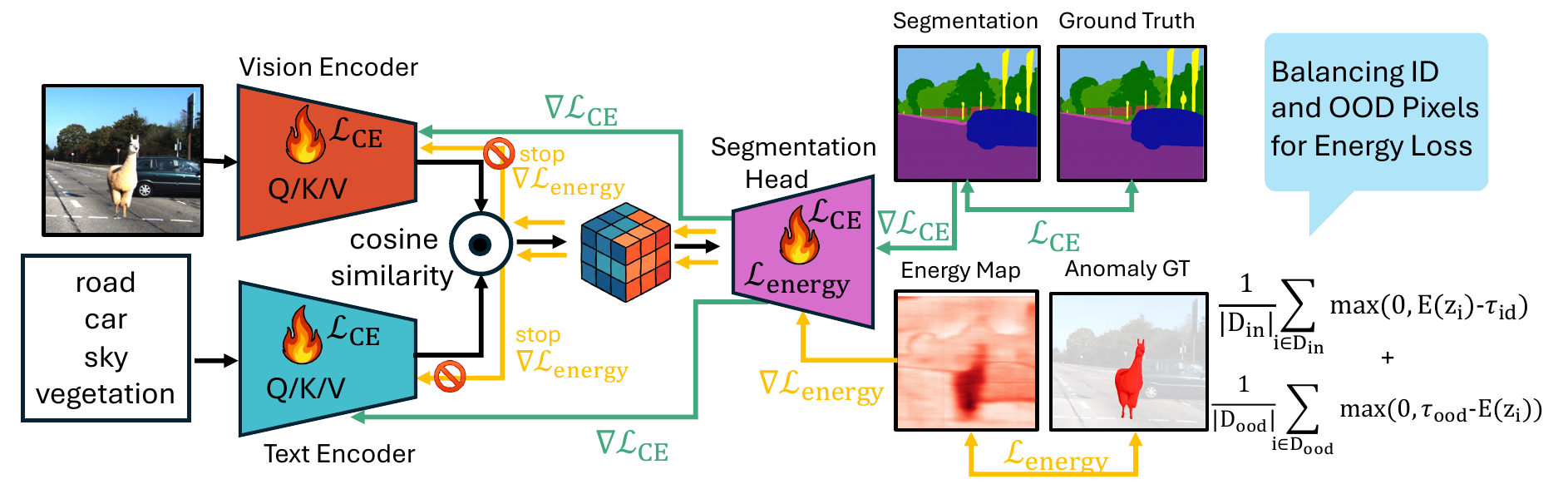}
    \caption{Overview of our Method: The gradient backpropagation of our class balanced energy loss and cross-entropy loss are shown in green and orange. Vision and Text Encoder are trainable only for the q/k/v attention layers, all other parameters are frozen. The segmentation head includes Spatial and Class Aggregation of the Cost Volume like in CAT-Seg~\cite{CAT-Seg}.} %
    \label{fig:method}
\end{figure*}
\subsection{Problem Formulation and Preliminaries}
To formulate our goal we first need to define \textit{Open Vocabulary Semantic Segmentation (OVSS)}. OVSS extends traditional semantic and instance segmentation by decoupling the model's output space from a fixed, closed set of training categories. Let \mbox{$\mathcal{T}_{\text{train}} = \{t_1, t_2, \dots, t_M\}$} denote the set of text categories available during training. Unlike closed-vocabulary models constrained strictly to $\mathcal{T}_{\text{train}}$, an open-vocabulary segmentation framework accepts an arbitrary, user-defined set of text prompts \mbox{$\mathcal{T}_{\text{test}} = \{t_1', t_2', \dots, t_N'\}$} at inference time, where $\mathcal{T}_{\text{test}}$ can include novel categories entirely unseen during the training phase. By leveraging a pretrained vision-language backbone that shares a joint embedding space between images and text, the model segments and labels objects corresponding to any arbitrary text prompt provided at test time. 

Our goal is to train an \textit{Open Vocabulary Anomaly Segmentation} method. This means our method provides an open-vocabulary semantic segmentation for $\mathcal{T}_{\text{test}}$ and additionally an anomaly score relative to $\mathcal{T}_{\text{test}}$. Note that $\mathcal{T}_{\text{test}}$ can be chosen at inference time and be completely different from $\mathcal{T}_{\text{train}}$.
To implement this framework, we adopt CAT-Seg~\cite{CAT-Seg} as our base architecture rather than mask-classification alternatives like FC-CLIP~\cite{fcclip} or SAN~\cite{SAN}. Open-vocabulary models built on mask-proposals inherently impose a learned ``objectness'' prior. They group pixels into discrete regions before classification. However, real-world anomalies, such as spilled cargo or fragmented debris, may fail to trigger valid region proposals which would cause mask-based methods to overlook them entirely. CAT-Seg on the other hand constructs a dense, pixel-wise matching cost volume directly between image features and text embeddings. It ensures that even shapeless, irregular hazards are evaluated at a dense pixel resolution. By default, CAT-Seg~\cite{CAT-Seg} is trained with a standard cross-entropy loss ($\mathcal{L}_{ce}$). This loss trains the entire model, including the CLIP~\cite{CLIP} backbone and segmentation head. Specifically within CLIP, it updates the inner attention query, key, and value layers.
\subsection{Class-Balanced Energy Optimization and the Open-Vocabulary Dilemma}
\label{subsec:class_balance}
To effectively detect anomalies without sacrificing open-vocabulary flexibility, we do not introduce an explicit ``unknown'' class embedding or rely on a statically trained anomaly adapter that would fail to dynamically update when new vocabulary $\mathcal{T}_{\text{test}}$ is introduced at inference. Instead, we derive the anomaly score directly from the existing dense matching logits.
For a pixel $i$, let $z_{i,c}$ denote the dense matching logit corresponding to text class $c \in \{1, \dots, C\}$. We define the pixel-wise free energy $E_i$ via log-sum-exp aggregation:
\begin{equation}
    E(z_i) = -\log \sum_{c=1}^{C} \exp(z_{i,c}),
    \label{eq:energy_definition}
\end{equation}
Intuitively, $E_i$ remains low when pixel $i$ strongly aligns with at least one target class in the current text vocabulary. Conversely, when encountering an out-of-distribution hazard, all classification logits $z_{i,c}$ remain uniformly low, producing high energy values.
When adapting energy-based outlier exposure to dense prediction, standard anomaly segmentation methods (e.g., PEBAL~\cite{PEBAL}) aggregate the anomaly objective globally across all valid pixels using standard unconstrained global sums or averages. This imbalance between the inlier classes and the anomaly class is acceptable in domains, where visual features are exclusively tuned to a fixed set of classes. But extending them to Open-Vocabulary Vision-Language Models (VLMs) leads to poor performance on fine-grained driving benchmarks such as ACDC-POC~\cite{ACDCPOC}. Because VLM features are dominated by coarse semantic text-alignments, rare, anomalous objects which occupy less than $1\%$ of the image are semantically overshadowed and completely ignored by a global loss like it is used in PEBAL. 

A natural remedy to this oversight is to augment CAT-Seg's $\mathcal{L}_{ce}$ with a class-balanced energy-shaping Log-Sum-Exp (LSE) loss, computing the mean energy separately for inliers and anomalies to force equal optimization pressure:

\begin{equation}
\begin{split}
    \mathcal{L}_{\text{energy}} = &\frac{1}{|\mathcal{D}_{\text{in}}|} \sum_{i \in \mathcal{D}_{\text{in}}} \max\left(0, E\left(z_i\right) - \tau_{\text{id}}\right) \\
    &+ \frac{\lambda_{\text{ood}}}{|\mathcal{D}_{\text{ood}}|} \sum_{j \in \mathcal{D}_{\text{ood}}} \max\left(0, \tau_{\text{ood}} - E\left(z_j\right)\right),
\end{split}
\label{eq:decoupled_energy_loss}
\end{equation}
Note that by default $\mathcal{L}_{\text{energy}}$ like $\mathcal{L}_{ce}$ backpropagates through the entire network, updating the CLIP~\cite{CLIP} backbone's attention layers alongside the segmentation head.

While this class-balancing successfully forces the model to detect fine-grained driving anomalies, applying aggressive class-balanced optimization directly to CLIP introduces another problem. Because CLIP relies on a delicate, globally-aligned text-image feature space, upscaling the gradients of rare OOD pixels via class-balancing can hurt their latent representations. This can lead to catastrophic forgetting of general zero-shot concepts.
\subsection{Decoupled Gradient Routing}
\label{subsec:decoupled}
To resolve this trade-off, we introduce Decoupled Energy Optimization. Rather than choosing between feature collapse and limited adaptation, we structurally decouple the gradient flow of the energy objective from the CLIP backbone. Figure~\ref{fig:method} shows the detailed gradient flow of $\mathcal{L}_{\text{energy}}$ through our model.

 Because our energy loss utilizes an aggressive class-balanced formulation, we stop the $\mathcal{L}_{\text{energy}}$ gradient exclusively for the CLIP~\cite{CLIP} vision and text encoder to protect it from harsh gradients. Therefore, our full loss function is defined as: %

\begin{equation}
    \mathcal{L}_{total} = \mathcal{L}_{ce} + \lambda_{energy} \mathcal{L}_{energy}
    \label{loss_function}
\end{equation}

where the energy loss $\mathcal{L}_{energy}$ is strictly decoupled from the CLIP backbone.

\subsection{Inference and Anomaly Scoring}
At test time, given a new, arbitrary user-defined vocabulary $\mathcal{T}_{\text{test}}$, the model computes the dense matching logits $z_{i,c}$ for all $c \in \mathcal{T}_{\text{test}}$. The anomaly score for each pixel $i$ is directly computed as its free energy $E(z_{i})$ (Eq.~\ref{eq:energy_definition}). Because the segmentation head was optimized to output low energy for semantically matched pixels and high energy for OOD regions, $E(z_{i})$ serves as a robust, vocabulary-agnostic anomaly score.

\subsection{Training Data}
Previous anomaly segmentation architectures, such as PEBAL~\cite{PEBAL}, are typically trained on a combination of a road dataset (e.g., Cityscapes~\cite{Cityscapes}, BDD100K~\cite{BDDAnomaly}) and artificially pasted out-of-distribution (OOD) objects from external datasets such as COCO~\cite{Coco}. Some works, such as UNO~\cite{UNO} or 'Detect or Generalize'~\cite{detectorgeneral}, utilize generative models to synthesize OOD data or generate full images. 

However, for our open-vocabulary method, it is crucial to train on a dataset with highly diverse semantic inlier categories and naturally occurring, unconstrained OOD regions. For these reasons, we train on COCO-Stuff~\cite{Coco} and treat its 171 annotated classes as the known vocabulary $\mathcal{T}_{\text{train}}$ (defining the inlier pixel set $\mathcal{D}_{\text{in}}$). Similarly, we utilize its naturally unannotated ``void'' regions as diverse OOD objects (defining the outlier pixel set $\mathcal{D}_{\text{ood}}$). This provides the semantic diversity required to train our model without relying on artificial pasting pipelines or generative data.

\section{Experiments}
\label{ch:results}
In this section we show the effectiveness of our approach across several challenging benchmarks. Specifically, we show that our method:
\begin{itemize}
    \item achieves state-of-the-art results on ADE-OOD~\cite{ADEOOD} benchmark and competitive performance on anomaly datasets for autonomous driving, like SMIYC-AnomalyTrack~\cite{SMIYC}, SMIYC-ObstacleTrack~\cite{SMIYC} and RoadAnomaly~\cite{RoadAnomaly}.
    \item maintains the same open-vocabulary segmentation performance compared to leaving out the Energy loss on common benchmarks like ADE20k~\cite{ade}, PascalContext~\cite{pc} and Pascal-VOC~\cite{voc}.
    \item performs well under domain-shift and OOD objects which are far from the OOD training distribution in contrast to previous methods.
\end{itemize}
Moreover, we conduct extensive ablation studies to verify our design choices. %

\subsection{Experimental Settings}
\textbf{Datasets}

Common anomaly segmentation benchmarks for autonomous driving include RoadAnomaly19~\cite{RoadAnomaly}, as well as the SMIYC AnomalyTrack and ObstacleTrack~\cite{SMIYC}. ACDC-POC~\cite{ACDCPOC} is a relatively new benchmark designed to test anomaly segmentation under severe weather shifts like fog, snow and rain. %
ADE-OOD~\cite{ADEOOD} is a recently introduced benchmark consisting of 111 images sourced from the ADE20K and OpenImages~\cite{OpenImages} validation sets. It utilizes the standard 150 ADE20K categories as in-distribution classes, while featuring a wide variety of indoor and outdoor OOD objects (e.g., kites, pizza cutters). 

To complement established anomaly segmentation benchmarks such as RoadAnomaly19 and SMIYC~\cite{SMIYC}, which evaluate anomaly detection in real-world driving scenarios, we introduce Mapillary-POC to explicitly investigate the interplay between background covariate shift and semantic novelty. In contrast to conventional urban driving datasets such as Cityscapes~\cite{Cityscapes}, Mapillary~\cite{mapillary} contains substantially different environments, including rural roads, unusual terrain, and dirt roads. By injecting objects with controlled semantic familiarity into these environments, we can investigate anomaly detection under substantial background distribution shifts while distinguishing between seen and unseen OOD categories.

To create the benchmark we collected 40 highly challenging images from the Mapillary platform, specifically targeting atypical backgrounds such as dirt roads and diverse global vegetation. Using these images as a base, we generated Mapillary-POC via the Placing Objects in Context (POC) pipeline~\cite{poc}, combining a Stable Diffusion inpainting model with open-vocabulary segmentation to realistically blend out-of-distribution (OOD) objects into the scenes. We additionally generate KITTI-POC from the KITTI~\cite{kitti} dataset using COCO~\cite{Coco} objects and use it as a validation dataset.

Following the synthetic anomaly injection pipeline of Driss et. al~\cite{poc}, we paste OOD objects extracted from the ADE-OOD dataset into these driving environments. To ensure a rigorous zero-shot evaluation and address potential semantic leakage from unlabeled background pixels on these datasets, we filtered our COCO-Void training set using LVIS~\cite{lvis} category annotations. Specifically, we removed any training images containing ADE-OOD test classes, ensuring the model was never explicitly trained on any of the injected target anomalies.

\noindent\textbf{Mapillary-POC (Unseen OOD):} 
This split tests the model under severe distribution shifts. It features unusual terrain and rural road structures (e.g., dirt roads) that deviate significantly from standard urban training distributions like Cityscapes. Into these shifted environments, we inject the strictly held-out ADE-OOD objects. Because these classes were explicitly filtered from our COCO-Void training set, this split evaluates true zero-shot anomaly segmentation under severe background covariate shift. Furthermore, the ADE-OOD test classes have no overlap with Coco classes so methods like UEM and 'Generalize or Detect' also have not seen them. 

\noindent\textbf{Mapillary-POC (Seen OOD):} 
To decouple covariate shift from object novelty, this split injects common objects from Coco~\cite{Coco} into the same shifted Mapillary driving environments. These objects have been seen in training by all of our tested methods. %

Together, this evaluation protocol complements established anomaly segmentation benchmarks by explicitly investigating the interaction between background covariate shift and semantic novelties.

\textbf{Metrics}
We compare anomaly segmentation quality by AUPR, false posive rate 95 (FPR or FPR95) and semantic segmentation quality mean intersection over union (mIoU). Comparisons of semantic segmentation quality in terms of mIoU are provided in the supplementary material.

\textbf{Hyperparameters}

We set \mbox{$\tau_{\text{id}} = 0.0$} and \mbox{$\tau_{\text{ood}} = 1.0$}, \mbox{$\lambda_\textit{OOD} = 0.27$} and \mbox{$\lambda_{energy} = 0.1$} in our loss function $\mathcal{L}_{\text{energy}}$. An ablation study on $\tau_{\text{id}}$ and $\tau_{\text{ood}}$ is provided in the supplementary material. We use ViT-B/16 CLIP~\cite{CLIP} as our VLM backbone, train for 80.000 iterations with a batch size of 4 as in CAT-Seg~\cite{CAT-Seg}. All other training hyper parameters are the same as in CAT-Seg~\cite{CAT-Seg}.

\subsection{Anomaly Segmentation on General Benchmarks}
To prove our method's efficacy as a universal anomaly segmentor, we evaluate it on the highly diverse ADE-OOD~\cite{ADEOOD} benchmark. Unlike driving datasets, ADE-OOD features arbitrary indoor and outdoor scenes with semantically distant OOD objects which have not been seen during training. 

As shown in Table~\ref{tab:ade_ood}, our method establishes a new state of the art on ADE-OOD, achieving an AUPR of $67.42$ and an FPR95 of just $28.71$. Notably, our method achieves this performance without using any ADE~\cite{ade} inlier data during training, demonstrating its ability to generalize to previously unseen domains without requiring domain-specific retraining. Furthermore, compared to other open-vocabulary approaches such as Clipomaly~\cite{clipomaly}, our method yields substantial improvements in both metrics, increasing AUPR from $60.03$ to $67.42$ while reducing FPR95 from $41.22$ to $28.71$. These results highlight the potential of our approach for deploying anomaly segmentation across diverse environments without requiring additional inlier data or retraining for each target domain.

\begin{table}[t]
\centering
\caption{Results on the ADE-OOD~\cite{ADEOOD} benchmark. ADE inlier indicates whether ADE was used for inlier training ($\checkmark$: yes, $\times$: no).}
\label{tab:ade_ood}
\resizebox{0.88\columnwidth}{!}{
\begin{tabular}{lc|r|r}
\toprule
Method
& \makecell{ADE \\ inlier}
& AUPR$\uparrow$
& FPR95$\downarrow$ \\
\midrule
M2A & $\checkmark$ & 18.23 & 86.53 \\
Maskomaly & $\checkmark$ & 28.23 & 82.68 \\
GMMSeg & $\checkmark$ & 47.6 & 43.5 \\
cDNP & $\checkmark$ & 62.35 & 39.20 \\
RbA & $\checkmark$ & \underline{66.82} & 82.42 \\
Diffusion~\cite{ADEOOD} & $\checkmark$ & 63.03 & \underline{36.50} \\
\midrule
Clipomaly~\cite{clipomaly} & $\times$ & 60.03 & 41.22 \\
Ours & $\times$ & \textbf{67.42} & \textbf{28.71} \\
\bottomrule
\end{tabular}
}
\end{table}

\subsection{Anomaly Segmentation on Road Benchmarks}

\begin{table*}[t]
\centering
\small
\setlength{\tabcolsep}{5pt}
\renewcommand{\arraystretch}{1.12}
\caption{Anomaly segmentation results on established benchmarks and Mapillary POC. CS Inlier Data indicates the use of Cityscapes training data. All methods were trained without exposure to OOD classes in Mapillary POC (Unseen). }
\label{tab:combined_ood_results}
\resizebox{0.9\textwidth}{!}{
\begin{tabular}{lc|cc|cc|cc|ccc|ccc}
\toprule
& & \multicolumn{2}{c|}{\textbf{RoadAnomaly19}}
& \multicolumn{2}{c|}{\textbf{SMIYC Anomaly}}
& \multicolumn{2}{c|}{\textbf{SMIYC Obstacle}}
& \multicolumn{3}{c|}{\textbf{Mapillary POC (Seen)}}
& \multicolumn{3}{c}{\textbf{Mapillary POC (Unseen)}} \\
\textbf{Method} & \textbf{CS Inlier Data}
& AUPR $\uparrow$ & FPR95 $\downarrow$
& AUPR $\uparrow$ & FPR95 $\downarrow$
& AUPR $\uparrow$ & FPR95 $\downarrow$
& AUPRC $\uparrow$ & FPR95 $\downarrow$ & AUROC $\uparrow$
& AUPRC $\uparrow$ & FPR95 $\downarrow$ & AUROC $\uparrow$ \\
\midrule

UNO~\cite{UNO}
& \checkmark
& 88.5 & 7.4
& \textbf{96.10} & \textbf{2.27}
& 93.19 & 0.16
& 82.8 & 14.8 & 98.7
& \underline{74.2} & 16.2 & 97.5 \\

AnomDiNO
& \checkmark
& -- & --
& 93.11 & 5.59
& \textbf{97.14} & \textbf{0.03}
& -- & -- & --
& -- & -- & -- \\

VL4AD
& \checkmark
& 88.9 & \underline{6.4}
& 82.5 & 82.4
& 76.4 & 0.6
& -- & -- & --
& -- & -- & -- \\

GoD~\cite{detectorgeneral}
& \checkmark
& 90.17 & 7.54
& 91.92 & 7.94
& \underline{95.29} & \underline{0.07}
& \underline{85.9} & \underline{1.0} & \underline{99.7}
& 73.6 & 5.4 & \underline{99.0} \\

UEM~\cite{UEM}
& \checkmark
& \underline{90.9} & 8.0
& \underline{95.6} & \underline{4.7}
& 94.4 & 0.10
& 83.4 & 1.4 & \underline{99.7}
& 71.7 & \textbf{2.0} & \textbf{99.5} \\

\midrule
Clipomaly
& $\times$
& 84.7 & 14.9
& 92.23 & 8.78
& -- & --
& 36.3 & 19.2 & 87.4
& 28.6 & 21.0 & 85.3 \\

\textbf{Ours}
& $\times$
& \textbf{93.58} & \textbf{2.01}
& 86.27 & 24.13
& 74.8 & 0.08
& \textbf{89.8} & \textbf{0.8} & \textbf{99.8}
& \textbf{81.7} & \underline{2.4} & \textbf{99.5} \\

\bottomrule
\end{tabular}
}
\end{table*}

Table~\ref{tab:combined_ood_results} summarizes the performance of our method across established anomaly segmentation benchmarks and our Mapillary POC benchmark.

Our method achieves state-of-the-art performance on RoadAnomaly~\cite{RoadAnomaly}. This is particularly noteworthy because, unlike all competing methods except Clipomaly~\cite{clipomaly}, our approach does not rely on Cityscapes~\cite{Cityscapes} inlier training data. On SMIYC~\cite{SMIYC}, our method achieves lower overall anomaly segmentation performance than approaches trained on Cityscapes. Nevertheless, it obtains reasonable results despite the absence of Cityscapes-based training. In particular, on the Obstacle track, its FPR95 remains below 0.1\%, although its AUPR is substantially lower than that of competing methods. This indicates that while our method can maintain a relatively low false-positive rate at high anomaly recall, its overall anomaly ranking performance remains limited on this benchmark.

\begin{figure*}[!b]
\centering
\small
\setlength{\tabcolsep}{1.5pt} %
\resizebox{0.95\linewidth}{!}{
\begin{tabular}{@{}c cccc@{}}
& \textbf{Mapillary POC} & \textbf{RoadAnomaly} & \textbf{ACDC POC} & \textbf{KITTI POC} \\
\addlinespace[4pt]

\adjustbox{valign=m}{\rotatebox{90}{\textbf{Input Image}}} &
\adjincludegraphics[width=\qualw, height=\qualh, trim=0pt 0pt 0pt {0.16\height}, clip, valign=m]{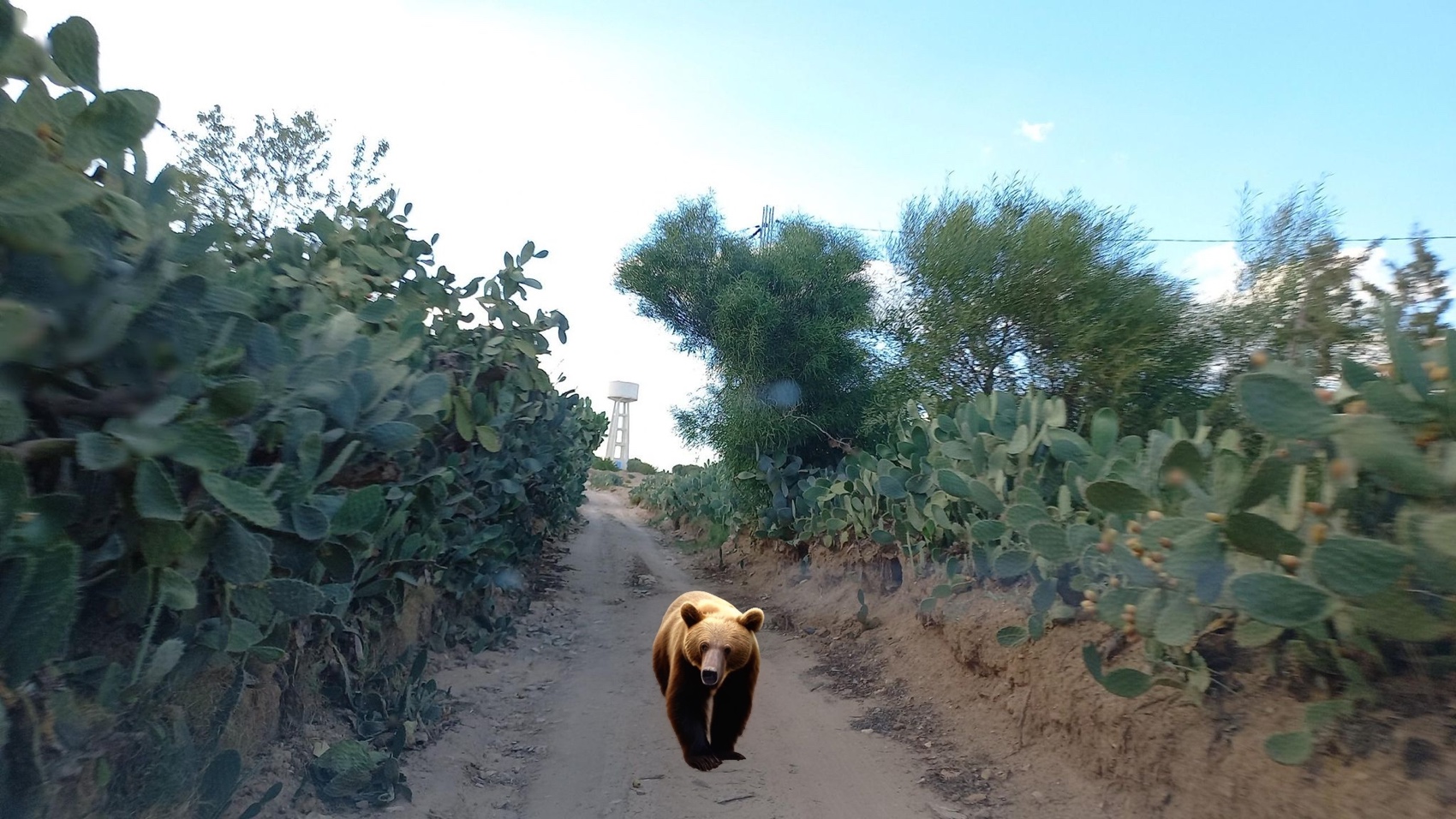} &
\adjincludegraphics[width=\qualw, height=\qualh, valign=m]{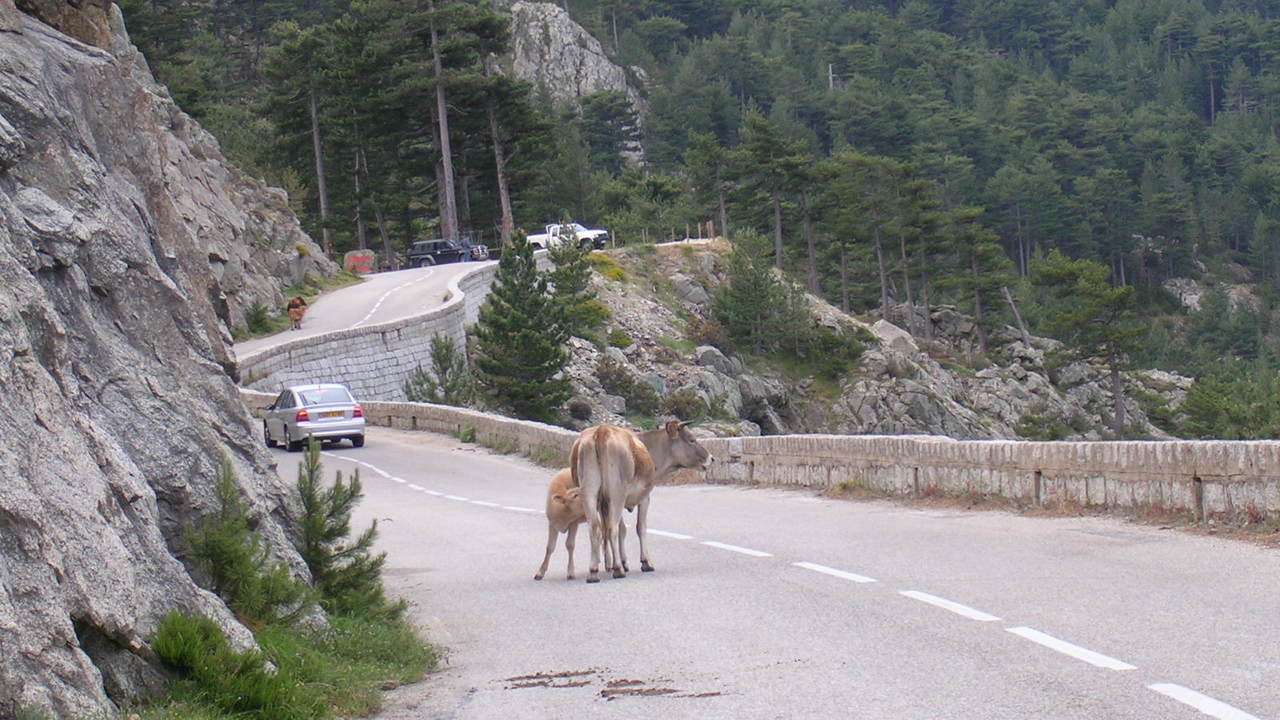} &
\adjincludegraphics[width=\qualw, height=\qualh, valign=m]{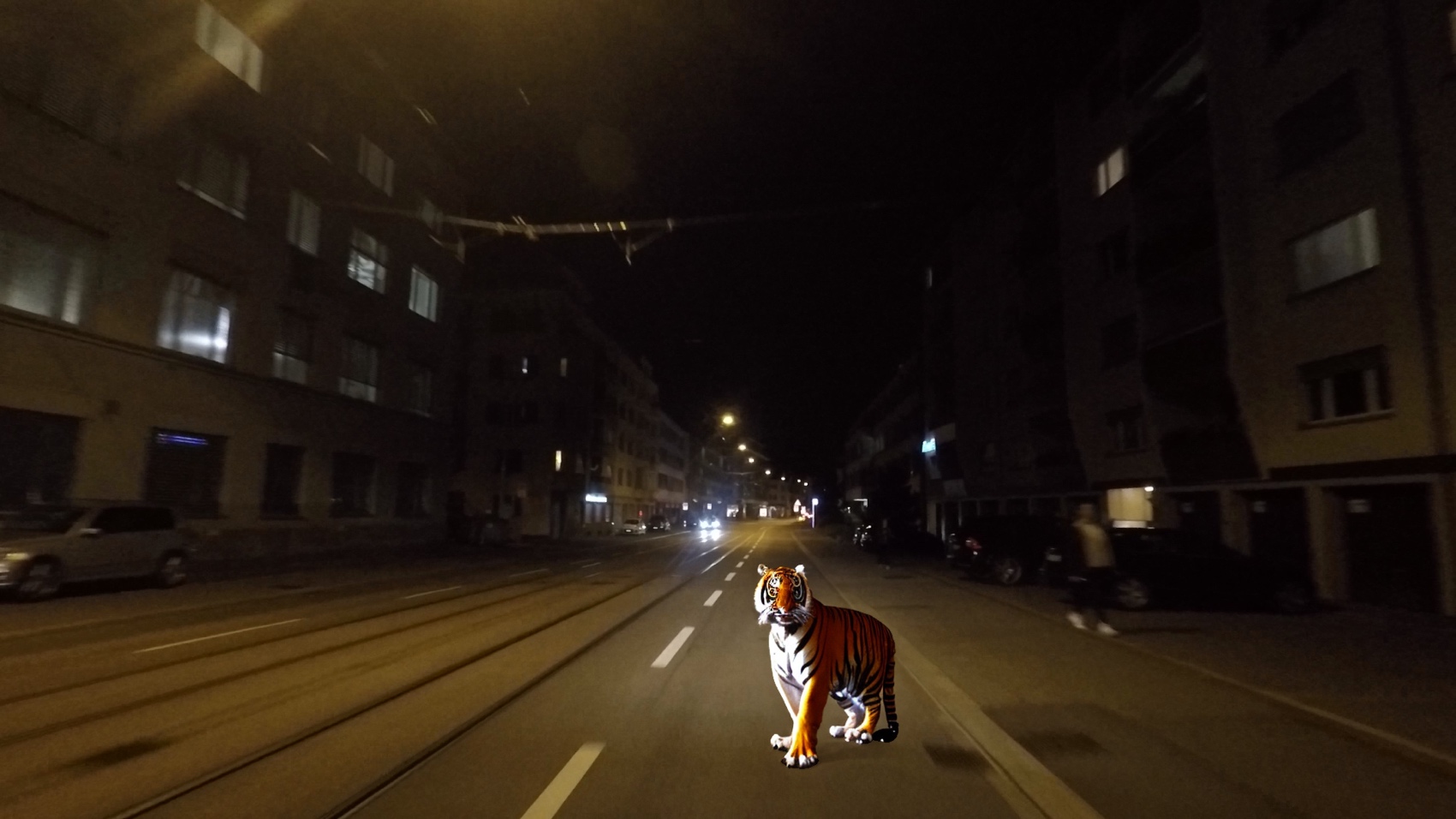} &
\adjincludegraphics[width=\qualw, height=\qualh, trim={0.24\width} 0pt {0.24\width} 0pt, clip, valign=m]{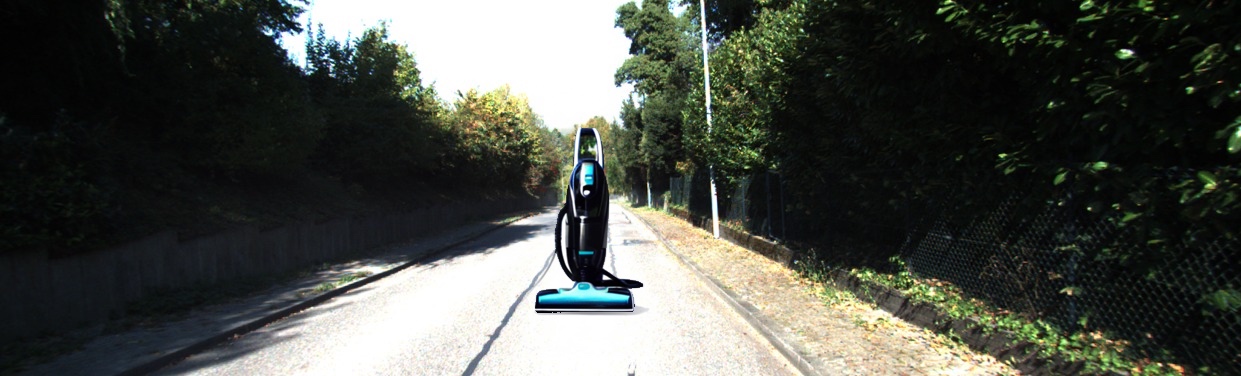} \\
\addlinespace[3pt] %

\adjustbox{valign=m}{\rotatebox{90}{\textbf{UEM}}} &
\adjincludegraphics[width=\qualw, height=\qualh, trim=0pt 0pt 0pt {0.16\height}, clip, valign=m]{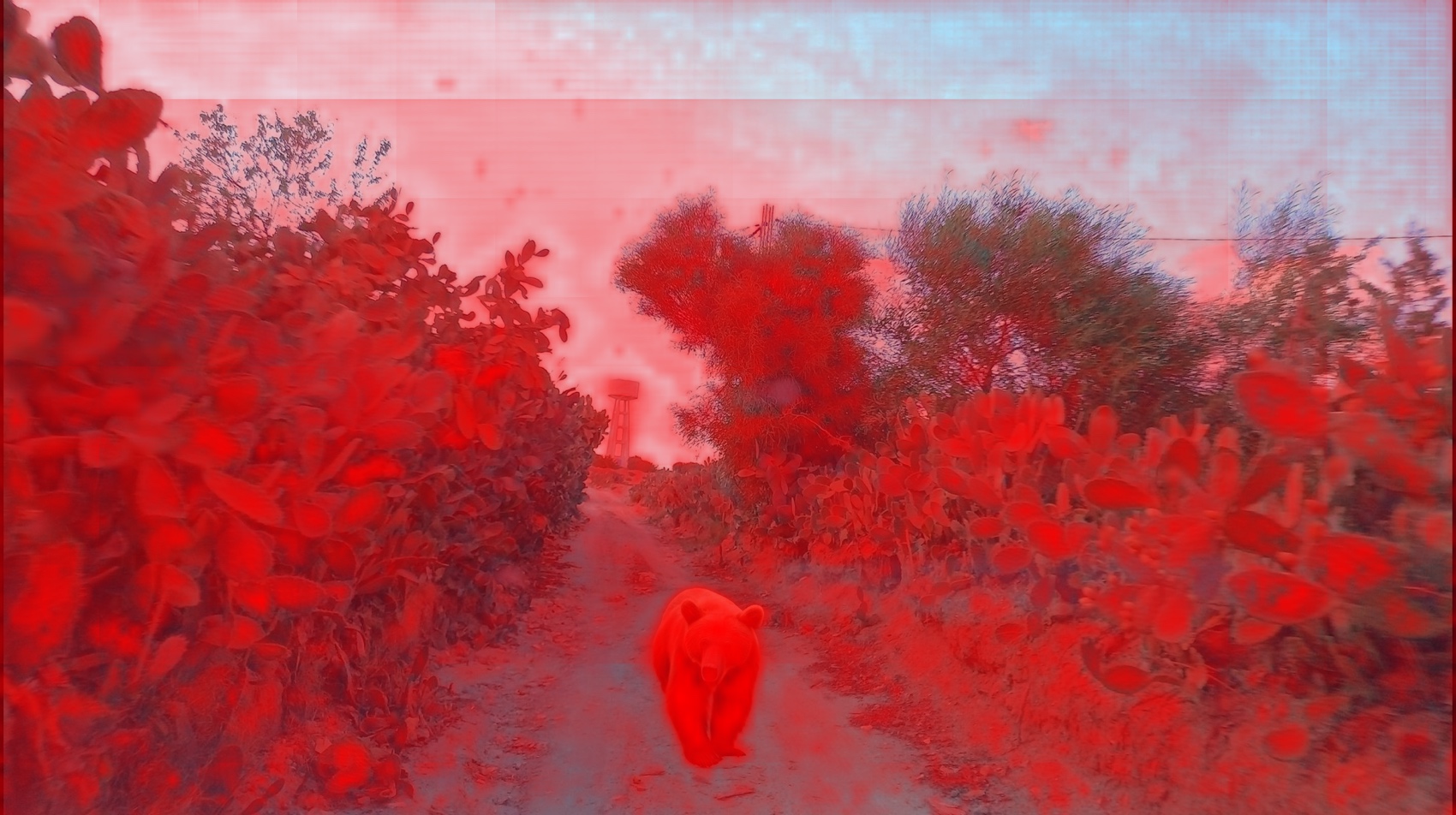} &
\adjincludegraphics[width=\qualw, height=\qualh, valign=m]{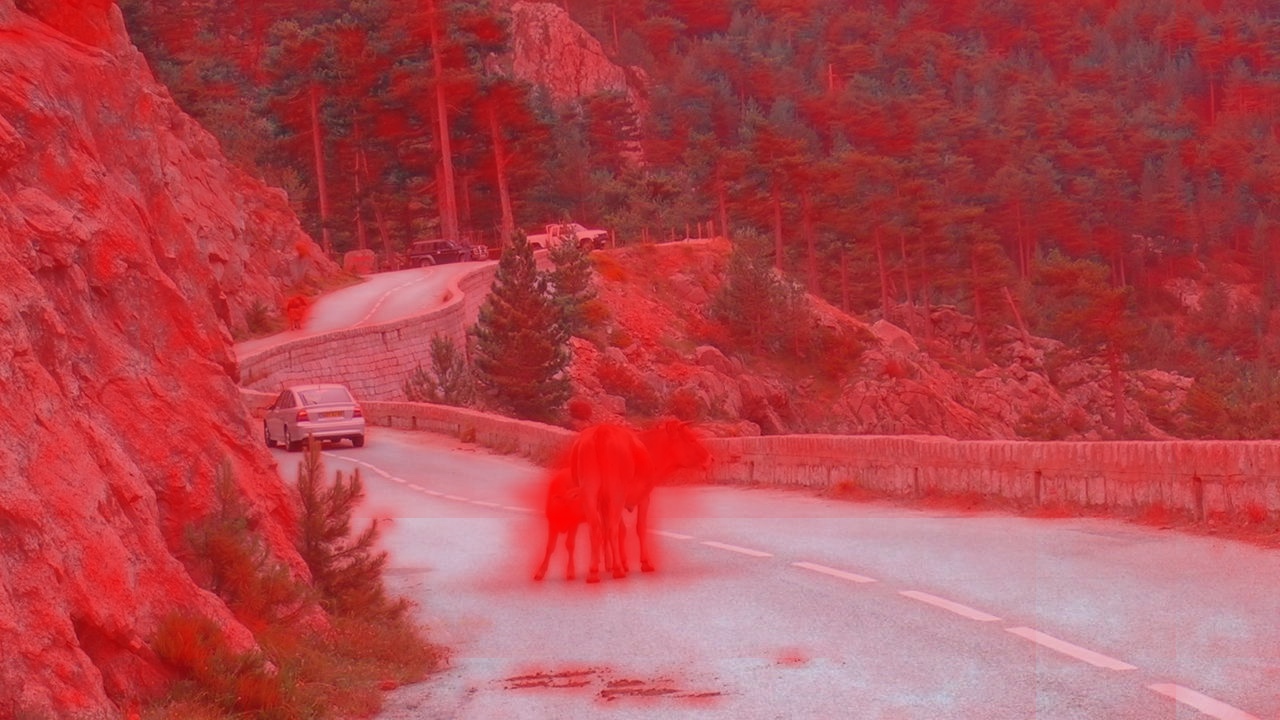} &
\adjincludegraphics[width=\qualw, height=\qualh, valign=m]{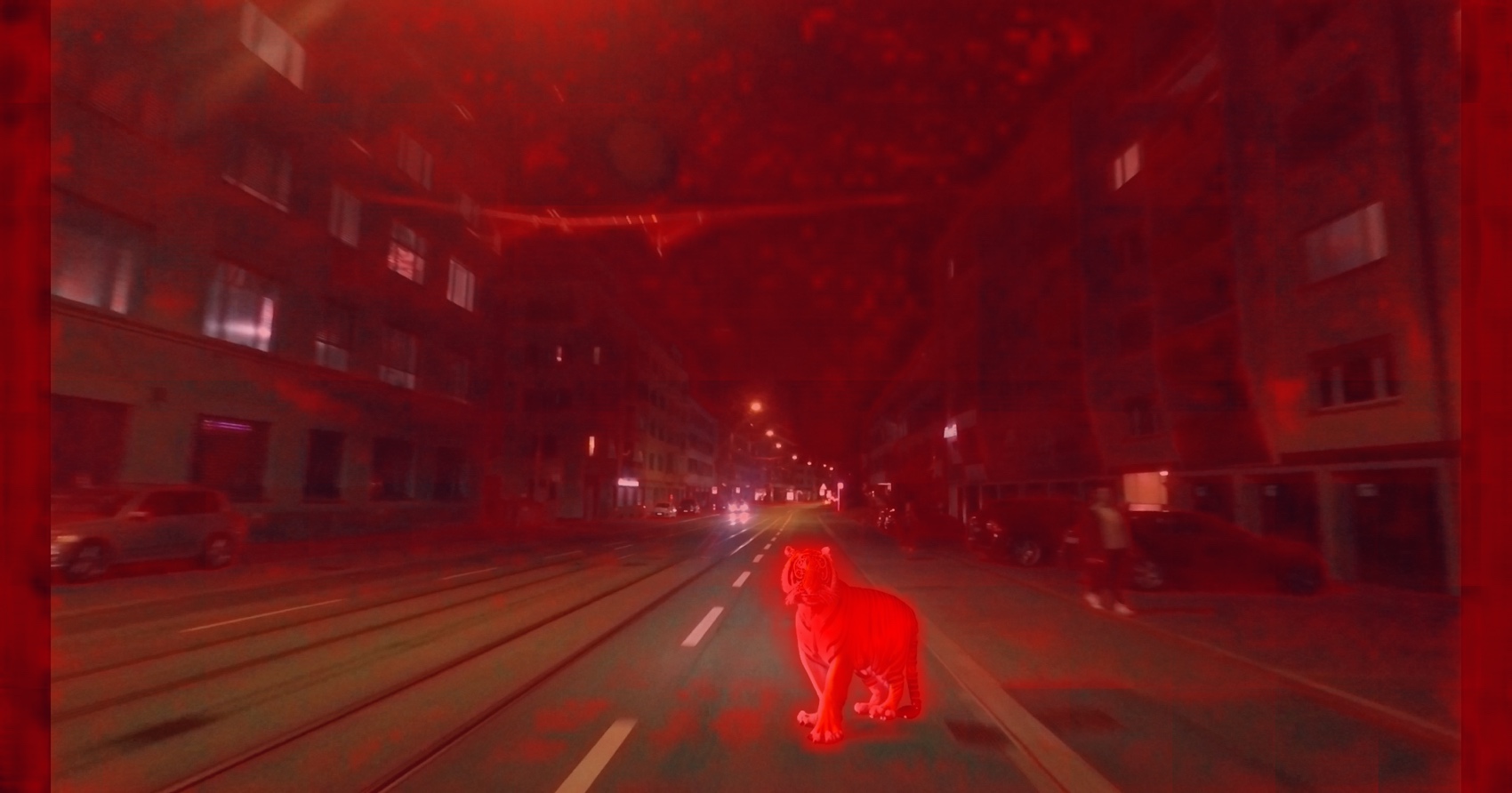} &
\adjincludegraphics[width=\qualw, height=\qualh, trim={0.24\width} 0pt {0.24\width} 0pt, clip, valign=m]{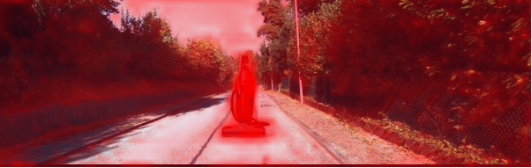} \\
\addlinespace[3pt]

\adjustbox{valign=m}{\rotatebox{90}{\textbf{Ours}}} &
\adjincludegraphics[width=\qualw, height=\qualh, trim=0pt 0pt 0pt {0.16\height}, clip, valign=m]{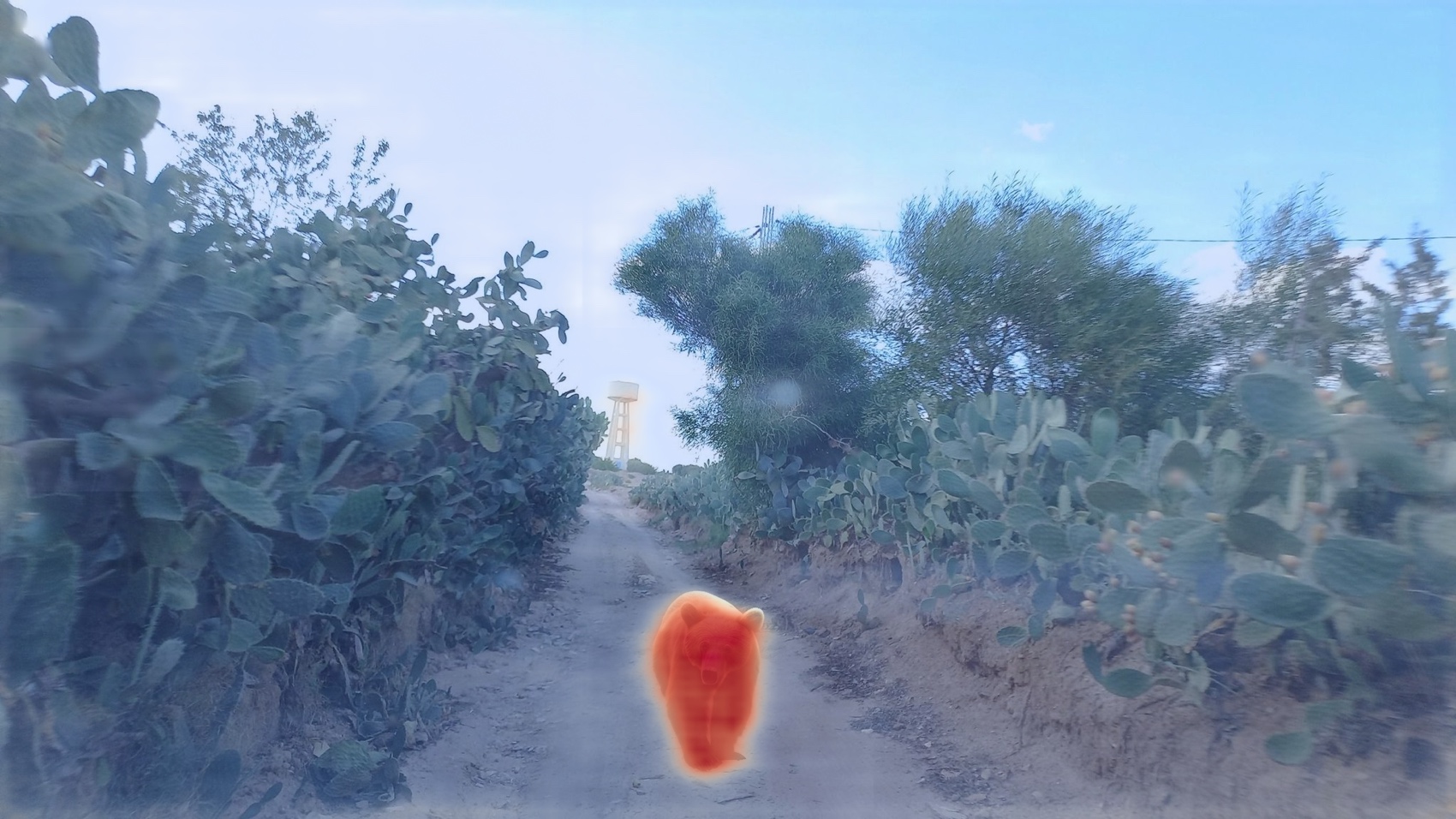} &
\adjincludegraphics[width=\qualw, height=\qualh, valign=m]{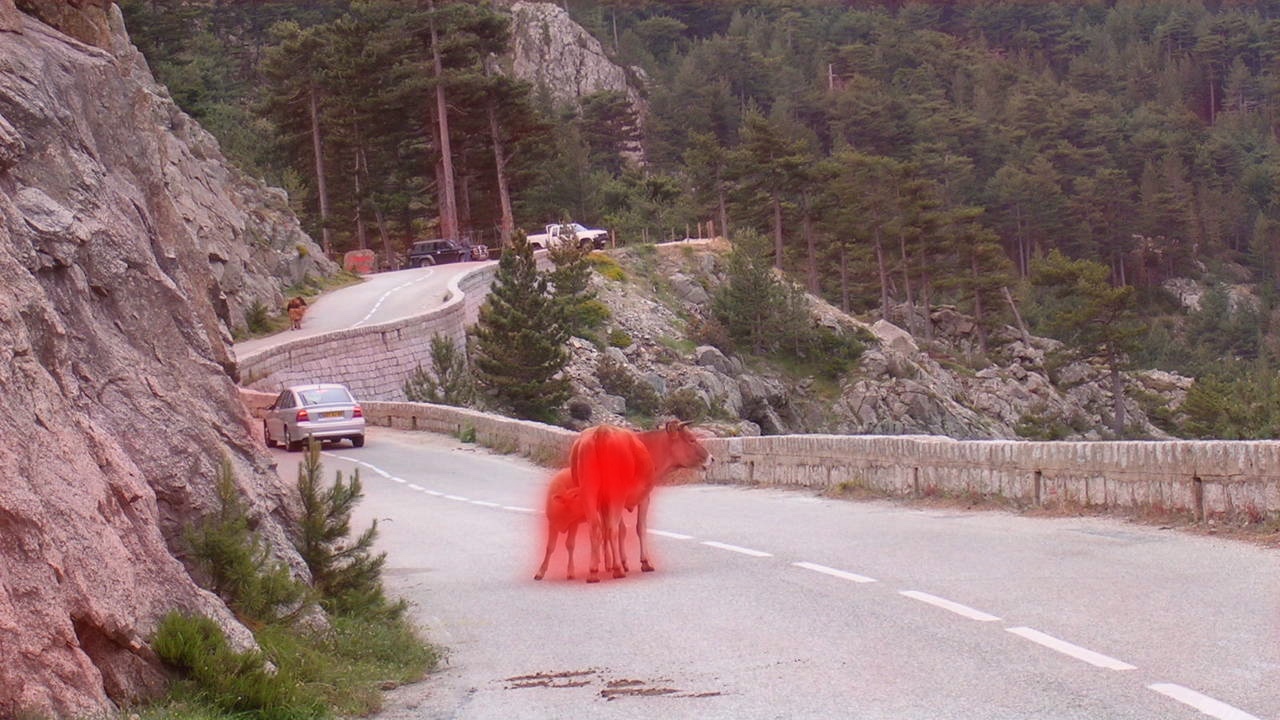} &
\adjincludegraphics[width=\qualw, height=\qualh, valign=m]{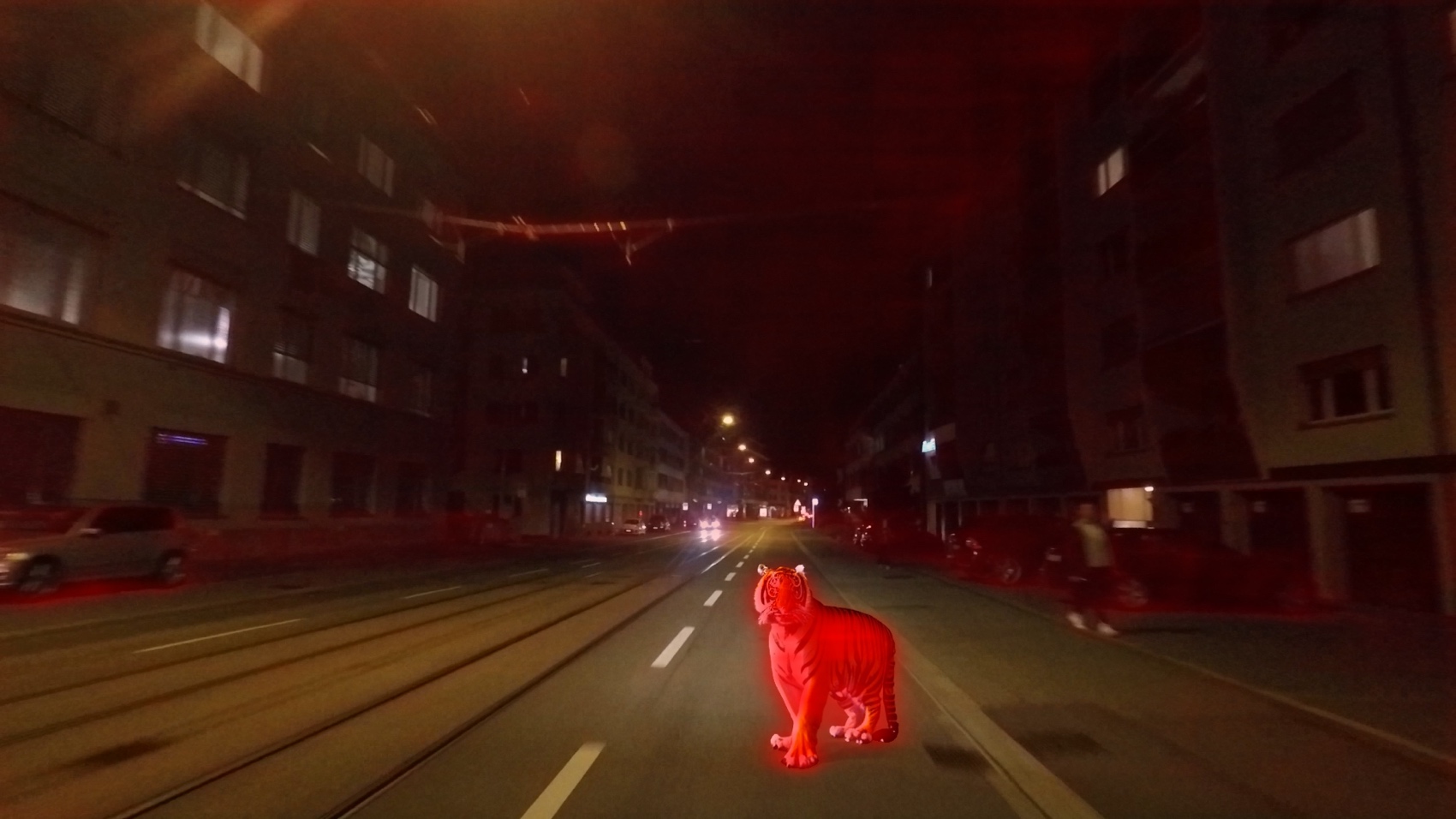} &
\adjincludegraphics[width=\qualw, height=\qualh, trim={0.24\width} 0pt {0.24\width} 0pt, clip, valign=m]{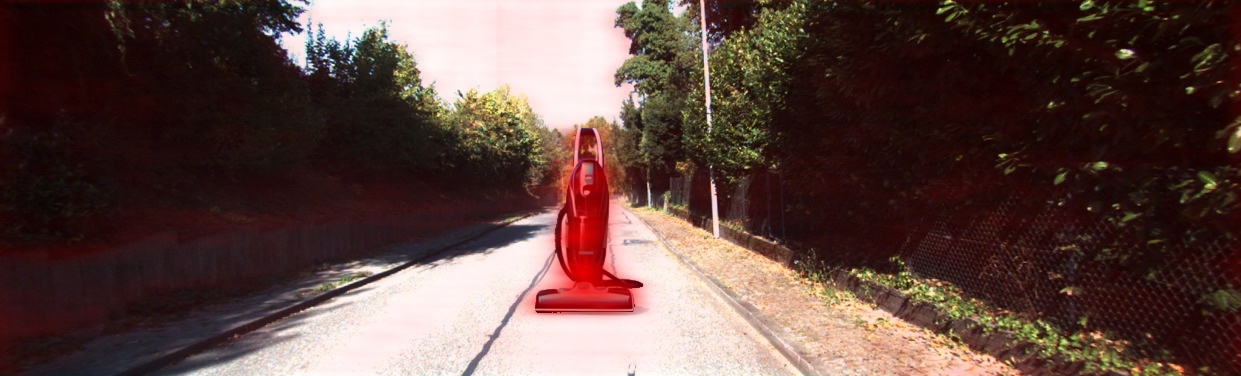} \\
\addlinespace[3pt]

\adjustbox{valign=m}{\rotatebox{90}{\textbf{GT}}} &
\adjincludegraphics[width=\qualw, height=\qualh, trim=0pt 0pt 0pt {0.16\height}, clip, valign=m]{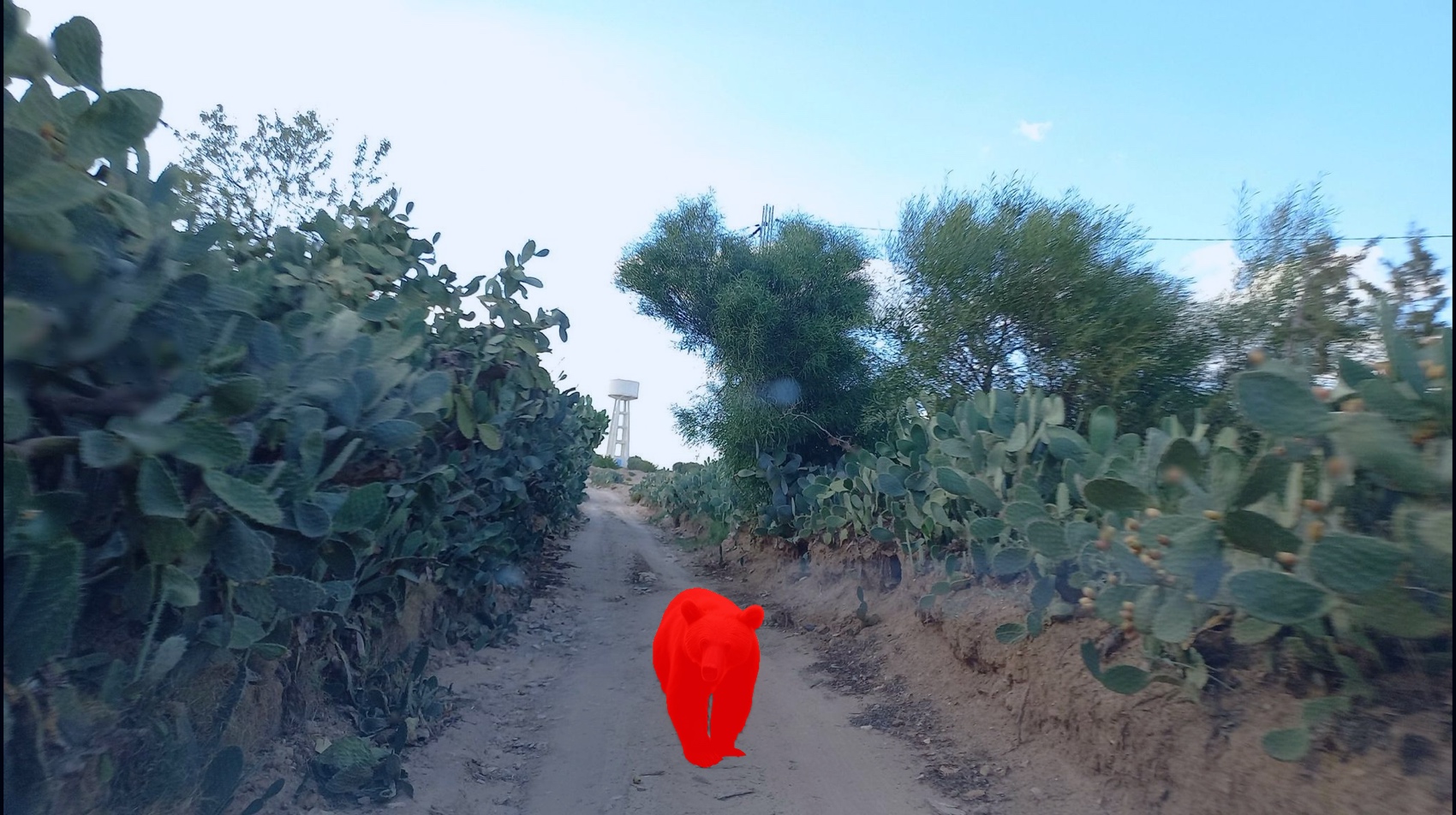} &
\adjincludegraphics[width=\qualw, height=\qualh, valign=m]{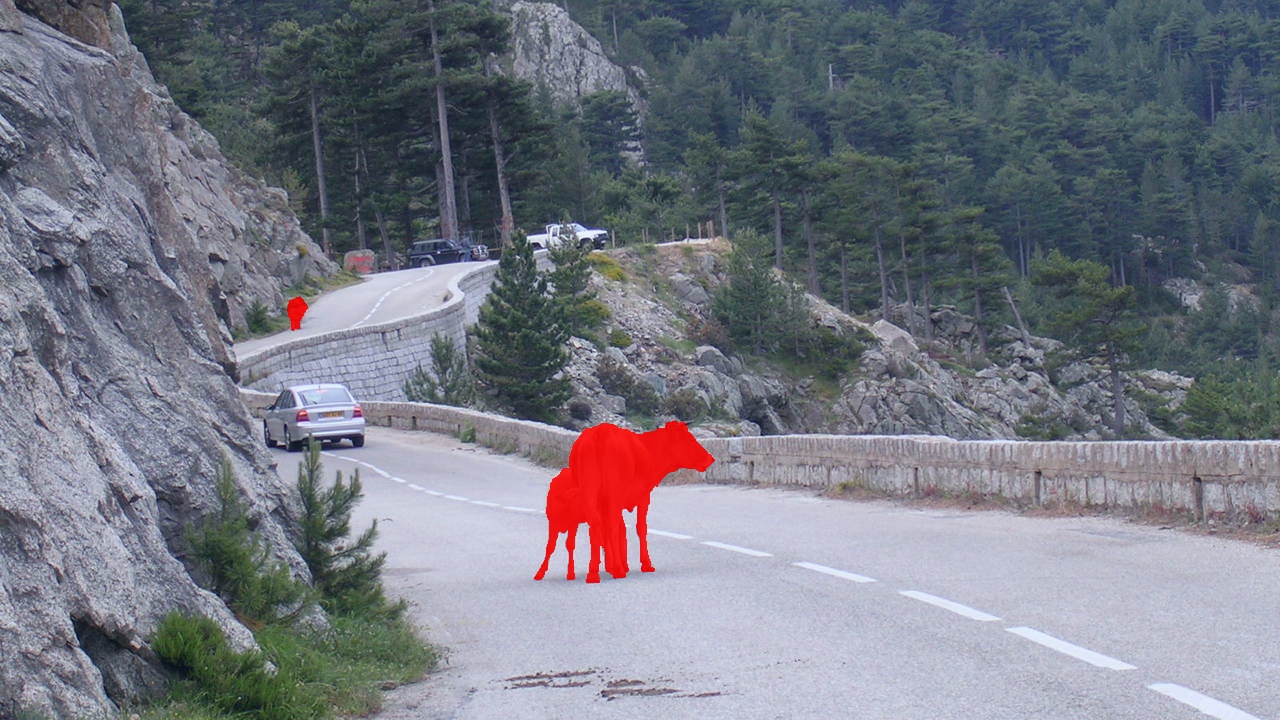} &
\adjincludegraphics[width=\qualw, height=\qualh, valign=m]{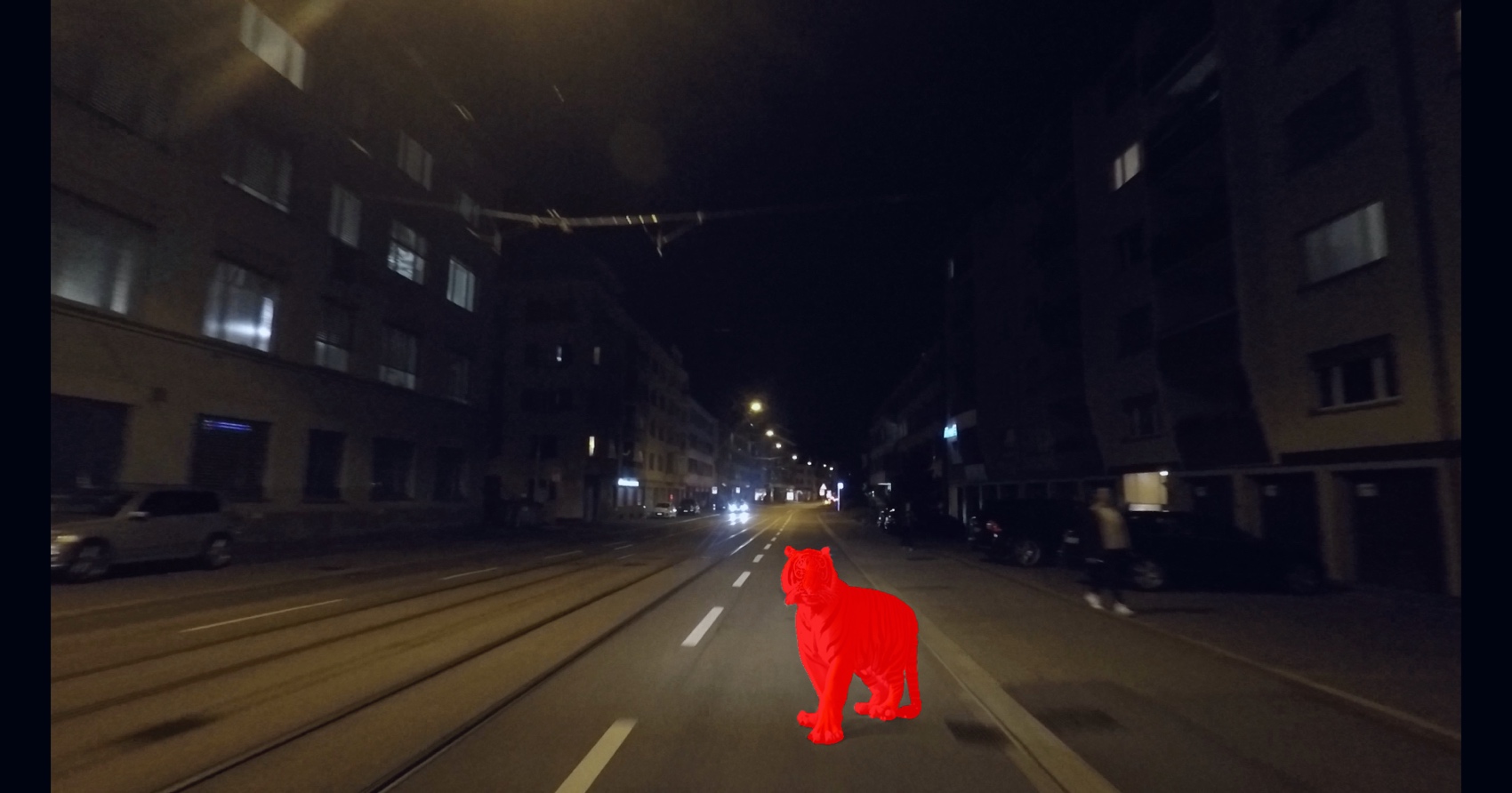} &
\adjincludegraphics[width=\qualw, height=\qualh, trim={0.24\width} 0pt {0.24\width} 0pt, clip, valign=m]{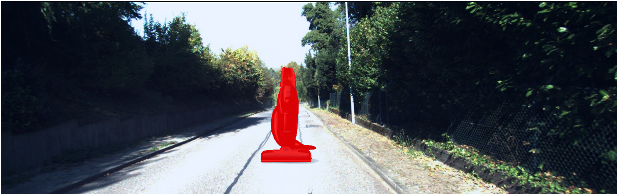} \\

\end{tabular}
}
\caption{\textbf{Qualitative anomaly segmentation results.} Visual comparison across Mapillary POC, RoadAnomaly~\cite{RoadAnomaly}, ACDC POC~\cite{ACDCPOC}, and KITTI POC validation dataset.}
\label{fig:qualitative_results}
\end{figure*}

On Mapillary POC, our method achieves the best performance among all evaluated methods on both the Seen and Unseen variants. For Mapillary POC (Unseen), the AUPRC improvement over the next-best method, UNO~\cite{UNO}, is 7.5 percentage points, exceeding the 3.9 percentage-point improvement over GoD~\cite{detectorgeneral} on Mapillary POC (Seen). These results demonstrate the strong generalization capabilities of our approach in real-world driving environments with substantial covariate shifts. Our method performs particularly well when detecting unseen OOD objects. Notably, our method also outperforms GoD, which explicitly incorporates synthetically generated covariate shifts during training. The first column of Figure~\ref{fig:qualitative_results} shows qualitative examples from Mapillary POC. Our method correctly identifies the bear as an anomaly while correctly recognizing the cacti as non-anomalous, unlike UEM~\cite{UEM}.

\begin{table}[t]
  \centering
  \caption{Anomaly segmentation results on ACDC-POC. We only compare against methods which do not explicitely use Domain Generalization techniques.}
  \label{tab:acdc_poc}
  \resizebox{\columnwidth}{!}{%
    \begin{tabular}{llrr}
      \toprule
      \textbf{Method} & \textbf{Backbone} & \textbf{AP}$\uparrow$ & \textbf{FPR95}$\downarrow$ \\
      \midrule
      Baseline~\cite{deeplab}      & DeepLabv3+  &  3.92  & 55.50 \\
    Clipomaly~\cite{clipomaly}         & CLIP~\cite{CLIP} & 7.40  & 37.30 \\
      PEBAL~\cite{PEBAL}                 & DeepLabv3+  & 20.67 & 14.35 \\
      Mask2Anomaly~\cite{Mask2Anomaly}   & Mask2Former~\cite{Mask2Former} & \textbf{73.77} & \underline{3.60} \\
      \textbf{Ours}                      & CLIP~\cite{CLIP} & \underline{71.20} & \textbf{3.00} \\
      \bottomrule
    \end{tabular}%
  }
\end{table}

Furthermore, Table~\ref{tab:acdc_poc} evaluates robustness under severe weather conditions. While heavily supervised models (e.g., GoD~\cite{detectorgeneral}) achieve high metrics by fine tuning directly on driving datasets and applying domain generalization techniques, our method was trained solely on unconstrained COCO~\cite{Coco} data. Among methods without weather specific training, our approach performs on par with Mask2Anomaly~\cite{Mask2Anomaly}. Moreover, compared to Clipomaly~\cite{clipomaly}, which shares our CLIP backbone and COCO~\cite{Coco} training setup, our method yields substantial improvements: AP increases from 7.4 to 71.2 while FPR95 is drastically reduced from 37.3 to 3.0. 

\subsection{Ablation Studies}

\begin{table}[H]
\centering
\caption{Ablation study: We evaluate the impact of individual components of our approach on the KITTI-POC validation dataset.}
\label{tab:ablation_kitti}
\small
\setlength{\tabcolsep}{3.5pt}
\begin{tabular}{l ccc}
\toprule
Variant & AP $\uparrow$ & FPR95 $\downarrow$ & AUROC $\uparrow$ \\
\midrule
\multicolumn{4}{l}{\textit{A. Component Build-up}} \\
Baseline (CAT-Seg)                       & 14.8 & 20.8 & 95.21 \\
+ log-sum-exp loss ($\lambda_{\textit{OOD}}\!=\!1$)     & 25.8 & 12.2 & 97.00 \\
+ Norm. Weighting                       & 55.8 &  3.7 & 99.10 \\
+ CLIP Detached                          & 62.8 & 12.4 & 98.20 \\
+ $\lambda_{\textit{OOD}}\!=\!0.27$ \textbf{(Ours)} & \textbf{70.8} & \textbf{4.3} & \textbf{99.10} \\
\midrule
\multicolumn{4}{l}{\textit{B. Training Dataset (vs. COCO void)}} \\
ADE20K void                             & 19.9 & 28.0 & 94.90 \\
Cityscapes void                         & 10.1 & 17.9 & 94.80 \\
Dynamic COCO Omit                       &  3.7 & 25.4 & 89.10 \\
\midrule
\multicolumn{4}{l}{\textit{C. Loss Function (vs. log-sum-exp)}} \\
Energy Adapter                          & 37.8 & 82.9 & 84.80 \\
\bottomrule
\end{tabular}
\end{table}

We start from the open-vocabulary baseline CAT-Seg~\cite{CAT-Seg}, which performs cost aggregation of CLIP features to learn open-vocabulary segmentation. The primary challenge in this setting is maintaining generalizability across different inference vocabularies. Our first step is to use out-of-distribution data to train the model to segment classes outside the provided vocabulary. We use the COCO~\cite{Coco} void class for this purpose. Section B (Dynamic COCO Omit) of Table~\ref{tab:ablation_kitti} shows that using a consistent void class stabilizes training and is superior to randomly omitting existing COCO classes in each image. We select the log-sum-exp loss, or energy loss, as it is differentiable and effective in prior anomaly segmentation works like DenseHybrid~\cite{DenseHybrid}. A naive approach to anomaly segmentation would be to introduce an unknown CLIP embedding to represent all outliers from the current inference vocabulary. We strictly avoid this because forcing an artificial token would corrupt the pretrained CLIP semantic space. Therefore, we choose the direct energy loss approach. Section C of Table~\ref{tab:ablation_kitti} shows that a learnable energy adapter which maps raw energy scores to bounded $[0,1]$ probabilities performs significantly worse, because it overfits to dataset-specific energy magnitudes instead of preserving the relative rankings provided by the unconstrained energy loss. As explained in Method Section~\ref{subsec:class_balance} and shown in Section A (Norm. Weighting) of Table~\ref{tab:ablation_kitti}, balancing the energy loss between outlier and inlier pixels greatly improves results on the KITTI POC validation dataset. One major reason is that the network stops ignoring smaller anomalies. Furthermore, the 'CLIP Detached' row demonstrates that decoupling the energy loss from the CLIP backbone boosts average precision. This decoupling prevents the unconstrained anomaly gradients from distorting the underlying vision-language alignment. This ensures the model retains its broad recognition capabilities across new domains. Finally, scaling the loss weight $\lambda_{\textit{OOD}}$ to $0.27$ provides our optimal configuration. Because energy values operate with a massive dynamic range, the raw anomaly gradients can easily overpower the standard classification objective. Scaling the anomaly term calibrates the energy magnitudes. This ensures the model strongly identifies outliers without sacrificing prediction confidence on known inlier classes.

\section{Conclusion and Future Work}
In this work, we presented a unified, zero-shot framework for open-world anomaly segmentation. By utilizing unconstrained background (void) data during training, we decoupled the anomaly segmentor from the statistics of any single target domain.
Our model demonstrates strong generalization capabilities and outperforms computationally heavy generative approaches on diverse indoor scenes. Furthermore, our method shows improved robustness in the case of covariate and semantic shifts. This establishes that a properly calibrated open-vocabulary formulation can achieve robust anomaly segmentation without relying on domain-specific retraining or expensive generative priors.
A promising direction for future work is to investigate how this zero-shot formulation translates to other emerging open-vocabulary architectures and to further explore the out-of-vocabulary segmentation capabilities across different foundational models.

\clearpage
\maketitlesupplementary
\setcounter{section}{0}
\setcounter{table}{0}
\setcounter{figure}{0}
\renewcommand{\thesection}{S\arabic{section}}
\renewcommand{\thetable}{S\arabic{table}}
\renewcommand{\thefigure}{S\arabic{figure}}
\renewcommand{\theHsection}{supp.\arabic{section}}
\renewcommand{\theHtable}{supp.\arabic{table}}
\renewcommand{\theHfigure}{supp.\arabic{figure}}
\section*{Overview}

Section~\ref{sec:supp_benchmarks} extends the road benchmark comparisons with a UNO~\cite{UNO} baseline trained on the same COCO-Stuff~\cite{Coco} data as our model. We also provide a more detailed comparison of performance on Mapillary-POC and KITTI-POC than in the main paper. We then examine the void pixels used as pseudo-outliers during training. 

Section~\ref{sec:supp_coco_void} uses LVIS~\cite{lvis} annotations to identify object categories present in COCO-Stuff void regions and quantify their observed overlap with ADE-OOD~\cite{ADEOOD} test categories. 

Section~\ref{sec:supp_ade_training} evaluates an ADE20k~\cite{ade} variant that excludes void pixels annotated with mapped test categories from the outlier loss to avoid any potential class leakage. 

Section~\ref{sec:supp_ade_holdout} tests whether anomaly segmentation remains effective when the inlier vocabulary and outlier classes change between training and inference. We use 38 held-out ADE150 classes as outlier supervision and exclude native void pixels from the training losses. We then evaluate the same checkpoint twice, treating the 38 classes as outliers in one evaluation and native void pixels as outliers in the other. 

Section~\ref{sec:supp_sensitivity} analyzes sensitivity to the loss weights and energy margins on KITTI-POC. 

Section~\ref{sec:supp_sem_seg} shows that after anomaly training, our model remains within 0.1 mIoU points of CAT-Seg~\cite{CAT-Seg} on ADE20K, PASCAL Context~\cite{pc}, and PASCAL VOC~\cite{voc} and provides exact CAT-Seg implementation details for training and evaluation. 

Section~\ref{sec:memory} shows a runtime and GPU memory comparison of our model against UNO~\cite{UNO}. We show that our inference time is faster while our GPU memory consumption is bigger than UNO~\cite{UNO}'s. 

Finally, Section~\ref{sec:supp_qualitative} concludes with qualitative results on ADE-OOD and comparisons with UEM~\cite{UEM} on driving scenes. 

\section{Additional experiments on anomaly segmentation benchmarks}
\label{sec:supp_benchmarks}

\subsection{Cityscapes inlier supervision}

Table~\ref{tab:supp_combined_ood_results} extends Table~\ref{tab:combined_ood_results} of our main paper
with a UNO~\cite{UNO} variant trained exclusively on COCO-Stuff~\cite{Coco}.
As in the main paper, we group methods by whether they use
Cityscapes~\cite{Cityscapes} for inlier training. For the COCO-Stuff
variant, we use the 17 Cityscapes classes that are also present in
COCO-Stuff as inliers. Pixels from all remaining COCO-Stuff classes,
along with native void pixels, provide outlier supervision.
Across all five evaluation settings, the COCO-Stuff variant of UNO achieves
lower AUPR than UNO trained with Cityscapes inliers and outliers
pasted from ADE20K~\cite{ade}. These results suggest that UNO benefits from
inlier training data that match the target road-scene distribution.
Without Cityscapes inlier training, our model achieves the highest
AUPR on RoadAnomaly19~\cite{RoadAnomaly} and on both Mapillary-POC splits. It also
achieves the lowest FPR95 on RoadAnomaly19 and Mapillary-POC (Seen)
and ties for the highest AUROC on Mapillary-POC (Unseen).

\begin{table*}[t]
\centering
\small
\setlength{\tabcolsep}{5pt}
\renewcommand{\arraystretch}{1.12}
\caption{Anomaly segmentation results on the road benchmarks and Mapillary-POC. The Cityscapes~\cite{Cityscapes} column indicates use of Cityscapes for inlier training. Seen and Unseen follow the split definitions in Sec.~\ref{sec:supp_poc}. Metrics are percentages.}
\label{tab:supp_combined_ood_results}
\resizebox{\textwidth}{!}{%
\begin{tabular}{@{}lc*{12}{r}@{}}
\toprule
& & \multicolumn{2}{c}{\textbf{RoadAnomaly19}}
& \multicolumn{2}{c}{\textbf{SMIYC Anomaly}}
& \multicolumn{2}{c}{\textbf{SMIYC Obstacle}}
& \multicolumn{3}{c}{\textbf{Mapillary-POC (Seen)}}
& \multicolumn{3}{c}{\textbf{Mapillary-POC (Unseen)}} \\
\cmidrule(lr){3-4}\cmidrule(lr){5-6}\cmidrule(lr){7-8}\cmidrule(lr){9-11}\cmidrule(lr){12-14}
\textbf{Method} & \textbf{Cityscapes}
& AUPR $\uparrow$ & FPR95 $\downarrow$
& AUPR $\uparrow$ & FPR95 $\downarrow$
& AUPR $\uparrow$ & FPR95 $\downarrow$
& AUPRC $\uparrow$ & FPR95 $\downarrow$ & AUROC $\uparrow$
& AUPRC $\uparrow$ & FPR95 $\downarrow$ & AUROC $\uparrow$ \\
\midrule

UNO~\cite{UNO}
& \checkmark
& 88.5 & 7.4
& \textbf{96.10} & \textbf{2.27}
& 93.19 & 0.16
& 82.8 & 14.8 & 98.7
& \underline{74.2} & 16.2 & 97.5 \\

AnomDiNO~\cite{Anom}
& \checkmark
& -- & --
& 93.11 & 5.59
& \textbf{97.14} & \textbf{0.03}
& -- & -- & --
& -- & -- & -- \\

VL4AD~\cite{VL4AD}
& \checkmark
& 88.9 & \underline{6.4}
& 82.5 & 82.4
& 76.4 & 0.6
& -- & -- & --
& -- & -- & -- \\

GoD~\cite{detectorgeneral}
& \checkmark
& 90.17 & 7.54
& 91.92 & 7.94
& \underline{95.29} & \underline{0.07}
& \underline{85.9} & \underline{1.0} & \underline{99.7}
& 73.6 & 5.4 & \underline{99.0} \\

UEM~\cite{UEM}
& \checkmark
& \underline{90.9} & 8.0
& \underline{95.6} & \underline{4.7}
& 94.4 & 0.10
& 83.4 & 1.4 & \underline{99.7}
& 71.7 & \textbf{2.0} & \textbf{99.5} \\

\midrule

UNO (COCO-Stuff)~\cite{UNO}
& $\times$
& 74.96 & 16.61
& 74.0 & 91.6
& 25.6 & 74.8
& 47.31 & 7.31 & 97.71
& 30.19 & 17.00 & 95.90 \\

Clipomaly~\cite{clipomaly}
& $\times$
& 84.7 & 14.9
& 92.23 & 8.78
& -- & --
& 36.3 & 19.2 & 87.4
& 28.6 & 21.0 & 85.3 \\

\textbf{Ours}
& $\times$
& \textbf{93.58} & \textbf{2.01}
& 86.27 & 24.13
& 74.8 & 0.08
& \textbf{89.8} & \textbf{0.8} & \textbf{99.8}
& \textbf{81.7} & \underline{2.4} & \textbf{99.5} \\

\bottomrule
\end{tabular}%
}
\end{table*}

\subsection{Mapillary POC and KITTI POC Domain and Semantic Shift}
\label{sec:supp_poc}

Table~\ref{tab:ood_poc_results} extends the Mapillary-POC comparison
in Table~2 of the main paper by adding KITTI-POC and reporting the
three UEM~\cite{UEM} scoring variants separately. We use Placing Objects in
Context (POC)~\cite{poc} to vary both the driving background and the
category of the inserted object. Mapillary-POC uses 40
images from Mapillary~\cite{mapillary} selected for atypical backgrounds, including
dirt roads and varied vegetation, while KITTI-POC uses
driving scenes from KITTI~\cite{kitti} with backgrounds closer to Cityscapes~\cite{Cityscapes}.

The Seen OOD splits use objects from COCO-Stuff~\cite{Coco}, and the Unseen
OOD splits use held-out ADE-OOD categories~\cite{ADEOOD}. For our
COCO-Stuff model evaluated on the Unseen splits, we exclude training
images with LVIS~\cite{lvis} annotations for instances of the mapped
ADE-OOD categories. Section~\ref{sec:supp_coco_void} reports the coverage
of this annotation-based filtering.

Our method achieves the highest AUPR on both Mapillary-POC splits.
On Unseen OOD, it reaches 81.7\% AUPR, 8.1 percentage points above GoD~\cite{detectorgeneral}
and 10.0 above UEM~\cite{UEM} (LLR). It ties UEM (LLR) at 99.5\% AUROC, while UEM
(LLR) achieves a lower FPR95 (2.0\% versus 2.4\%). On Seen OOD, our method
reaches 89.8\% AUPR, 3.9 points above GoD and 6.4 above UEM (LLR).
The UEM (IDD) score yields lower AUPR than UEM (OOD) on both
Mapillary-POC splits. This is because we designed Mapillary-POC to include unfamiliar inlier classes with domain shift.

On KITTI-POC, UEM (LLR) leads on both splits. On Unseen OOD, our method
achieves 81.0\% AUPR, compared with 83.8\% for UEM (LLR), 82.9\% for
UNO, and 77.8\% for GoD. On Seen OOD, UEM (LLR) reaches 93.3\% AUPR,
11.3 points above our method. 

Our AUPR advantage over GoD and UEM (LLR) is largest on
Mapillary-POC (Unseen OOD), where the driving backgrounds and inserted
object categories shift together. On KITTI-POC (Seen OOD), both
baselines achieve higher AUPR than our method when the backgrounds
and object categories are closer to their training distributions.

\begin{table}[t]
\centering
\caption{Anomaly segmentation performance (\%) on Mapillary-POC and KITTI-POC. GoD denotes Generalize or Detect~\cite{detectorgeneral}. IDD, OOD, and LLR denote the three UEM~\cite{UEM} scoring variants.}
\label{tab:ood_poc_results}
\begin{tabular}{@{}lccc@{}}
\toprule
\textbf{Method} & \textbf{AUPR} $\uparrow$ & \textbf{FPR95} $\downarrow$ & \textbf{AUROC} $\uparrow$ \\
\midrule
\multicolumn{4}{@{}l}{\textit{Mapillary-POC (Unseen OOD)}} \\
Ours           & \textbf{81.7}    & \underline{2.4}  & \textbf{99.5} \\
GoD~\cite{detectorgeneral}             & 73.6 & 5.4              & \underline{99.0} \\
UNO~\cite{UNO} & \underline{74.2}             & 16.2             & 97.5 \\
UEM~\cite{UEM} (IDD)      & 30.8             & 28.4             & 94.3 \\
UEM~\cite{UEM} (OOD)      & 55.3             & 4.9              & 98.9 \\
UEM~\cite{UEM} (LLR)      & 71.7             & \textbf{2.0}     & \textbf{99.5} \\
\midrule
\multicolumn{4}{@{}l}{\textit{Mapillary-POC (Seen OOD)}} \\
Ours           & \textbf{89.8}    & \textbf{0.8}     & \textbf{99.8} \\
GoD~\cite{detectorgeneral}             & \underline{85.9} & \underline{1.0}  & \underline{99.7} \\
UNO~\cite{UNO} & 82.8             & 14.8             & 98.7 \\
UEM~\cite{UEM} (IDD)      & 44.7             & 20.2             & 96.4 \\
UEM~\cite{UEM} (OOD)      & 72.9             & 2.8              & 99.4 \\
UEM~\cite{UEM} (LLR)      & 83.4             & 1.4              & \underline{99.7} \\
\midrule
\multicolumn{4}{@{}l}{\textit{KITTI-POC (Unseen OOD)}} \\
Ours           & 81.0 & 3.3              & 99.4 \\
GoD~\cite{detectorgeneral}            & 77.8             & 3.4              & 99.3 \\
UNO~\cite{UNO} & \underline{82.9}             & 5.9              & 96.9 \\
UEM~\cite{UEM} (IDD)      & 29.7             & 26.3             & 94.1 \\
UEM~\cite{UEM} (OOD)      & 77.5             & \underline{1.4}  & \underline{99.5} \\
UEM~\cite{UEM} (LLR)      & \textbf{83.8}    & \textbf{0.8}     & \textbf{99.7} \\
\midrule
\multicolumn{4}{@{}l}{\textit{KITTI-POC (Seen OOD)}} \\
Ours           & 82.0             & 4.5              & 99.2 \\
GoD            & 88.4             & 1.3              & \underline{99.7} \\
UNO~\cite{UNO} & 77.5             & 87.3             & 90.4 \\
UEM~\cite{UEM} (IDD)      & 37.5             & 28.2             & 93.9 \\
UEM~\cite{UEM} (OOD)      & \underline{90.8} & \underline{0.6}  & 99.6 \\
UEM~\cite{UEM} (LLR)      & \textbf{93.3}    & \textbf{0.4}     & \textbf{99.9} \\
\bottomrule
\end{tabular}
\end{table}

\section{COCO-Stuff void analysis}
\label{sec:supp_coco_void}
\begin{figure*}[t]
    \centering
    \includegraphics[width=\textwidth]{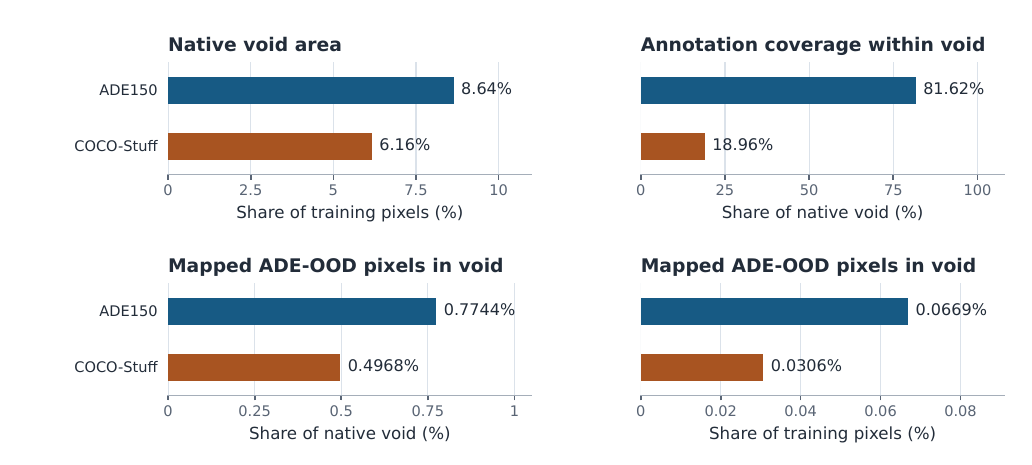}
    \caption{Native void area, annotation coverage, and observed
    overlap with mapped ADE-OOD~\cite{ADEOOD} test concepts in ADE150~\cite{ade} and COCO-Stuff~\cite{Coco}.
    The comparison uses aligned full ADE847 annotations for ADE150 and
    LVIS~\cite{lvis} instance masks for COCO-Stuff. The bottom panels report the
    same overlap as a share of native void and as a share of all
    training pixels, respectively.}
    \label{fig:ade-coco-void-overlap}
\end{figure*}

We use native COCO-Stuff~\cite{Coco} void pixels as pseudo-outlier supervision.
Because void is unlabeled in COCO-Stuff, we analyze these pixels to
identify which object categories contribute to that supervision and to
measure how often ADE-OOD~\cite{ADEOOD} test categories are present. At the stored
mask resolution, void (\texttt{255}) accounts for 6.16\% of all training
pixels (Fig.~\ref{fig:ade-coco-void-overlap}). The median per-image
share is 1.25\%.

We intersect the union of LVIS~\cite{lvis} instance masks with the native void
region in each image. LVIS labels cover 18.96\% of native void pixels
(Fig.~\ref{fig:ade-coco-void-overlap}).
The union of LVIS annotations mapped to the ADE-OOD test concepts
covers 0.4968\% of all native void pixels and 0.0306\% of all training
pixels (Fig.~\ref{fig:ade-coco-void-overlap}). Within the subset of native
void covered by LVIS masks, the overlap is 2.62\%. This suggests that
the overall overlap is likely small if the mapped concepts occur at
similar rates in covered and uncovered void. Table~\ref{tab:coco-stuff-native-void} shows more details of Coco-void statistics e.g. the total number of void pixels and mean void pixels per image. Table \ref{tab:ade-ood-lvis-void} shows the individual percentages of every ADE-OOD test category in Coco~\cite{Coco} training dataset. 

Figure~\ref{fig:ade-coco-void-overlap} shows that the observed overlap
with mapped ADE-OOD labels is below 1\% of native void in both
COCO-Stuff and ADE-150~\cite{ade}. To further proof
that our method works well without any leaked classes we show an ADE20K-only
comparison in Sec.~\ref{sec:supp_ade_training}. In this comparison our
model is trained on ADE20K and leakage filtering is applied directly to
the ADE20K annotations.

\begin{table}[t]
    \centering
    \small
    \caption{Native void in COCO-Stuff~\cite{Coco} 2017 training masks at their stored resolution. Void is defined as pixel value \texttt{255}.}
    \label{tab:coco-stuff-native-void}
    \begin{tabular}{@{}lr@{}}
    \toprule
    Statistic & Value \\
    \midrule
    Training images with masks & 118,287 \\
    Total pixels & 32,638,816,177 \\
    Void pixels & 2,011,493,361 \\
    Void share of all pixels & 6.16\% \\
    Void pixels per image, mean & 17,005 \\
    Void pixels per image, median & 3,350 \\
    Per-image void share, mean & 6.13\% \\
    Per-image void share, median & 1.25\% \\
    Per-image void share, 90th percentile & 18.11\% \\
    Per-image void share, 95th percentile & 30.30\% \\
    Images with zero void pixels & 1,415 \\
    Images with over half void pixels & 2,048 \\
    Images entirely void & 7 \\
    \bottomrule
    \end{tabular}
\end{table}

\begin{table}[t]
    \centering
    \small
    \caption{Native COCO-Stuff~\cite{Coco} void pixels covered by LVIS~\cite{lvis} annotations for the ADE-OOD~\cite{ADEOOD} test classes. Both columns use unique LVIS-labeled void pixels in the numerator. The denominators are all image pixels and all native void pixels, respectively, across the full COCO-Stuff training set. The total is a union across classes.}
    \label{tab:ade-ood-lvis-void}
    \begin{tabular}{@{}lrr@{}}
    \toprule
    Class & All pixels (\%) & Void pixels (\%) \\
    \midrule
    handcart & 0.0014 & 0.0225 \\
    shopping-cart & 0.0009 & 0.0138 \\
    gravestone & 0.0007 & 0.0112 \\
    kettle & 0.0003 & 0.0053 \\
    microphone & 0.0005 & 0.0086 \\
    boom-microphone & 0.0000 & 0.0002 \\
    blender & 0.0178 & 0.2886 \\
    fire-extinguisher & 0.0001 & 0.0016 \\
    coffeepot & 0.0002 & 0.0027 \\
    coffee-maker & 0.0029 & 0.0470 \\
    army-tank & 0.0000 & 0.0005 \\
    camera-lens & 0.0005 & 0.0082 \\
    television-camera & 0.0002 & 0.0039 \\
    windmill & 0.0000 & 0.0005 \\
    tricycle & 0.0000 & 0.0007 \\
    tripod & 0.0004 & 0.0065 \\
    camera & 0.0034 & 0.0557 \\
    fume-hood & 0.0016 & 0.0254 \\
    \midrule
    Any ADE-OOD class & 0.0306 & 0.4968 \\
    \bottomrule
    \end{tabular}
\end{table}

\section{ADE20K-only training with leakage filtering}
\label{sec:supp_ade_training}

To make the comparison with the methods trained on ADE20K~\cite{ade} in
Table~\ref{tab:supp_ade_ood} as direct as possible, we match their inlier
training dataset and train this variant on ADE20K alone. The ADE-150
semantic labels provide inlier supervision, and native void pixels
in the ADE-150 masks are candidates for pseudo-outlier supervision.

To filter annotated overlap with ADE-OOD~\cite{ADEOOD}, we align the full ADE20K
annotations with the ADE-150 training masks. The full ADE20K release contains 3,688 category
entries, including the labels used in ADE-150. We map the 18 ADE-OOD
test concepts to object IDs in the full vocabulary. Where an exact match is
unavailable, we use a broader label. We exclude each ADE-150 void
pixel whose aligned full annotation carries one of the mapped IDs
from the outlier loss. In images with reliable alignment, all
remaining ADE-150 void pixels provide pseudo-outlier supervision. We disable
void supervision for images whose annotations cannot be reliably
aligned.

To get our validation split for training, we exclude the 27 ADE-150 validation images shared with ADE-OOD,
leaving 1,973 validation images.

Table~\ref{tab:supp_ade_ood} compares this setup with our COCO-Stuff-trained~\cite{Coco}
model and with other anomaly segmentation methods. ADE20K training with
leakage filtering increases AUPR from 67.42\% to 72.10\%.
FPR95 is 28.71\% for the COCO-Stuff variant and 31.97\% for the
ADE-trained variant. This shows that even using the very same inlier
training data without any outlier class leakage our method performs
better than Diffusion (ADE-OOD~\cite{ADEOOD}).

\begin{table}[t]
    \centering
    \caption{Results on the ADE-OOD~\cite{ADEOOD} benchmark. ADE inlier indicates whether ADE20K~\cite{ade} was used for inlier training ($\checkmark$ for yes, $\times$ for no).}
    \label{tab:supp_ade_ood}
    \resizebox{0.88\columnwidth}{!}{%
    \begin{tabular}{@{}lcrr@{}}
    \toprule
    Method & \shortstack{ADE \\ inlier} & AUPR$\uparrow$ & FPR95$\downarrow$ \\
    \midrule
    M2A & $\checkmark$ & 18.23 & 86.53 \\
    Maskomaly & $\checkmark$ & 28.23 & 82.68 \\
    GMMSeg & $\checkmark$ & 47.6 & 43.5 \\
    cDNP & $\checkmark$ & 62.35 & 39.20 \\
    RbA & $\checkmark$ & 66.82 & 82.42 \\
    Diffusion~\cite{ADEOOD} & $\checkmark$ & 63.03 & 36.50 \\
    Ours (ADE anti-leakage) & $\checkmark$ & \textbf{72.10} & \underline{31.97} \\
    \midrule
    Clipomaly~\cite{clipomaly} & $\times$ & 60.03 & 41.22 \\
    Ours & $\times$ & \underline{67.42} & \textbf{28.71} \\
    \bottomrule
    \end{tabular}%
    }
\end{table}

\section{Changes in the inlier vocabulary at inference}
\label{sec:supp_ade_holdout}

We test whether our model trained with one set of labeled outliers
can detect anomalies from a different set of categories at inference.
During training, we hold out 38 ADE-150 classes~\cite{ade} from
semantic inlier classification and use their pixels to supervise the
energy (log-sum-exp) loss. Native void pixels are
ignored in this loss. Table~\ref{tab:ade150-pseudo-outlier-split}
lists the selected classes, which account for 6.16\% of the originally
labeled training pixels.

We evaluate the same checkpoint on the 27 ADE-OOD~\cite{ADEOOD} test images that
have original ADE-150 semantic masks. In the first evaluation, we
treat pixels from the 38 held-out classes as outliers, ignore native
void, and use the remaining 112 ADE20K classes as inference vocabulary.

In the second evaluation, we use the official ADE-OOD anomaly masks
and all 150 ADE20K classes as inference vocabulary. The model achieves
77.71\% AP on the held-out classes and 76.00\% AP on the benchmark
anomalies (Table~\ref{tab:ade150-holdout38-vs-void}). On this matched
subset, the same checkpoint remains effective when the inlier
vocabulary and the outlier categories change at inference.

\begin{table}[t]
    \centering
    \small
    \setlength{\tabcolsep}{3pt}
    \caption{Pixel-level anomaly detection on the same 27 ADE-OOD~\cite{ADEOOD}
    test images with ADE-150~\cite{ade} semantic masks. Both evaluations use the
    checkpoint trained with the 38 held-out ADE-150 classes as
    outliers. AP, AUROC, and FPR95 are percentages.}
    \label{tab:ade150-holdout38-vs-void}
    \begin{tabular}{@{}lrrr@{}}
    \toprule
    Evaluation outliers & AP & AUROC & FPR95 \\
    \midrule
    38 held-out classes & 77.71 & 96.39 & 21.32 \\
    ADE-OOD anomalies   & 76.00 & 88.77 & 43.06 \\
    \bottomrule
    \end{tabular}
\end{table}

\section{Sensitivity to the training objective}
\label{sec:supp_sensitivity}
We examine the weighting and margins of the energy loss on the
KITTI-POC validation set to discuss our parameter choices.

\subsection{Outlier loss weight}
The plots in Table~\ref{tab:ablation_lambda_ood} show the sweep over
$\lambda_{\text{ood}}$. The sweep peaks at 0.30, which yields 74.6\%
AUPRC and 3.0\% FPR95. Relative to the main-paper setting of 0.27,
it improves AUPRC by 3.8 points and lowers FPR95 by 1.3 points.

\subsection{Energy loss weight and margins.}
For the remaining studies, we fix $\lambda_{\text{ood}}=0.25$.
The plots in Table~\ref{tab:ablation_lambda_energy} show that
$\lambda_{\text{energy}}=0.10$ performs best for all three reported
metrics in its sweep. Increasing this weight to 1.0 lowers AUPRC
from 71.7\% to 50.2\%. The plots in Table~\ref{tab:ablation_energy_margins}
show the sweep over $(\tau_{\text{id}},\tau_{\text{ood}})$. Shifting the margins from
$(0,1)$ to $(-1,0)$ preserves their separation and raises AUPRC from
71.7\% to 73.5\%. The pair $(-1,1)$ yields the lowest FPR95 at 3.6\%.

\subsection{Conclusion}
The sensitivity analysis places the main-paper configuration among
the strongest settings on KITTI-POC validation, within 3.8 percentage
points of the best AUPRC in the outlier-weight sweep. We selected
this configuration before the expanded sweeps and kept it fixed
across the test benchmarks, including ADE-OOD. The results show
that a single configuration performs well across datasets without
tuning specifically to fully maximize the KITTI-POC validation score.

\section{Open-vocabulary semantic segmentation}
\label{sec:supp_sem_seg}
To check how anomaly supervision affects semantic segmentation, we
evaluate with task-specific vocabularies on ADE20K~\cite{ade},
PASCAL Context (59 classes)~\cite{pc}, and PASCAL VOC (20 classes)~\cite{voc}.
Table~\ref{tab:dataset_comparison} shows that the scores differ from
CAT-Seg~\cite{CAT-Seg} by at most 0.1 mIoU points on these three datasets. These results show that our model supports anomaly segmentation while
open-vocabulary semantic segmentation performance remains comparable to CAT-Seg.

\twocolumn[{%
\begin{minipage}{\textwidth}
    \centering
    \small

    \captionof{table}{Sensitivity to the outlier loss weight on KITTI-POC
    validation. Orange rings mark the main-paper setting
    $\lambda_{\mathrm{ood}}=0.27$.}
    \label{tab:ablation_lambda_ood}
    \begingroup
    \setlength{\tabcolsep}{0pt}%
    \begin{tabular*}{\textwidth}{@{\extracolsep{\fill}}ccc@{}}
        \includegraphics[width=0.32\textwidth]{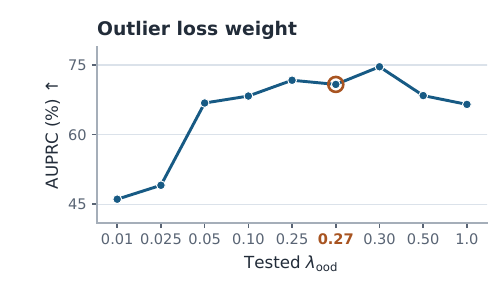}
        & \includegraphics[width=0.32\textwidth]{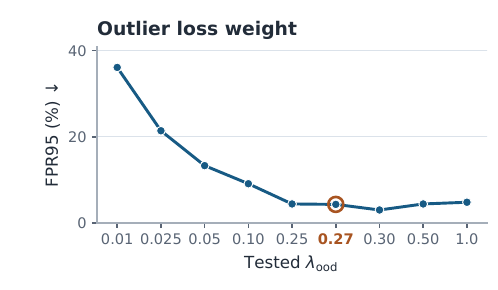}
        & \includegraphics[width=0.32\textwidth]{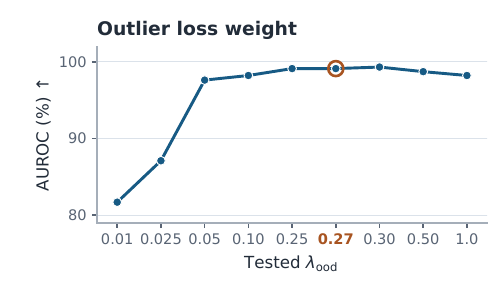}
    \end{tabular*}%
    \endgroup

    \par\vspace{8pt}

    \captionof{table}{Sensitivity to the energy loss weight on KITTI-POC
    validation, with $\lambda_{\mathrm{ood}}=0.25$ and fixed energy
    margins. Orange rings mark the main-paper setting
    $\lambda_{\mathrm{energy}}=0.10$.}
    \label{tab:ablation_lambda_energy}
    \begingroup
    \setlength{\tabcolsep}{0pt}%
    \begin{tabular*}{\textwidth}{@{\extracolsep{\fill}}ccc@{}}
        \includegraphics[width=0.32\textwidth]{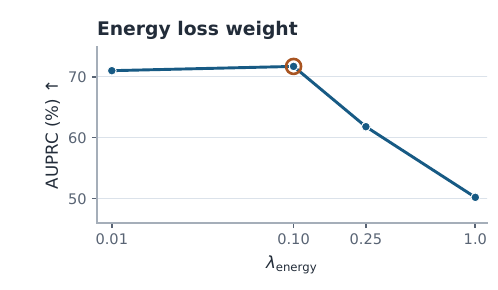}
        & \includegraphics[width=0.32\textwidth]{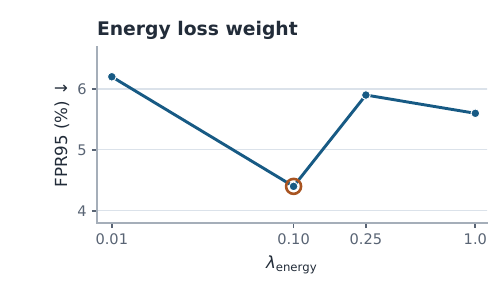}
        & \includegraphics[width=0.32\textwidth]{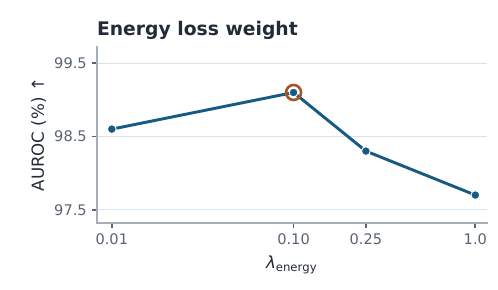}
    \end{tabular*}%
    \endgroup

    \par\vspace{8pt}

    \captionof{table}{Sensitivity to the energy margins on KITTI-POC
    validation. Orange rings mark the
    main-paper margins $(\tau_{\mathrm{id}},\tau_{\mathrm{ood}})=(0,1)$.}
    \label{tab:ablation_energy_margins}
    \begingroup
    \setlength{\tabcolsep}{0pt}%
    \begin{tabular*}{\textwidth}{@{\extracolsep{\fill}}ccc@{}}
        \includegraphics[width=0.32\textwidth]{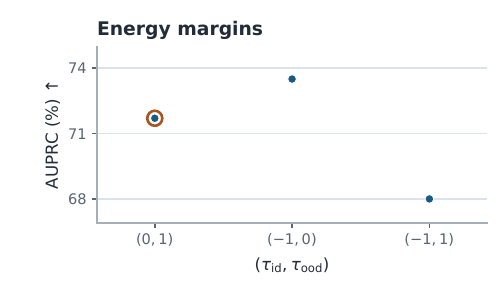}
        & \includegraphics[width=0.32\textwidth]{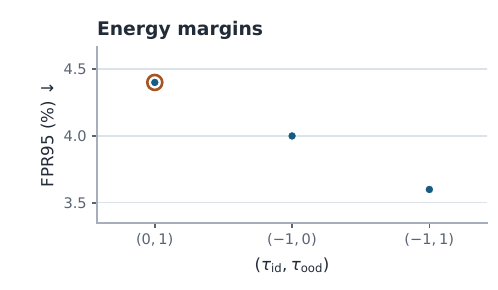}
        & \includegraphics[width=0.32\textwidth]{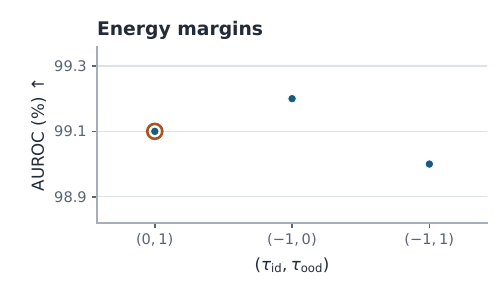}
    \end{tabular*}%
    \endgroup
\end{minipage}%
}]
\begin{table}[tb]
\centering
\caption{Open-vocabulary semantic segmentation performance (mIoU, \%) on ADE20K~\cite{ade}, PC-59~\cite{pc}, and VOC-20~\cite{voc}.}
\resizebox{\columnwidth}{!}{%
\begin{tabular}{lccc}
\toprule
\textbf{Method} & ADE20K & PC-59 & VOC-20 \\
\midrule
CAT-Seg & 31.8 & 57.5 & 94.6 \\
Ours & 31.7 & 57.6 & 94.6 \\
\bottomrule
\end{tabular}
}
\label{tab:dataset_comparison}
\end{table}

\subsection{CAT-Seg implementation details.}
We use CAT-Seg~\cite{CAT-Seg} with CLIP ViT-B/16, $384 \times 384$
CLIP inputs, and attention fine-tuning. We encode each class name
using a single fixed template, \texttt{A photo of a \{\} in the scene}.
The COCO-Stuff and leakage-filtered ADE150 variants use training
vocabularies of 171 and 150 classes, respectively. For ADE-OOD
evaluation, we set the vocabulary to the ADE150 class names. For Mapillary-POC~\cite{mapillary}, KITTI POC~\cite{kitti}, RoadAnomaly~\cite{RoadAnomaly} and SMIYC~\cite{SMIYC} results we set the vocabulary to Cityscapes~\cite{Cityscapes} class names.  
Both training runs use AdamW with a base learning rate of
$2 \times 10^{-4}$, a CLIP learning-rate multiplier of $0.01$,
and a batch size of four. The schedule is configured for
80{,}000 iterations with cosine decay. For the energy-loss pass,
we detach the CLIP features and visual guidance before passing
them to the segmentation head.

\section{GPU Memory and Runtime Comparison}
\label{sec:memory}

\begin{table*}[t]
\centering
\small
\caption{Inference cost on 60 RoadAnomaly19~\cite{RoadAnomaly} images on one NVIDIA Tesla T4
(FP32, batch size 1, five warm-up images per method). Timing includes
anomaly-map computation. Peak memory is PyTorch's maximum allocation,
including model tensors. Each method uses its native pipeline, with
19 fixed Cityscapes prompts for ours.}
\label{tab:ra19-inference-cost}
\begin{tabular}{@{}lrrrrrr@{}}
\toprule
Method & Mean $\pm$ SD (ms) & Median (ms) & P95 (ms)
& Total (s) & Images/s & Peak GPU (GiB) \\
\midrule
Ours (COCO-Stuff) & $771.8 \pm 5.1$ & 772.4 & 778.3
& 46.31 & 1.30 & 4.64 \\
UNO (COCO-Stuff) & $1356.0 \pm 11.1$ & 1355.3 & 1371.9
& 81.36 & 0.74 & 2.50 \\
UNO (Cityscapes + Vistas) & $1376.7 \pm 10.8$ & 1378.9 & 1390.7
& 82.60 & 0.73 & 2.52 \\
\bottomrule
\end{tabular}
\end{table*}
\begin{table*}[t]
    \centering
    \small
    \setlength{\tabcolsep}{4pt}
    \caption{The 38 ADE150~\cite{ade} classes held out from inlier training. Image counts are measured over 20,210 training images. Pixel shares use all originally labeled training pixels as the denominator. The union covers 268,060,685 pixels across 8,944 images.}
    \label{tab:ade150-pseudo-outlier-split}
    \begin{tabular}{@{}rlrr@{\hspace{18pt}}rlrr@{}}
    \toprule
    Raw ID & ADE150 class & Images & Pixel share (\%) &
    Raw ID & ADE150 class & Images & Pixel share (\%) \\
    \midrule
    26 & house & 667 & 0.651 & 70 & bench & 658 & 0.139 \\
    30 & field & 479 & 0.481 & 73 & palm & 369 & 0.132 \\
    34 & desk & 698 & 0.340 & 74 & kitchen island & 144 & 0.129 \\
    36 & wardrobe & 378 & 0.320 & 77 & boat & 304 & 0.105 \\
    38 & bathtub & 404 & 0.260 & 79 & arcade machine & 68 & 0.100 \\
    45 & chest of drawers & 549 & 0.207 & 80 & hovel & 65 & 0.094 \\
    47 & sand & 310 & 0.197 & 81 & bus & 247 & 0.094 \\
    49 & skyscraper & 287 & 0.192 & 84 & truck & 440 & 0.090 \\
    50 & fireplace & 468 & 0.194 & 85 & tower & 135 & 0.084 \\
    51 & refrigerator & 402 & 0.192 & 86 & chandelier & 583 & 0.081 \\
    52 & grandstand & 130 & 0.199 & 89 & booth & 71 & 0.080 \\
    55 & runway & 84 & 0.171 & 91 & airplane & 133 & 0.078 \\
    56 & display case & 172 & 0.182 & 101 & poster & 354 & 0.066 \\
    57 & pool table & 198 & 0.181 & 103 & van & 556 & 0.066 \\
    61 & river & 320 & 0.167 & 109 & plaything (toy) & 340 & 0.059 \\
    62 & bridge & 261 & 0.164 & 112 & barrel & 50 & 0.059 \\
    63 & bookcase & 275 & 0.160 & 114 & waterfall & 80 & 0.053 \\
    66 & toilet & 395 & 0.151 & 120 & ball & 136 & 0.054 \\
    69 & hill & 266 & 0.144 & 130 & dishwasher & 246 & 0.041 \\
    \bottomrule
    \end{tabular}
\end{table*}

Table~\ref{tab:ra19-inference-cost} shows inference latency and peak GPU
memory on RoadAnomaly19~\cite{RoadAnomaly}. On a single Tesla T4, our model processes
images $1.76$ to $1.78\times$ faster than the two UNO variants. It uses
4.64\,GiB of peak GPU memory, compared with 2.50 to 2.52\,GiB for UNO~\cite{UNO}.

\section{Qualitative comparisons}
\label{sec:supp_qualitative}
Table~\ref{tab:ade_ood_qualitative} shows ADE-OOD~\cite{ADEOOD} anomaly predictions and
open-vocabulary segmentation. Tables~\ref{tab:supp_road_anomaly} and \ref{tab:supp_acdc_poc}
compare our model with UEM (LLR)~\cite{UEM} on driving scenes. Our method localizes anomalies well in the qualitative examples from ADE-OOD and the other benchmarks. On ACDC-POC~\cite{ACDCPOC}, however, it sometimes struggles under severe weather conditions. One possible explanation is the limited coverage of such conditions in our training data.

\clearpage
\begingroup
\newcommand{\suppQualHeader}[1]{%
    \toprule
    Image & #1 & Ours & Ground truth &
    \shortstack{Ours open-vocabulary\\segmentation + scores} \\
    \midrule
}
\newcommand{\suppAdeHeader}{\suppQualHeader{\shortstack{ADE-OOD~\cite{ADEOOD}\\(diffusion)}}}
\newcommand{\suppRoadHeader}{%
    \toprule
    Image & UEM~\cite{UEM} & Ours & Ground truth \\ \midrule
}
\newcommand{\suppAdeContinuation}{%
    {\small \tablename~\ref{tab:ade_ood_qualitative} (continued)\par}\medskip
}

\setlength{\tabcolsep}{2pt}
\makeatletter
\setlength{\@dblfptop}{0pt}
\makeatother
\begin{table*}[!tp]
    \centering
    \caption{Qualitative comparisons on ADE-OOD~\cite{ADEOOD}. Red shows high anomaly scores in the prediction panels and annotated anomalies in the ground-truth column. The last column overlays our anomaly scores on our open-vocabulary segmentation.}
    \label{tab:ade_ood_qualitative}
    \small
    \begin{tabular}{@{}ccccc@{}}
        \suppAdeHeader
        \raisebox{-.5\height}{\includegraphics[width=.187\textwidth,height=.14\textheight,keepaspectratio]{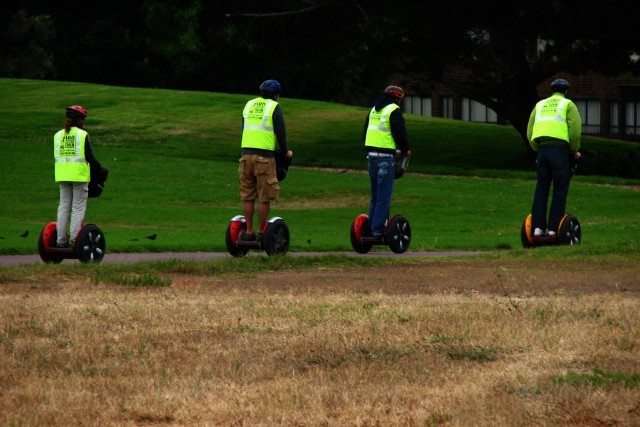}} &
        \raisebox{-.5\height}{\includegraphics[width=.187\textwidth,height=.14\textheight,keepaspectratio]{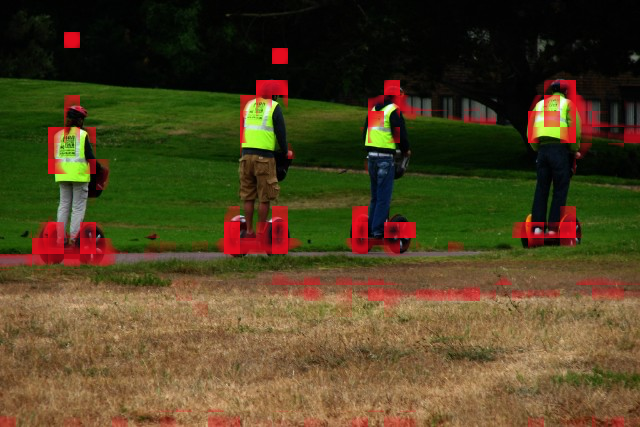}} &
        \raisebox{-.5\height}{\includegraphics[width=.187\textwidth,height=.14\textheight,keepaspectratio]{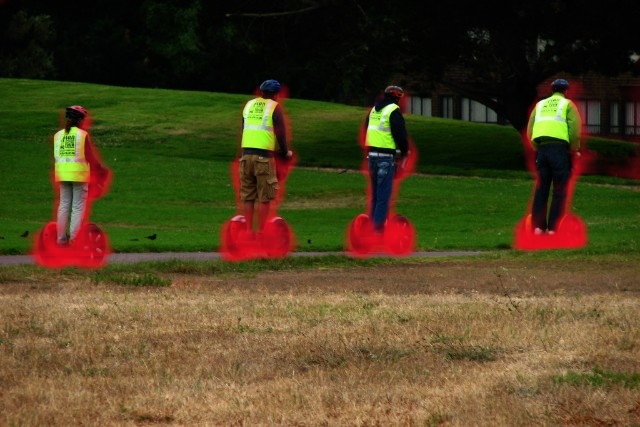}} &
        \raisebox{-.5\height}{\includegraphics[width=.187\textwidth,height=.14\textheight,keepaspectratio]{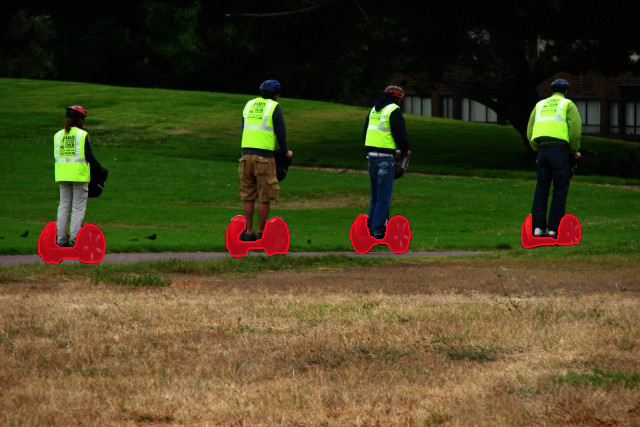}} &
        \raisebox{-.5\height}{\includegraphics[width=.187\textwidth,height=.14\textheight,keepaspectratio]{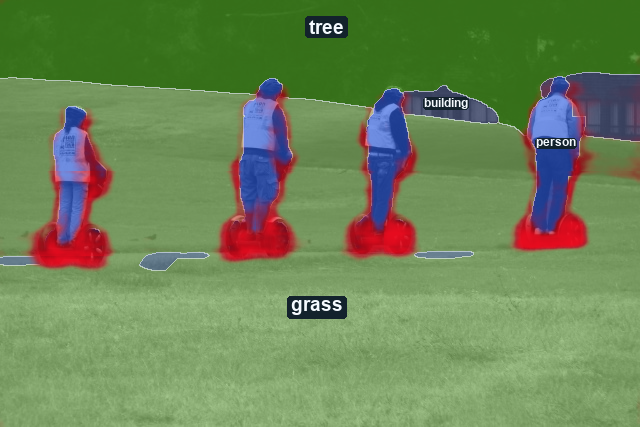}} \\[3pt]%
        \raisebox{-.5\height}{\includegraphics[width=.187\textwidth,height=.14\textheight,keepaspectratio]{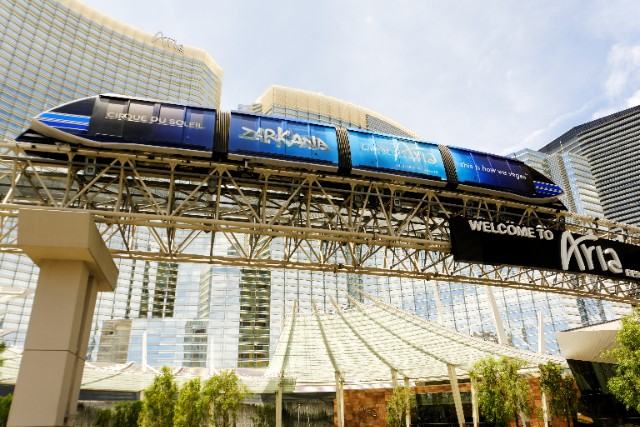}} &
        \raisebox{-.5\height}{\includegraphics[width=.187\textwidth,height=.14\textheight,keepaspectratio]{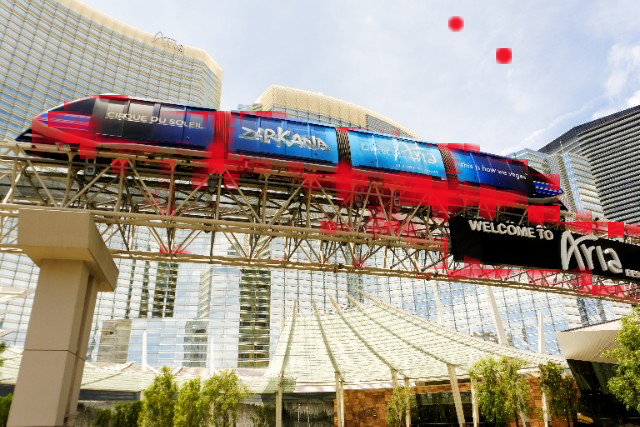}} &
        \raisebox{-.5\height}{\includegraphics[width=.187\textwidth,height=.14\textheight,keepaspectratio]{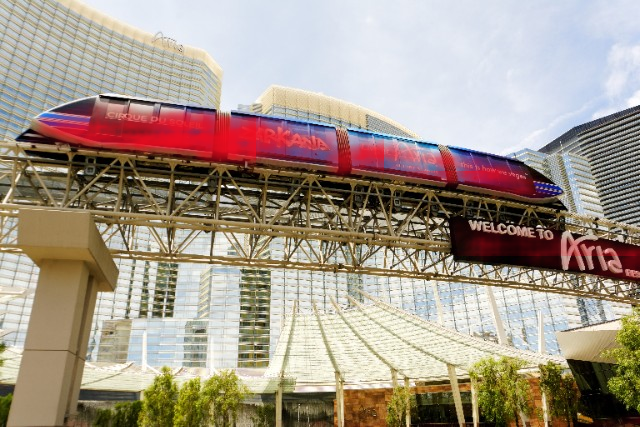}} &
        \raisebox{-.5\height}{\includegraphics[width=.187\textwidth,height=.14\textheight,keepaspectratio]{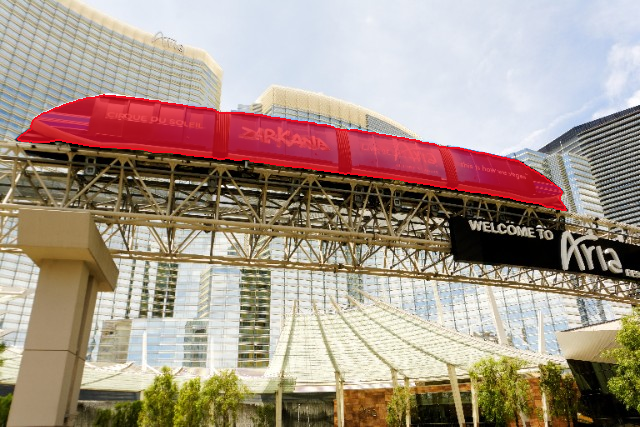}} &
        \raisebox{-.5\height}{\includegraphics[width=.187\textwidth,height=.14\textheight,keepaspectratio]{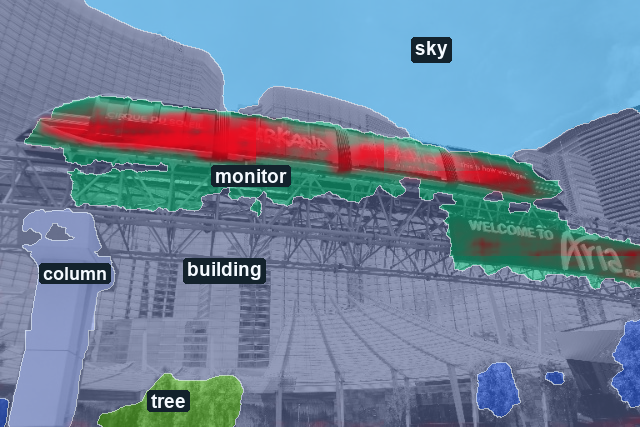}} \\[3pt]%
        \raisebox{-.5\height}{\includegraphics[width=.187\textwidth,height=.14\textheight,keepaspectratio]{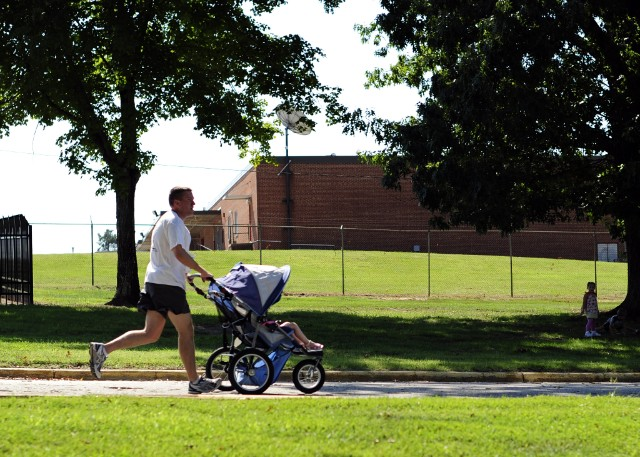}} &
        \raisebox{-.5\height}{\includegraphics[width=.187\textwidth,height=.14\textheight,keepaspectratio]{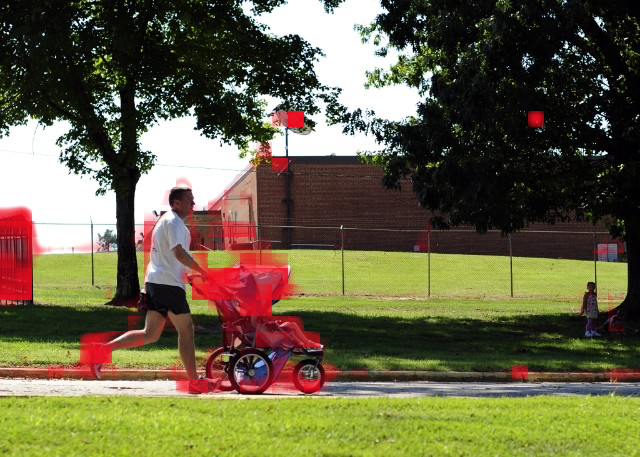}} &
        \raisebox{-.5\height}{\includegraphics[width=.187\textwidth,height=.14\textheight,keepaspectratio]{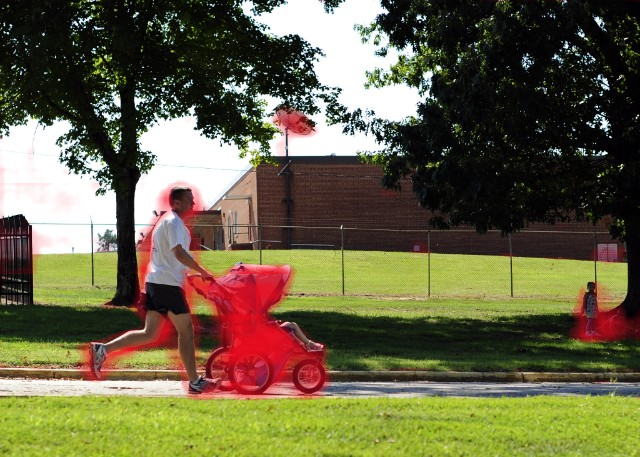}} &
        \raisebox{-.5\height}{\includegraphics[width=.187\textwidth,height=.14\textheight,keepaspectratio]{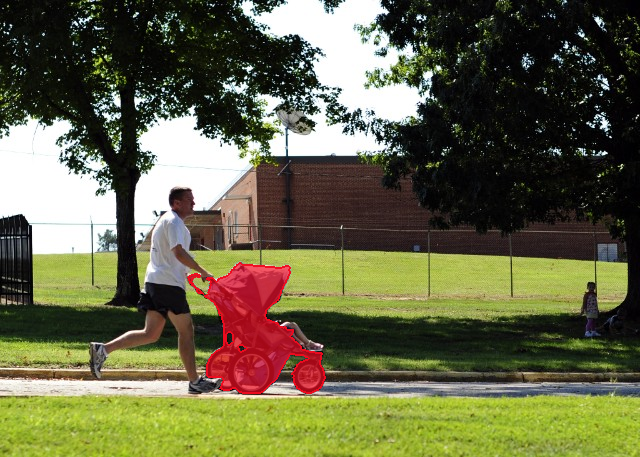}} &
        \raisebox{-.5\height}{\includegraphics[width=.187\textwidth,height=.14\textheight,keepaspectratio]{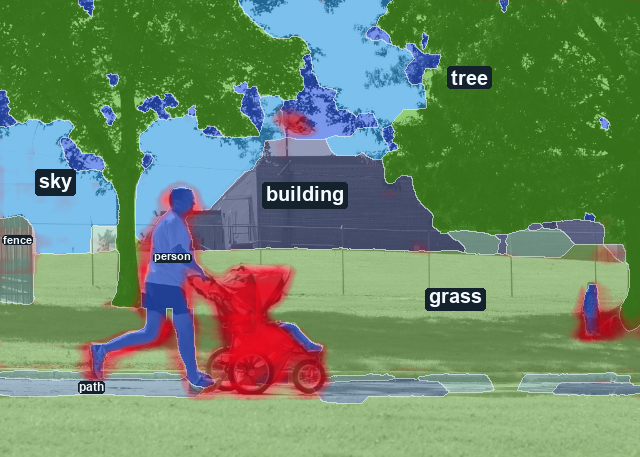}} \\[3pt]%
        \raisebox{-.5\height}{\includegraphics[width=.187\textwidth,height=.14\textheight,keepaspectratio]{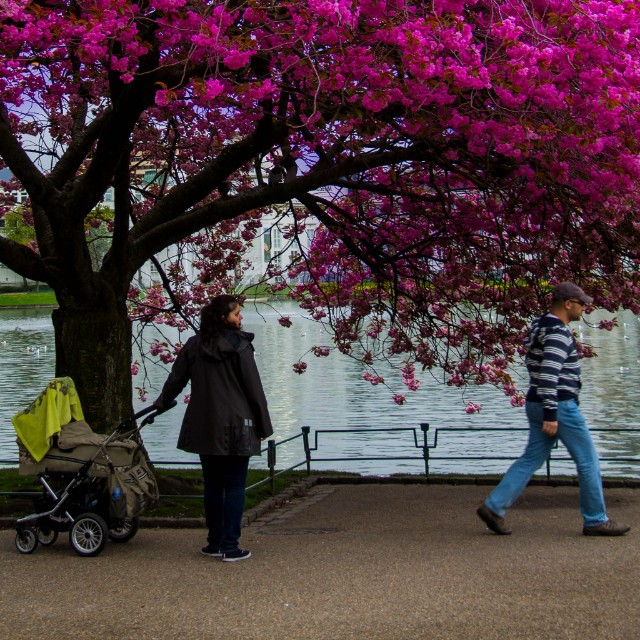}} &
        \raisebox{-.5\height}{\includegraphics[width=.187\textwidth,height=.14\textheight,keepaspectratio]{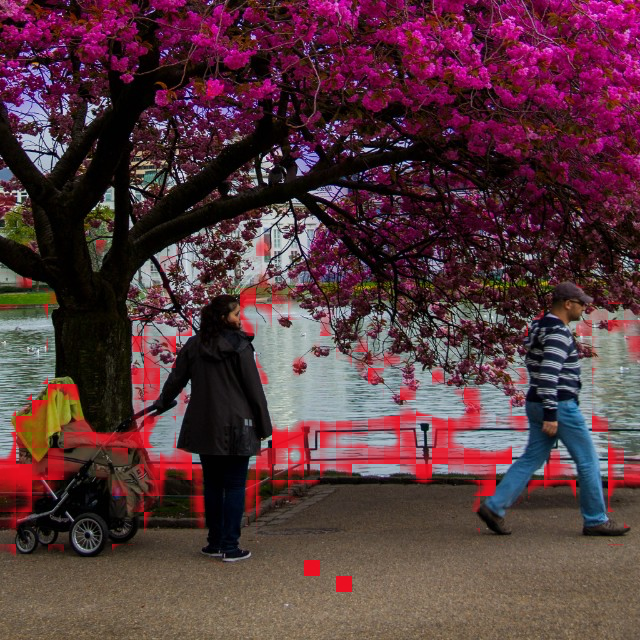}} &
        \raisebox{-.5\height}{\includegraphics[width=.187\textwidth,height=.14\textheight,keepaspectratio]{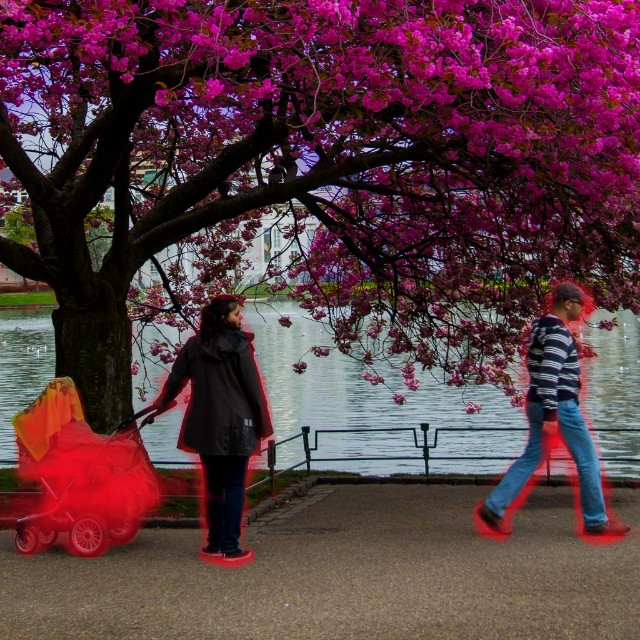}} &
        \raisebox{-.5\height}{\includegraphics[width=.187\textwidth,height=.14\textheight,keepaspectratio]{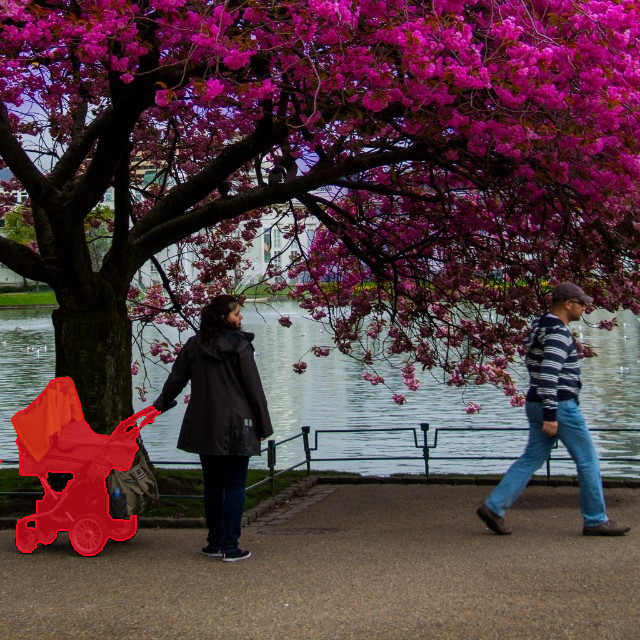}} &
        \raisebox{-.5\height}{\includegraphics[width=.187\textwidth,height=.14\textheight,keepaspectratio]{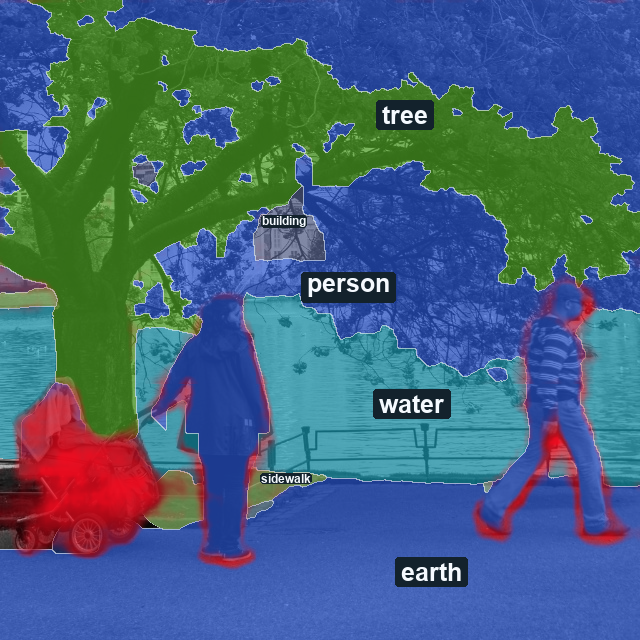}} \\[3pt]%
        \raisebox{-.5\height}{\includegraphics[width=.187\textwidth,height=.14\textheight,keepaspectratio]{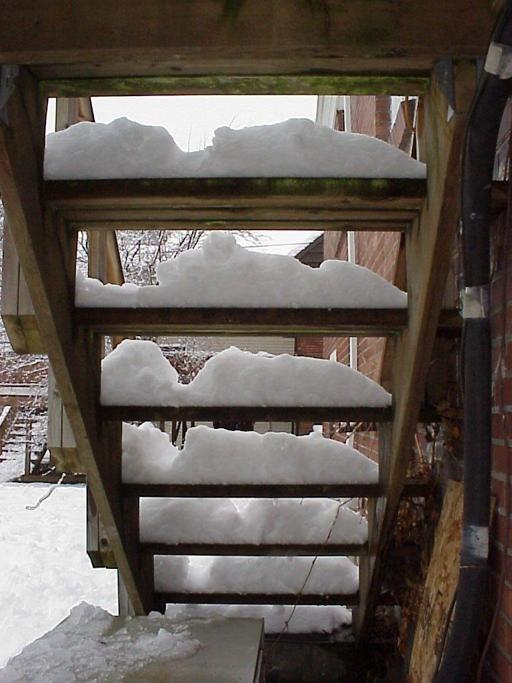}} &
        \raisebox{-.5\height}{\includegraphics[width=.187\textwidth,height=.14\textheight,keepaspectratio]{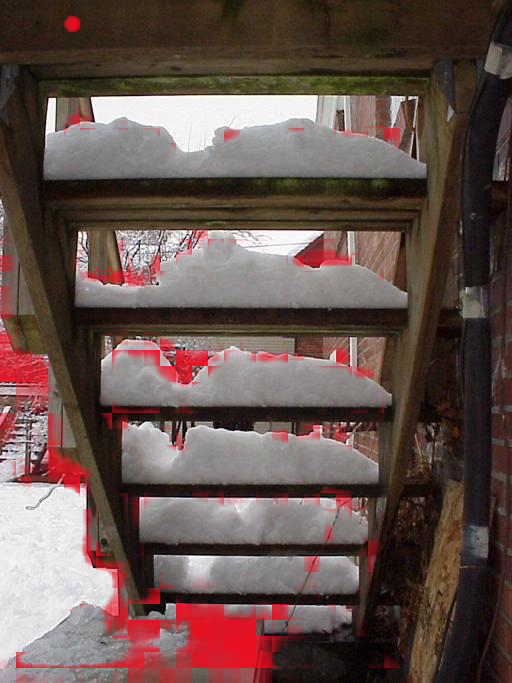}} &
        \raisebox{-.5\height}{\includegraphics[width=.187\textwidth,height=.14\textheight,keepaspectratio]{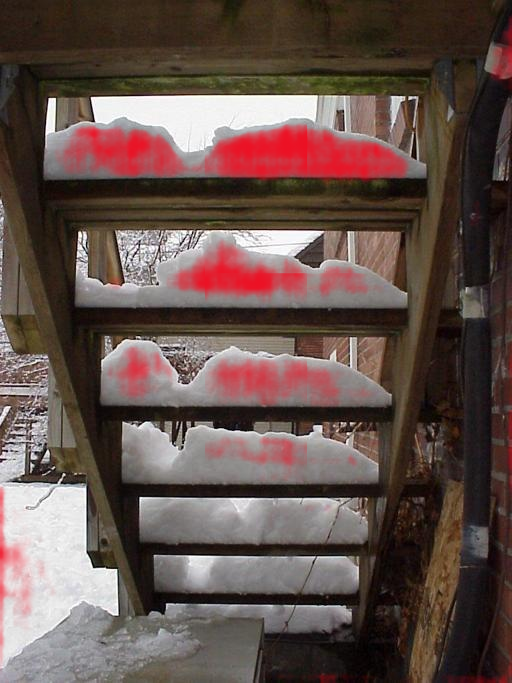}} &
        \raisebox{-.5\height}{\includegraphics[width=.187\textwidth,height=.14\textheight,keepaspectratio]{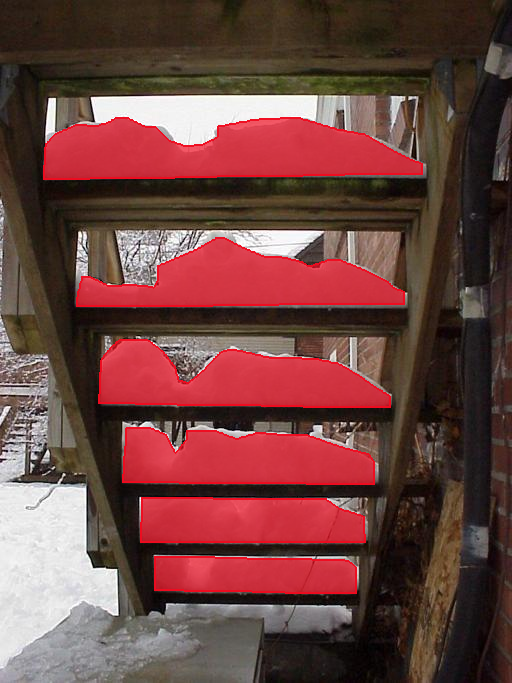}} &
        \raisebox{-.5\height}{\includegraphics[width=.187\textwidth,height=.14\textheight,keepaspectratio]{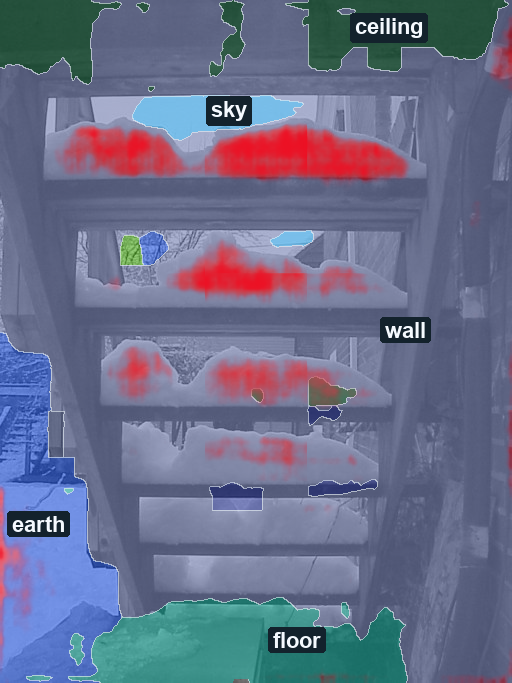}} \\[3pt]%
        \bottomrule
    \end{tabular}
\end{table*}

\begin{table*}[!tp]
    \centering
    \suppAdeContinuation
    \small
    \begin{tabular}{@{}ccccc@{}}
        \suppAdeHeader
        \raisebox{-.5\height}{\includegraphics[width=.187\textwidth,height=.14\textheight,keepaspectratio]{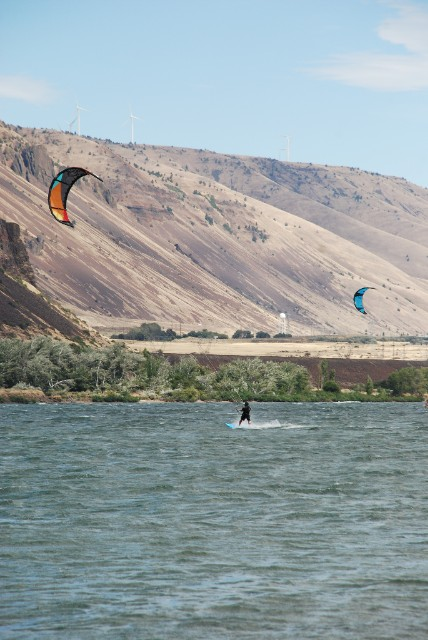}} &
        \raisebox{-.5\height}{\includegraphics[width=.187\textwidth,height=.14\textheight,keepaspectratio]{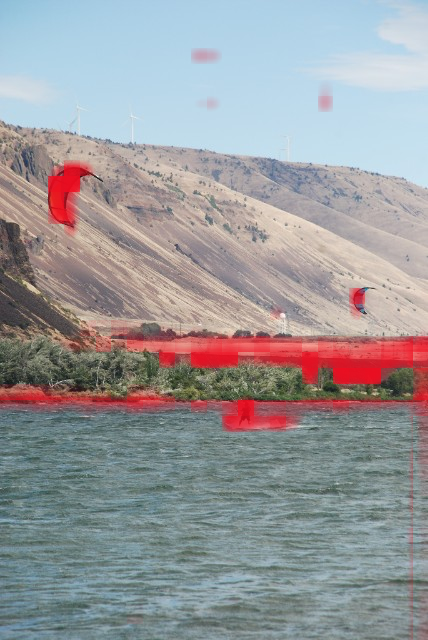}} &
        \raisebox{-.5\height}{\includegraphics[width=.187\textwidth,height=.14\textheight,keepaspectratio]{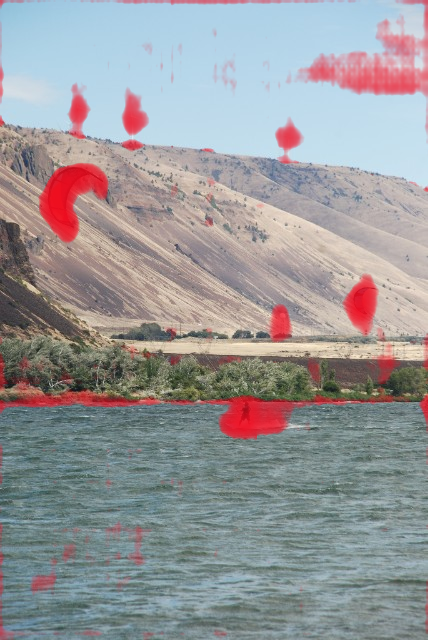}} &
        \raisebox{-.5\height}{\includegraphics[width=.187\textwidth,height=.14\textheight,keepaspectratio]{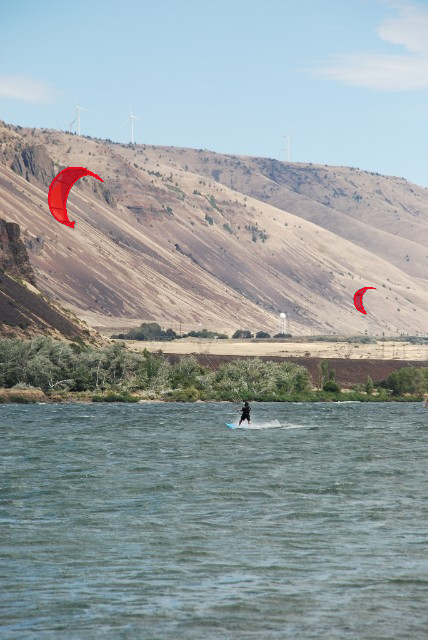}} &
        \raisebox{-.5\height}{\includegraphics[width=.187\textwidth,height=.14\textheight,keepaspectratio]{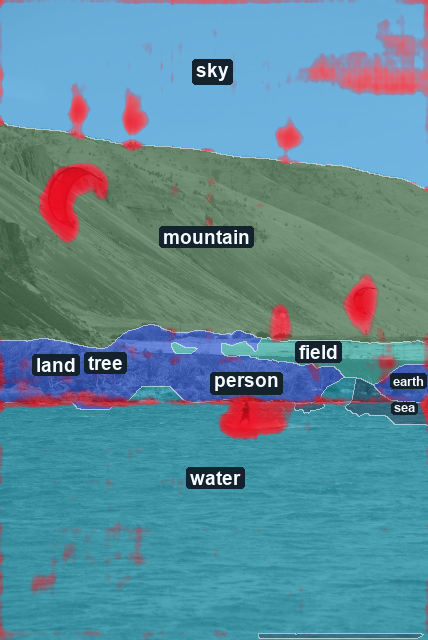}} \\[3pt]%
        \raisebox{-.5\height}{\includegraphics[width=.187\textwidth,height=.14\textheight,keepaspectratio]{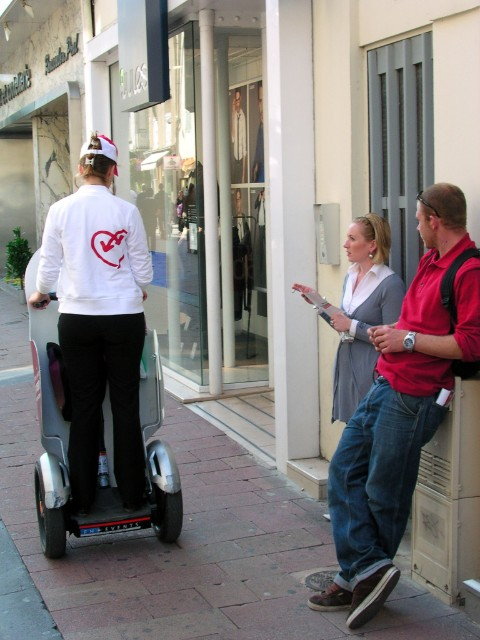}} &
        \raisebox{-.5\height}{\includegraphics[width=.187\textwidth,height=.14\textheight,keepaspectratio]{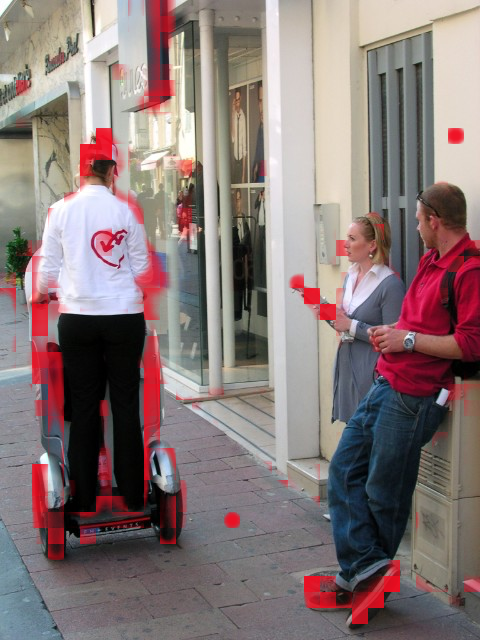}} &
        \raisebox{-.5\height}{\includegraphics[width=.187\textwidth,height=.14\textheight,keepaspectratio]{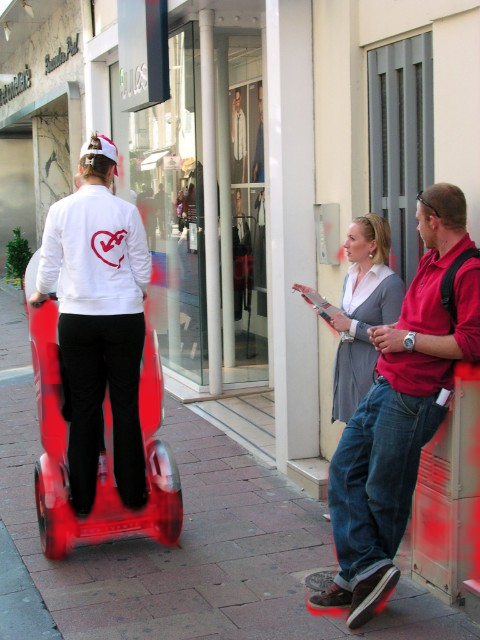}} &
        \raisebox{-.5\height}{\includegraphics[width=.187\textwidth,height=.14\textheight,keepaspectratio]{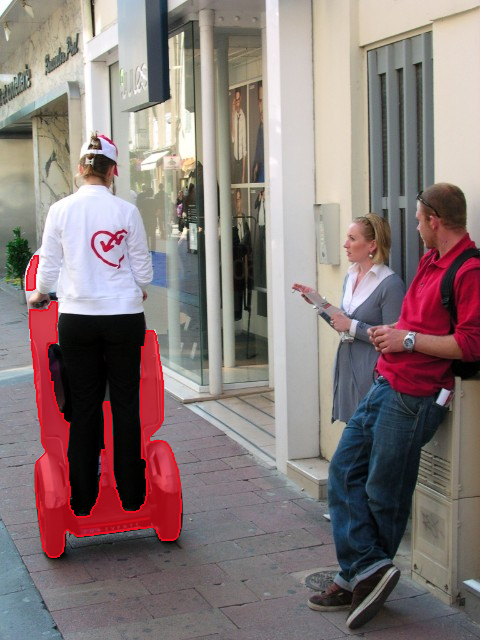}} &
        \raisebox{-.5\height}{\includegraphics[width=.187\textwidth,height=.14\textheight,keepaspectratio]{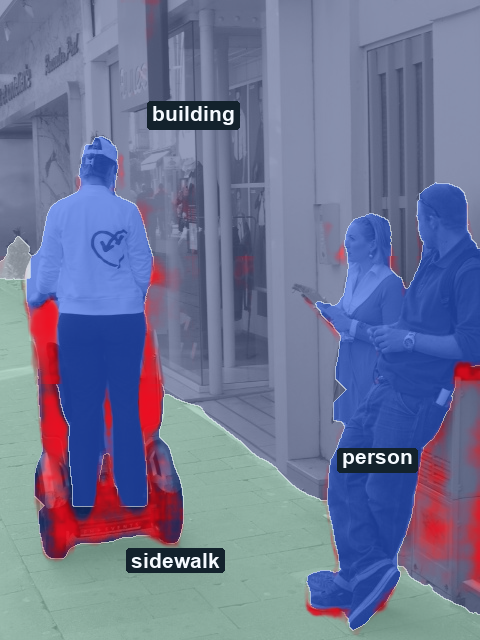}} \\[3pt]%
        \raisebox{-.5\height}{\includegraphics[width=.187\textwidth,height=.14\textheight,keepaspectratio]{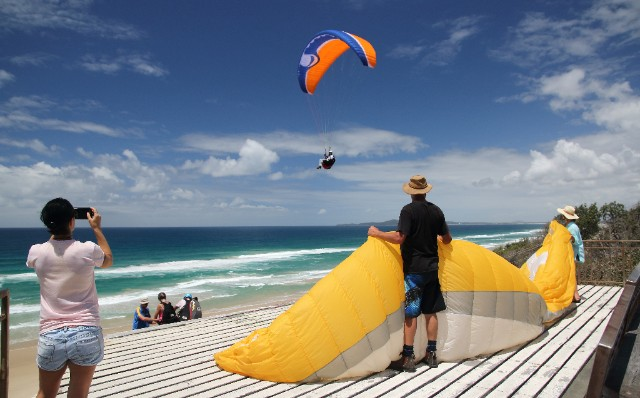}} &
        \raisebox{-.5\height}{\includegraphics[width=.187\textwidth,height=.14\textheight,keepaspectratio]{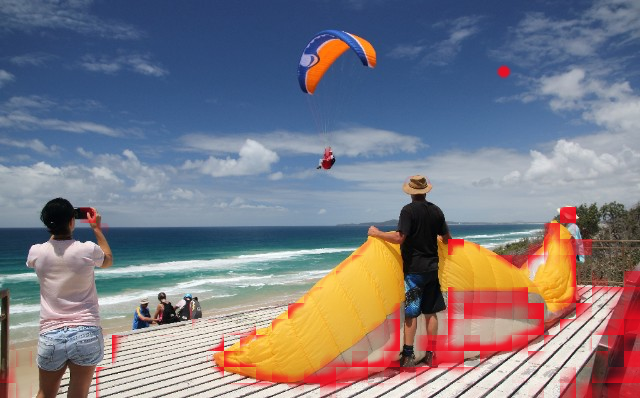}} &
        \raisebox{-.5\height}{\includegraphics[width=.187\textwidth,height=.14\textheight,keepaspectratio]{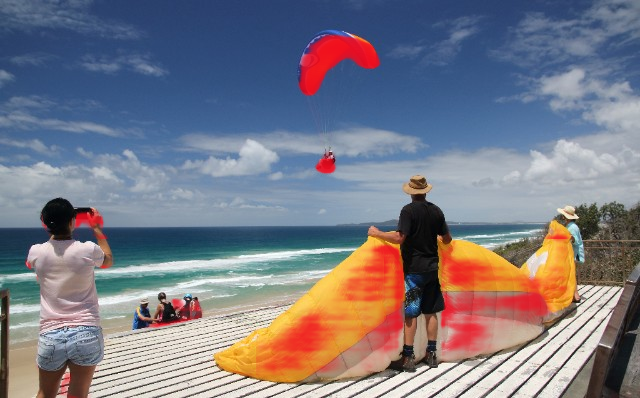}} &
        \raisebox{-.5\height}{\includegraphics[width=.187\textwidth,height=.14\textheight,keepaspectratio]{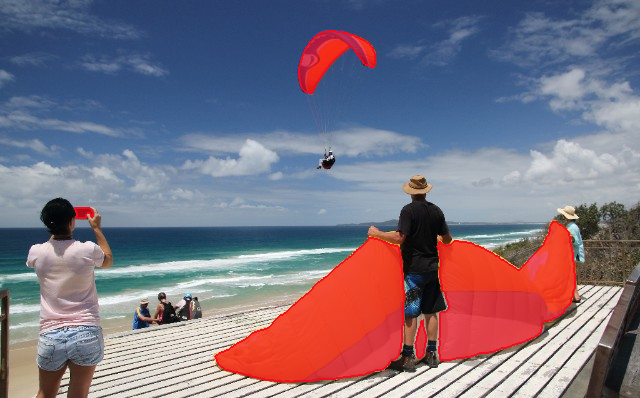}} &
        \raisebox{-.5\height}{\includegraphics[width=.187\textwidth,height=.14\textheight,keepaspectratio]{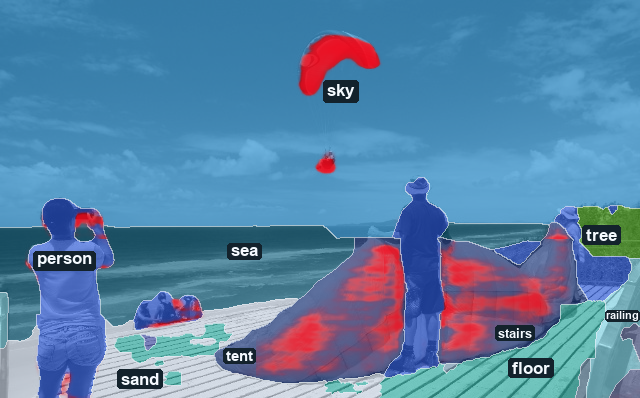}} \\[3pt]%
        \raisebox{-.5\height}{\includegraphics[width=.187\textwidth,height=.14\textheight,keepaspectratio]{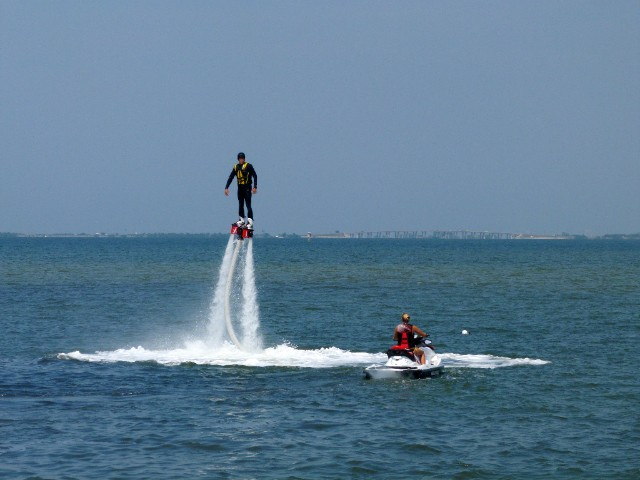}} &
        \raisebox{-.5\height}{\includegraphics[width=.187\textwidth,height=.14\textheight,keepaspectratio]{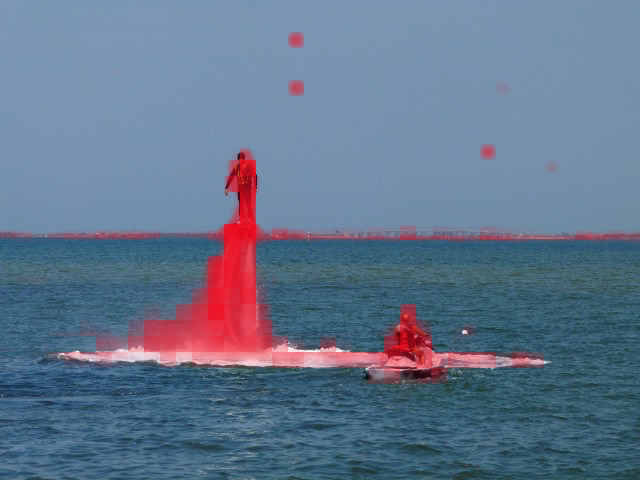}} &
        \raisebox{-.5\height}{\includegraphics[width=.187\textwidth,height=.14\textheight,keepaspectratio]{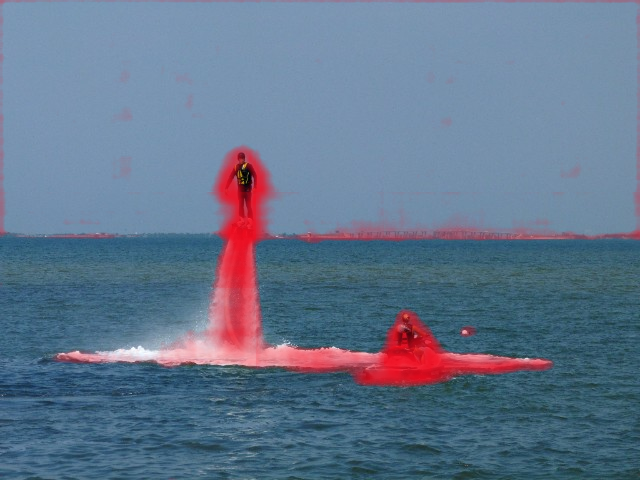}} &
        \raisebox{-.5\height}{\includegraphics[width=.187\textwidth,height=.14\textheight,keepaspectratio]{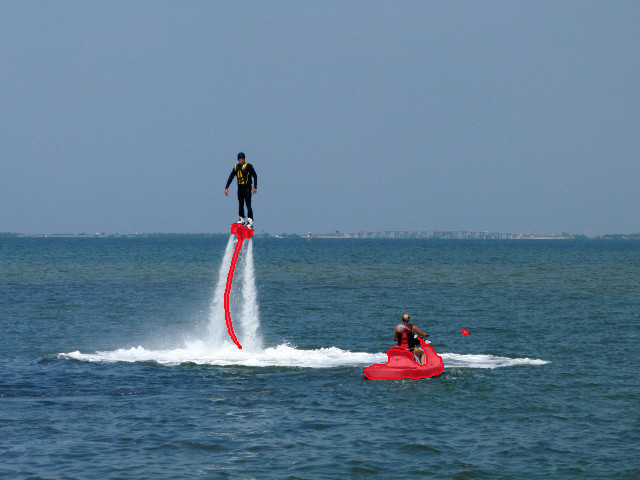}} &
        \raisebox{-.5\height}{\includegraphics[width=.187\textwidth,height=.14\textheight,keepaspectratio]{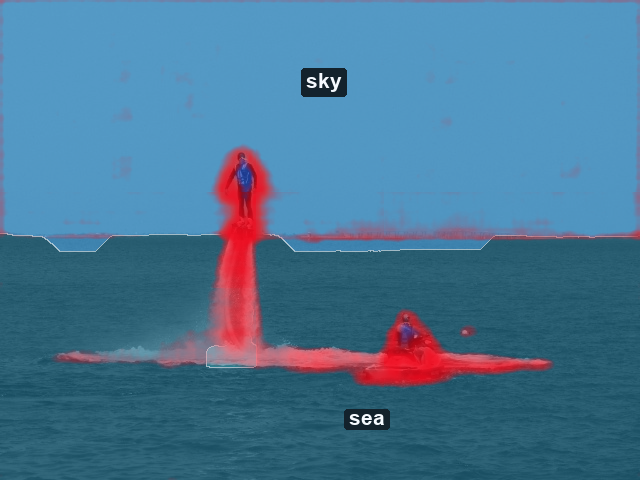}} \\[3pt]%
        \raisebox{-.5\height}{\includegraphics[width=.187\textwidth,height=.14\textheight,keepaspectratio]{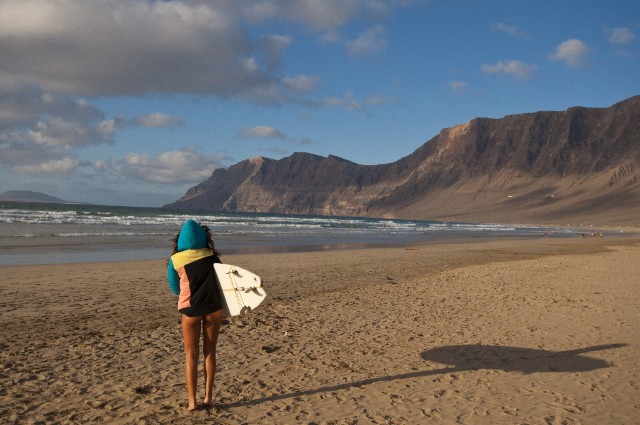}} &
        \raisebox{-.5\height}{\includegraphics[width=.187\textwidth,height=.14\textheight,keepaspectratio]{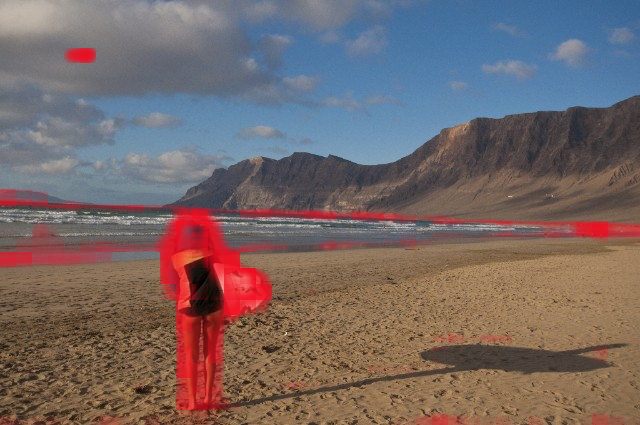}} &
        \raisebox{-.5\height}{\includegraphics[width=.187\textwidth,height=.14\textheight,keepaspectratio]{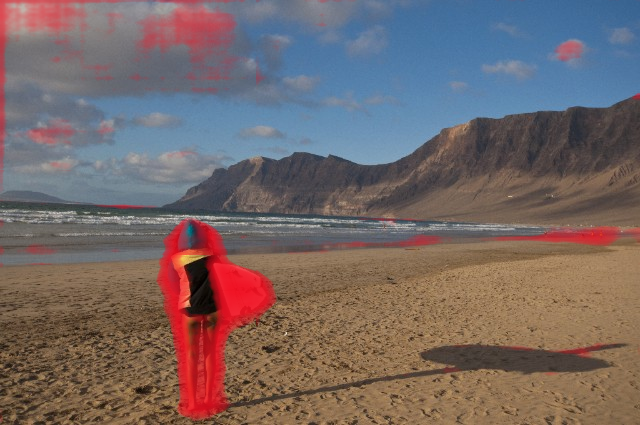}} &
        \raisebox{-.5\height}{\includegraphics[width=.187\textwidth,height=.14\textheight,keepaspectratio]{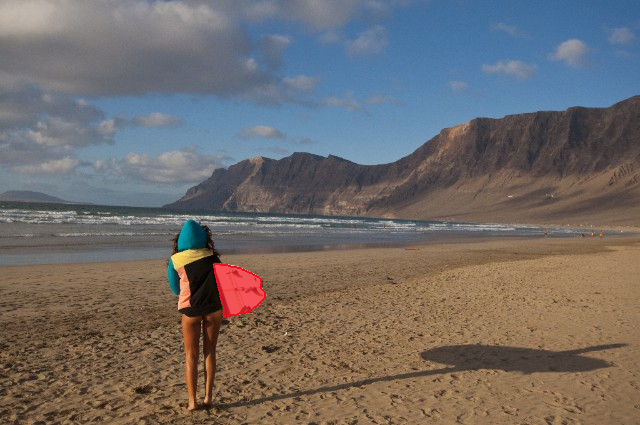}} &
        \raisebox{-.5\height}{\includegraphics[width=.187\textwidth,height=.14\textheight,keepaspectratio]{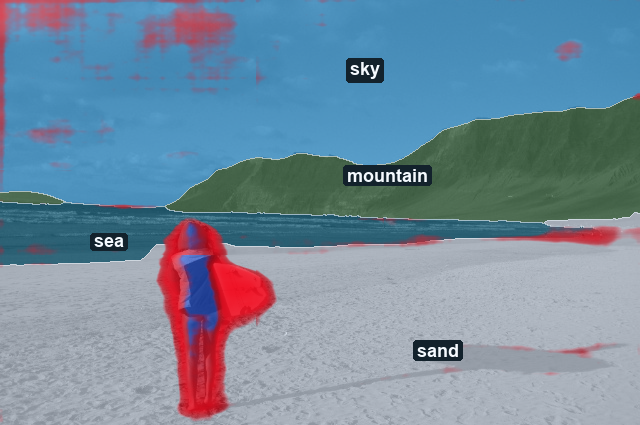}} \\[3pt]%
        \bottomrule
    \end{tabular}
\end{table*}

\begin{table*}[!tp]
    \centering
    \suppAdeContinuation
    \small
    \begin{tabular}{@{}ccccc@{}}
        \suppAdeHeader
        \raisebox{-.5\height}{\includegraphics[width=.187\textwidth,height=.14\textheight,keepaspectratio]{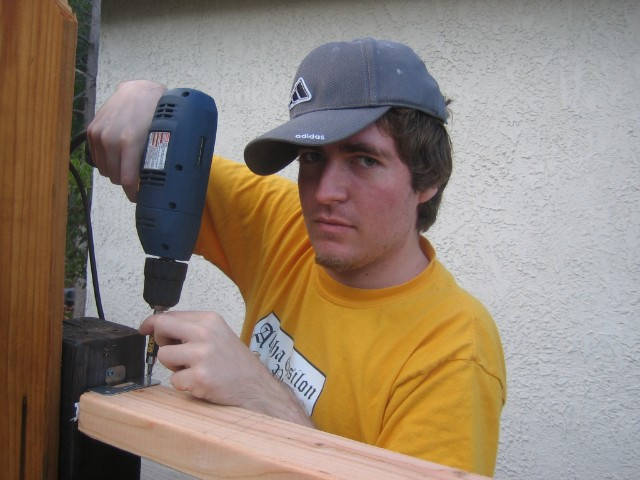}} &
        \raisebox{-.5\height}{\includegraphics[width=.187\textwidth,height=.14\textheight,keepaspectratio]{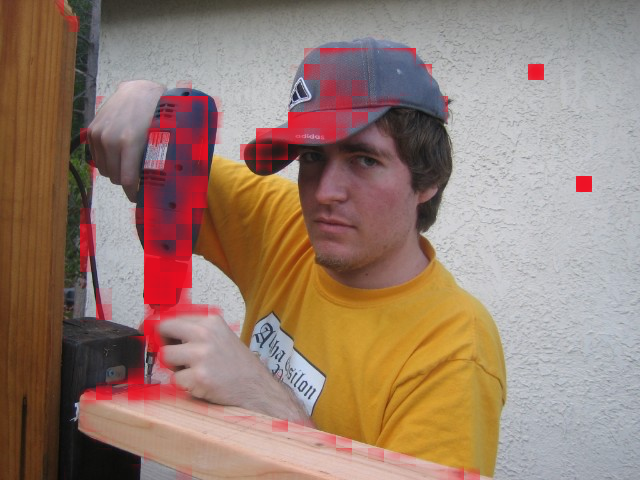}} &
        \raisebox{-.5\height}{\includegraphics[width=.187\textwidth,height=.14\textheight,keepaspectratio]{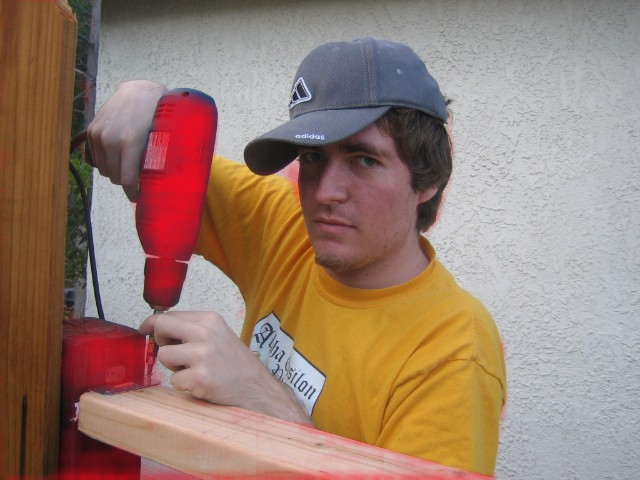}} &
        \raisebox{-.5\height}{\includegraphics[width=.187\textwidth,height=.14\textheight,keepaspectratio]{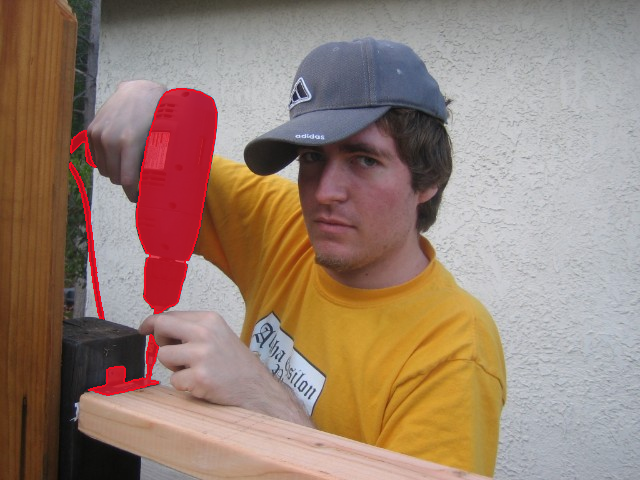}} &
        \raisebox{-.5\height}{\includegraphics[width=.187\textwidth,height=.14\textheight,keepaspectratio]{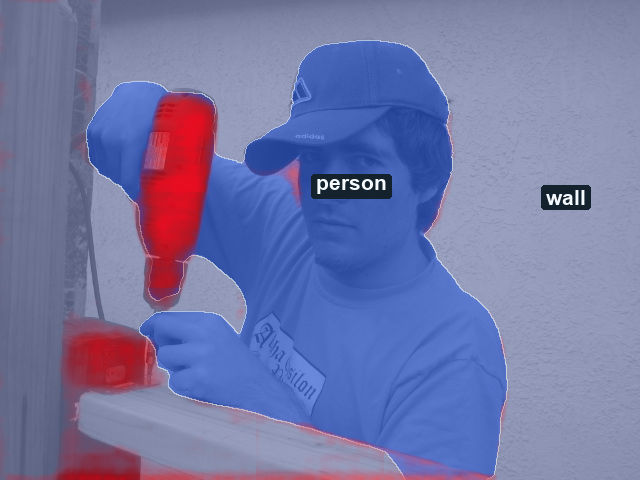}} \\[3pt]%
        \raisebox{-.5\height}{\includegraphics[width=.187\textwidth,height=.14\textheight,keepaspectratio]{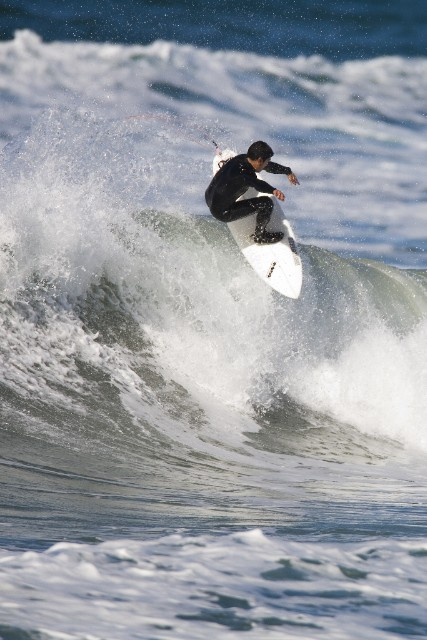}} &
        \raisebox{-.5\height}{\includegraphics[width=.187\textwidth,height=.14\textheight,keepaspectratio]{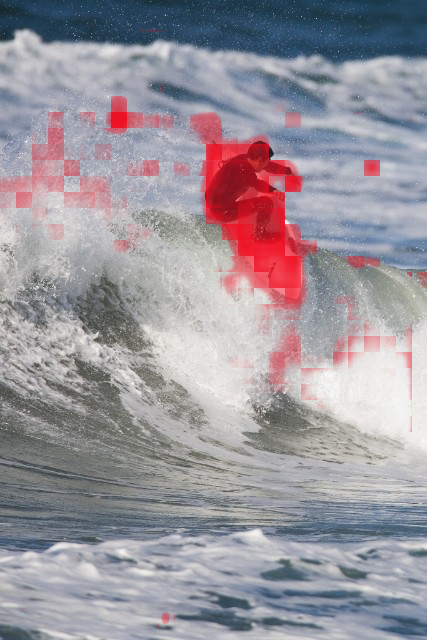}} &
        \raisebox{-.5\height}{\includegraphics[width=.187\textwidth,height=.14\textheight,keepaspectratio]{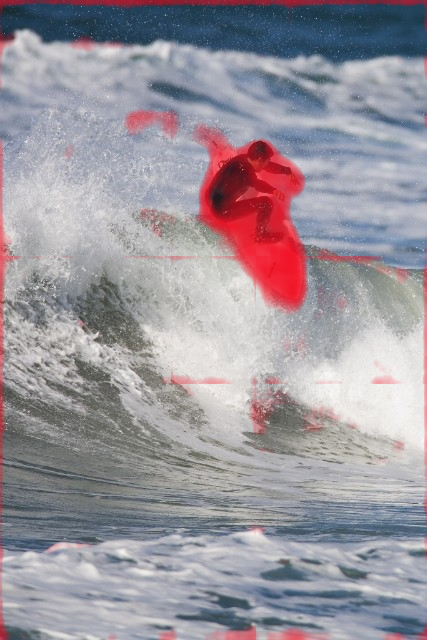}} &
        \raisebox{-.5\height}{\includegraphics[width=.187\textwidth,height=.14\textheight,keepaspectratio]{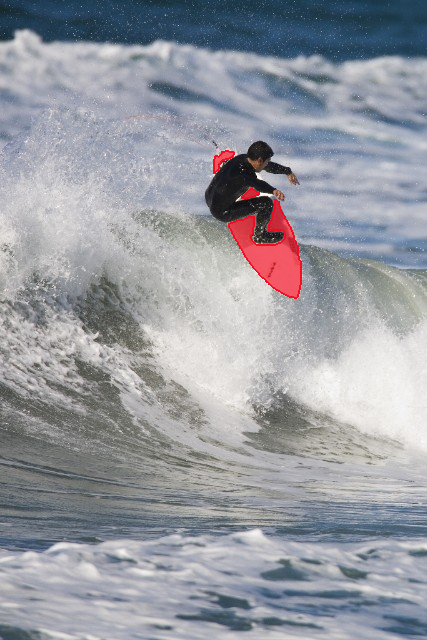}} &
        \raisebox{-.5\height}{\includegraphics[width=.187\textwidth,height=.14\textheight,keepaspectratio]{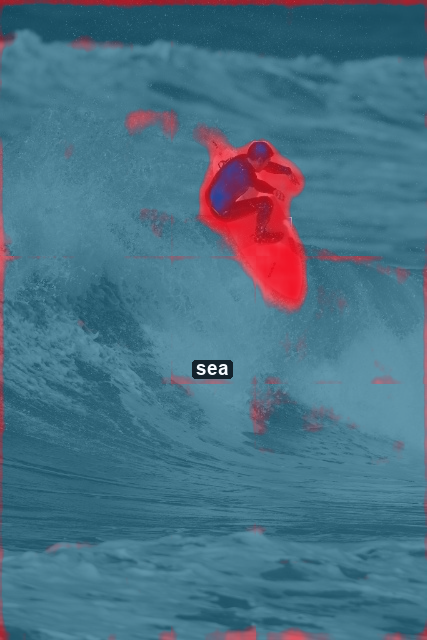}} \\[3pt]%
        \raisebox{-.5\height}{\includegraphics[width=.187\textwidth,height=.14\textheight,keepaspectratio]{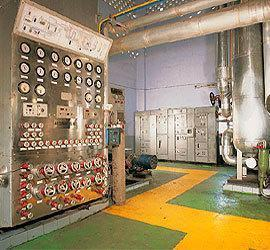}} &
        \raisebox{-.5\height}{\includegraphics[width=.187\textwidth,height=.14\textheight,keepaspectratio]{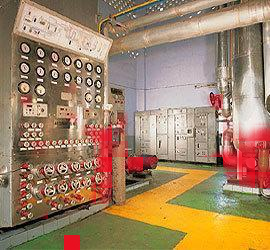}} &
        \raisebox{-.5\height}{\includegraphics[width=.187\textwidth,height=.14\textheight,keepaspectratio]{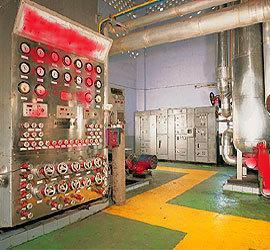}} &
        \raisebox{-.5\height}{\includegraphics[width=.187\textwidth,height=.14\textheight,keepaspectratio]{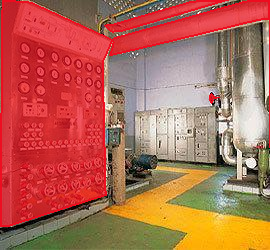}} &
        \raisebox{-.5\height}{\includegraphics[width=.187\textwidth,height=.14\textheight,keepaspectratio]{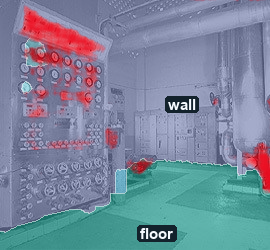}} \\[3pt]%
        \raisebox{-.5\height}{\includegraphics[width=.187\textwidth,height=.14\textheight,keepaspectratio]{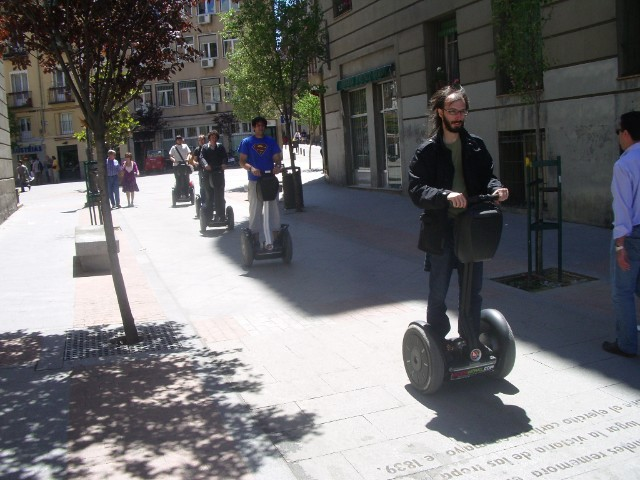}} &
        \raisebox{-.5\height}{\includegraphics[width=.187\textwidth,height=.14\textheight,keepaspectratio]{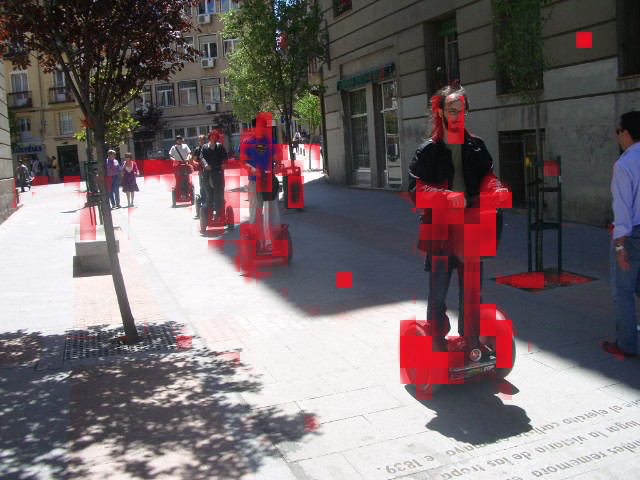}} &
        \raisebox{-.5\height}{\includegraphics[width=.187\textwidth,height=.14\textheight,keepaspectratio]{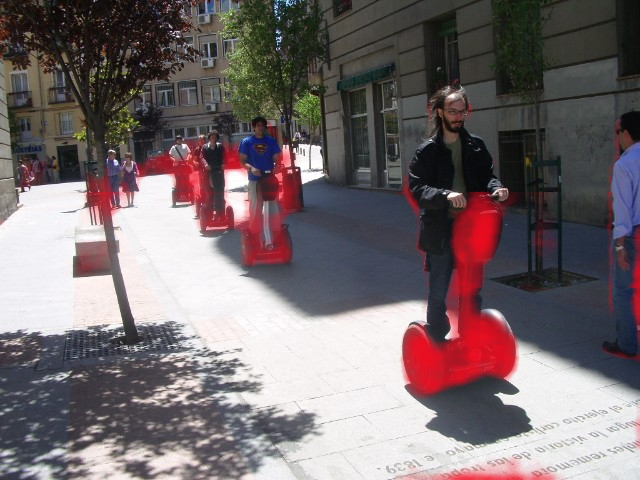}} &
        \raisebox{-.5\height}{\includegraphics[width=.187\textwidth,height=.14\textheight,keepaspectratio]{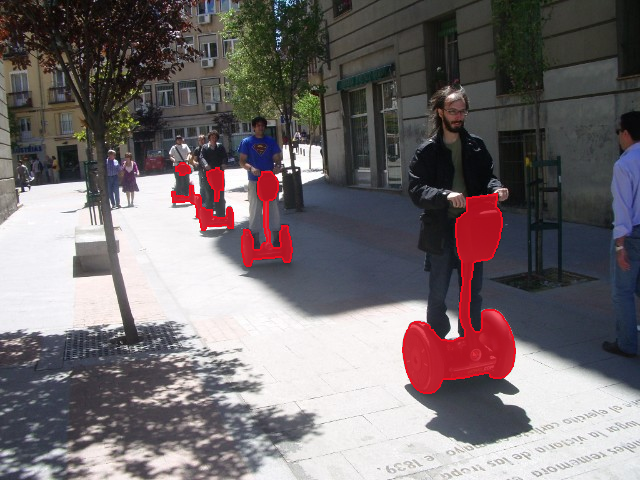}} &
        \raisebox{-.5\height}{\includegraphics[width=.187\textwidth,height=.14\textheight,keepaspectratio]{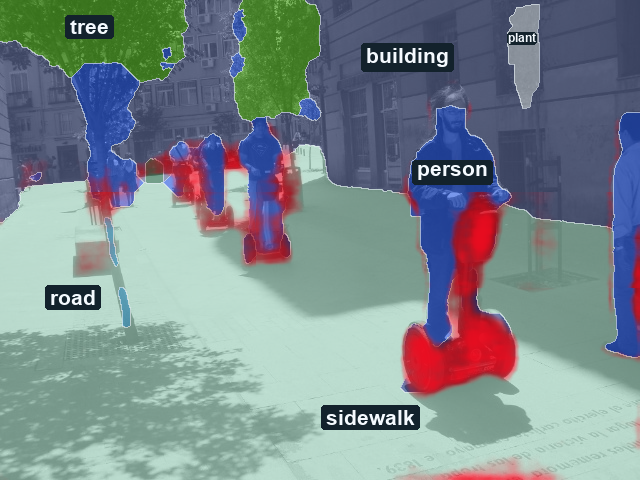}} \\[3pt]%
        \raisebox{-.5\height}{\includegraphics[width=.187\textwidth,height=.14\textheight,keepaspectratio]{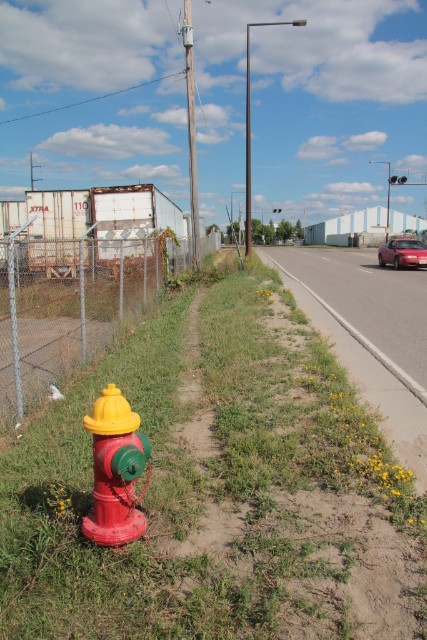}} &
        \raisebox{-.5\height}{\includegraphics[width=.187\textwidth,height=.14\textheight,keepaspectratio]{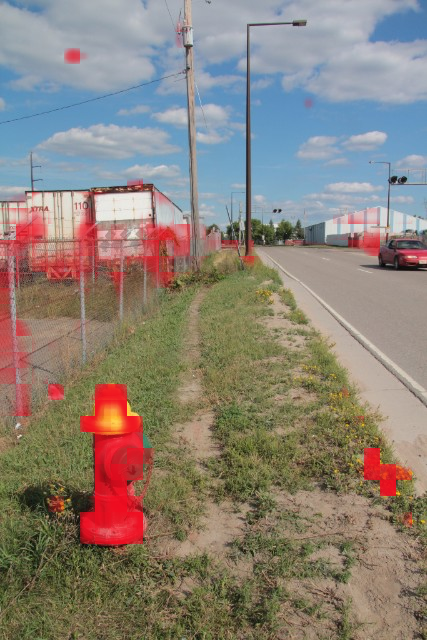}} &
        \raisebox{-.5\height}{\includegraphics[width=.187\textwidth,height=.14\textheight,keepaspectratio]{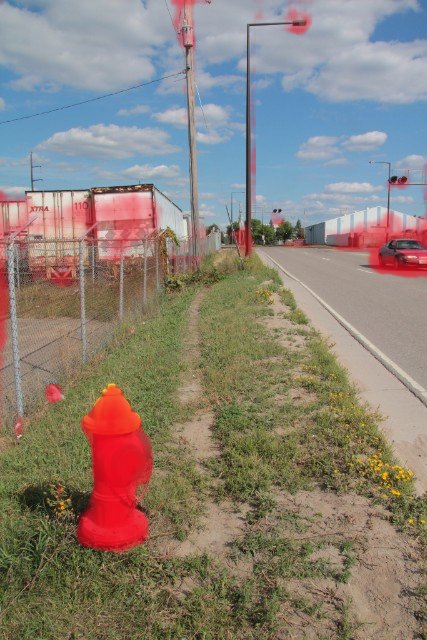}} &
        \raisebox{-.5\height}{\includegraphics[width=.187\textwidth,height=.14\textheight,keepaspectratio]{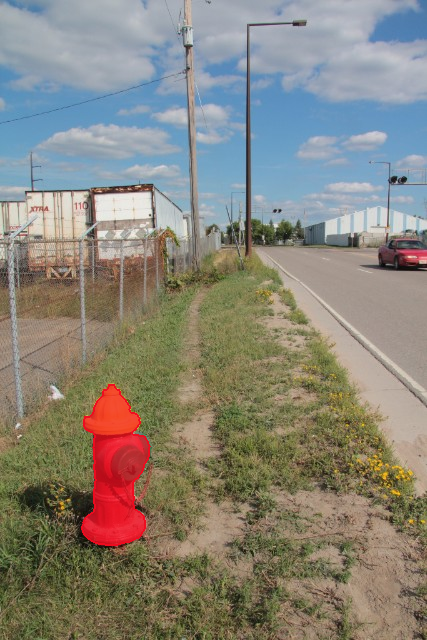}} &
        \raisebox{-.5\height}{\includegraphics[width=.187\textwidth,height=.14\textheight,keepaspectratio]{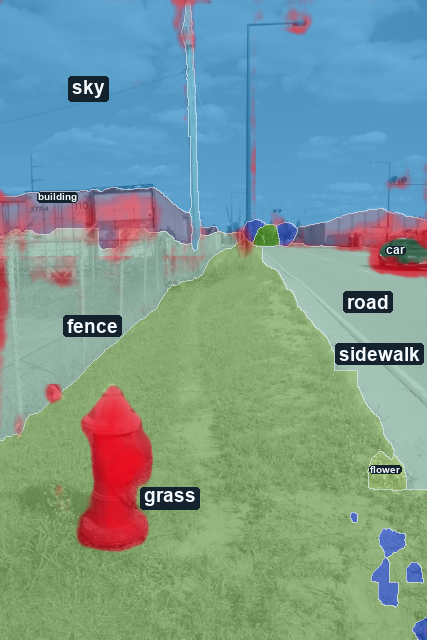}} \\[3pt]%
    
        \bottomrule
    \end{tabular}
\end{table*}

\begin{table*}[!tp]
    \centering
    \caption{Road Anomaly examples between our method and UEM~\cite{UEM}. Red shows high anomaly scores in the prediction columns and annotated anomalies in the ground-truth column.}
    \label{tab:supp_road_anomaly}
    \small
    \begin{tabular}{@{}cccc@{}}
        \suppRoadHeader
        \raisebox{-.5\height}{\includegraphics[width=.237\textwidth,height=.14\textheight,keepaspectratio]{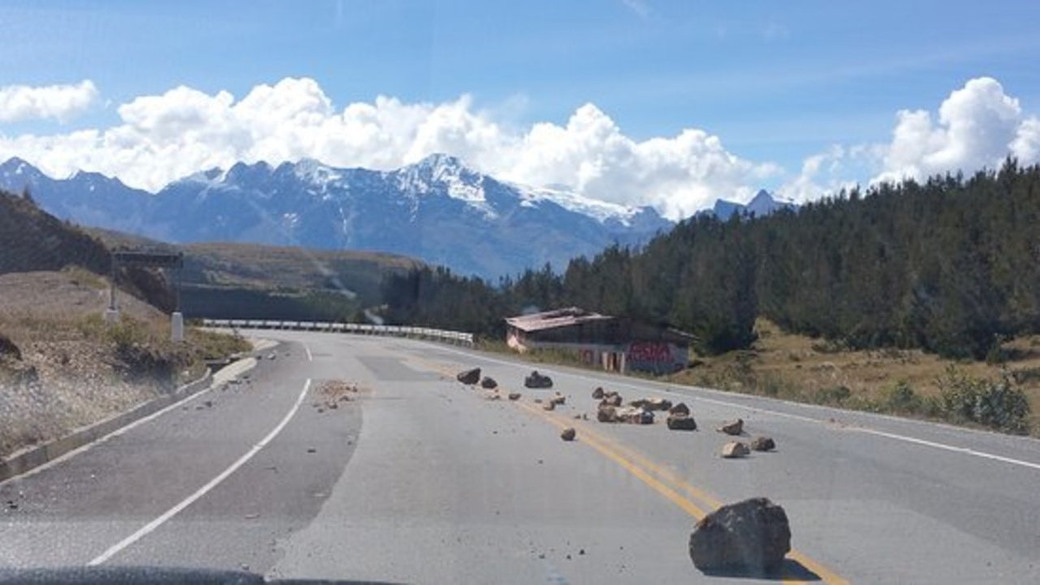}} &
        \raisebox{-.5\height}{\includegraphics[width=.237\textwidth,height=.14\textheight,keepaspectratio]{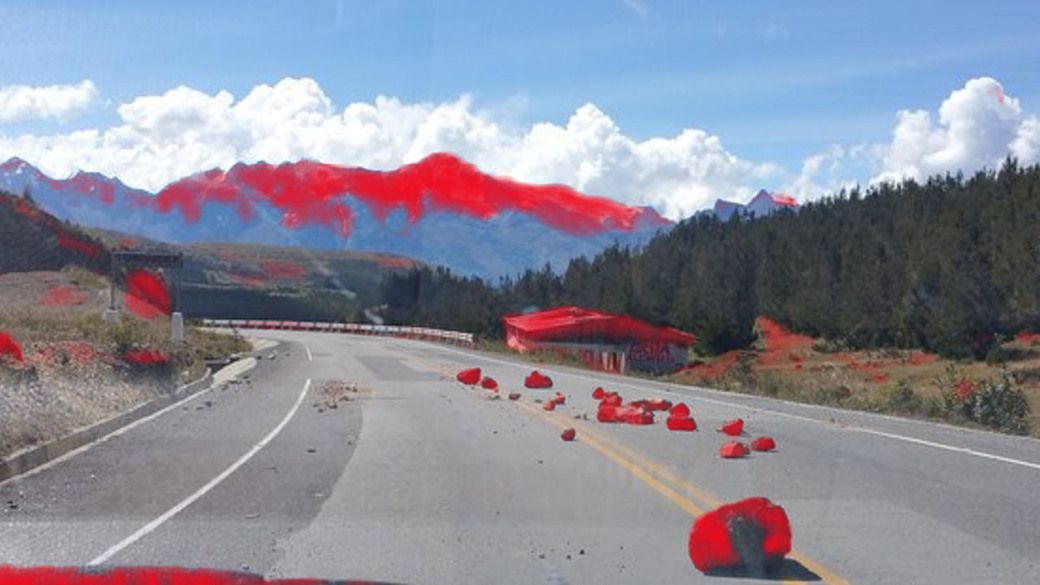}} &
        \raisebox{-.5\height}{\includegraphics[width=.237\textwidth,height=.14\textheight,keepaspectratio]{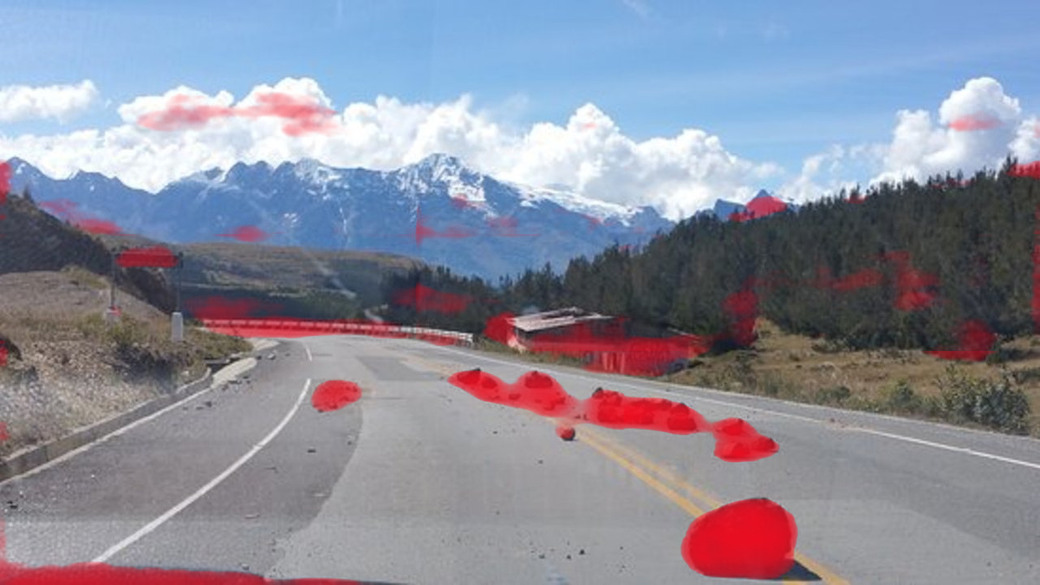}} &
        \raisebox{-.5\height}{\includegraphics[width=.237\textwidth,height=.14\textheight,keepaspectratio]{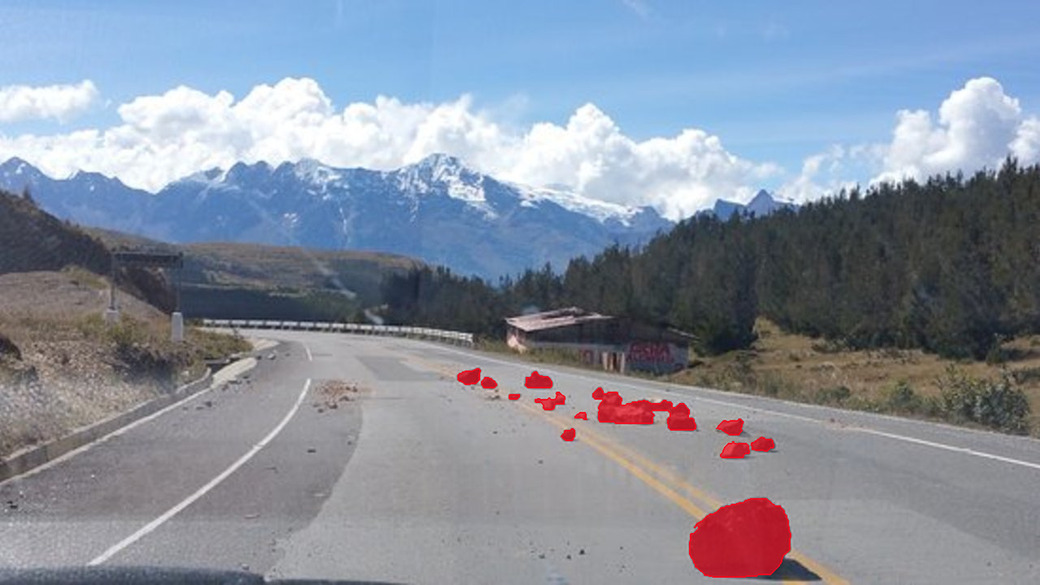}} \\[3pt]%
        \raisebox{-.5\height}{\includegraphics[width=.237\textwidth,height=.14\textheight,keepaspectratio]{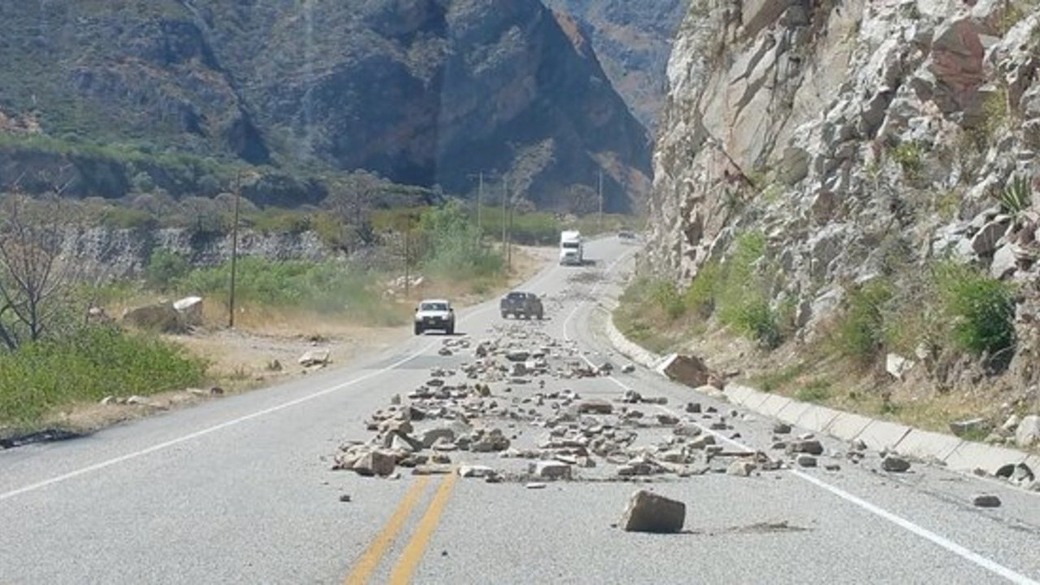}} &
        \raisebox{-.5\height}{\includegraphics[width=.237\textwidth,height=.14\textheight,keepaspectratio]{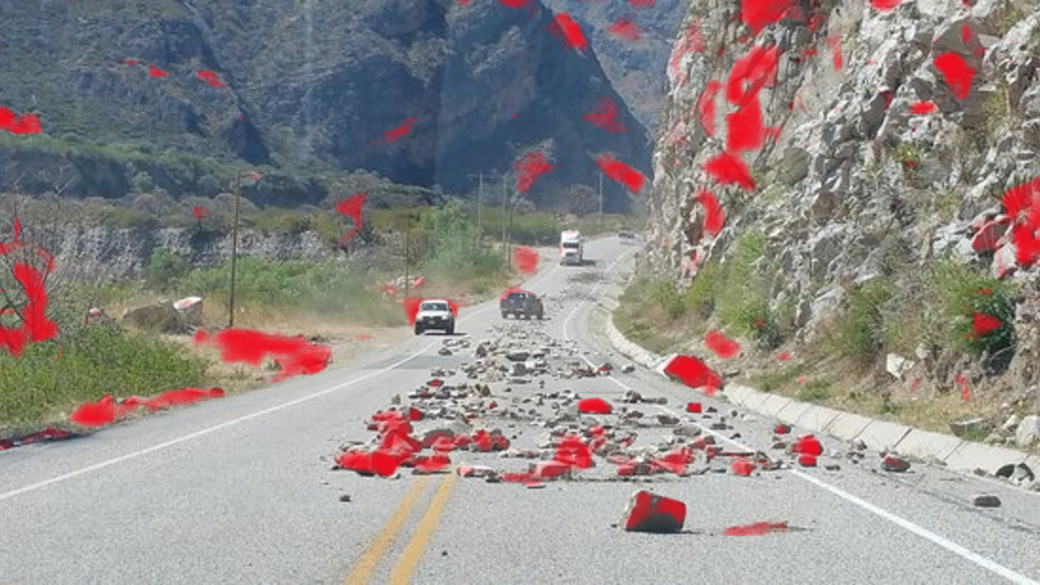}} &
        \raisebox{-.5\height}{\includegraphics[width=.237\textwidth,height=.14\textheight,keepaspectratio]{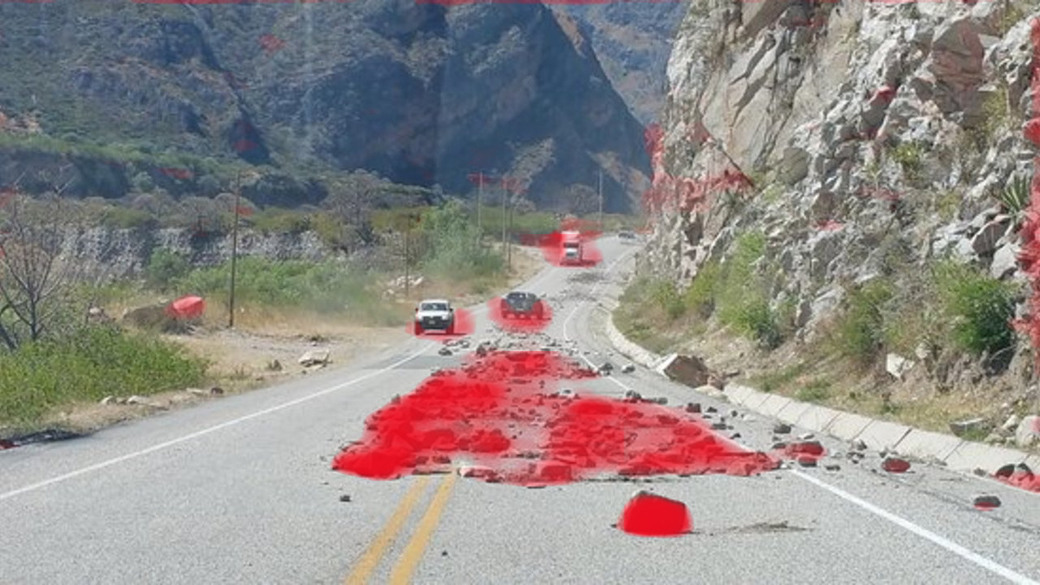}} &
        \raisebox{-.5\height}{\includegraphics[width=.237\textwidth,height=.14\textheight,keepaspectratio]{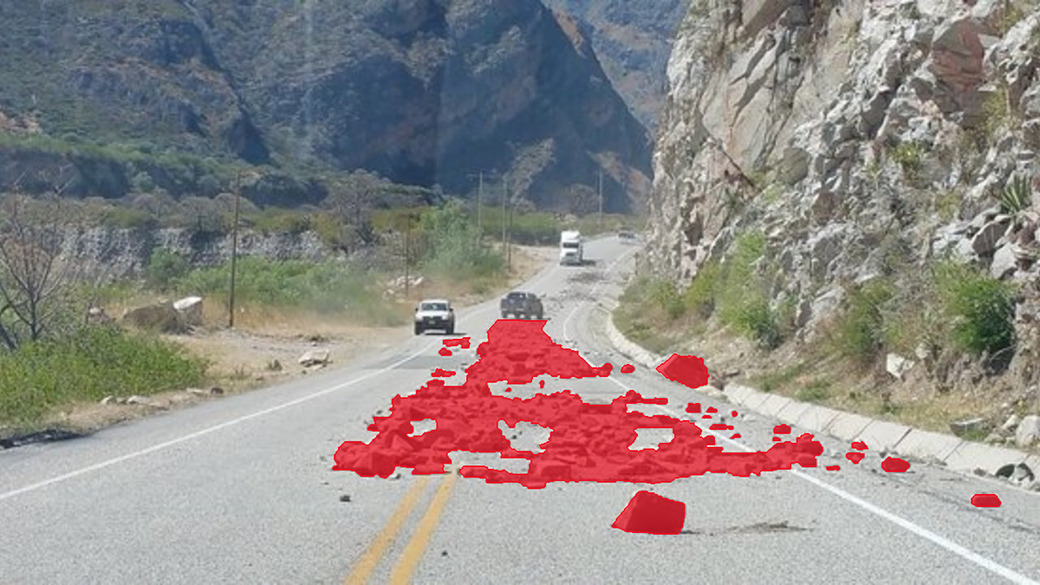}} \\[3pt]%
        \raisebox{-.5\height}{\includegraphics[width=.237\textwidth,height=.14\textheight,keepaspectratio]{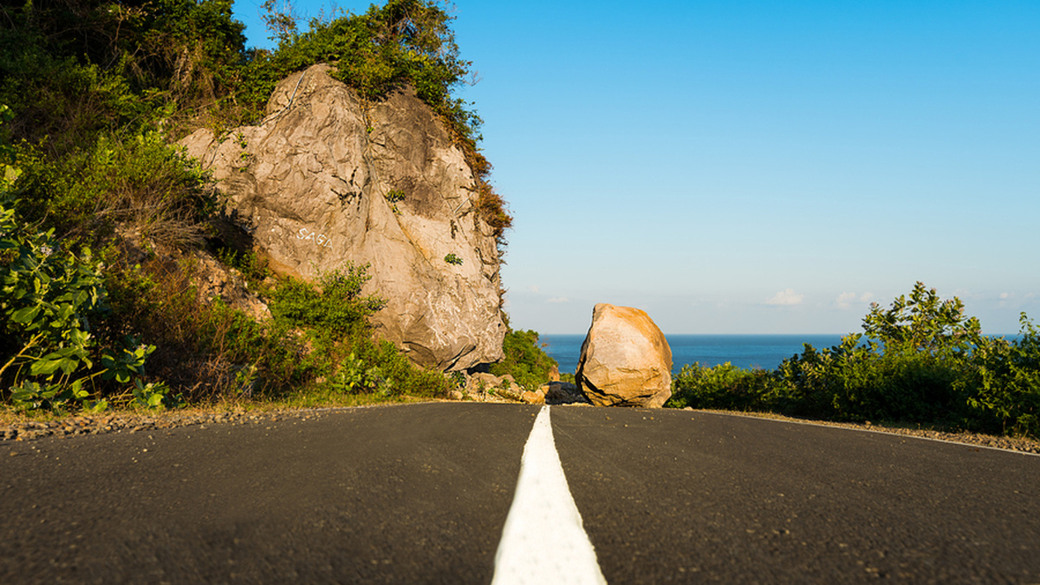}} &
        \raisebox{-.5\height}{\includegraphics[width=.237\textwidth,height=.14\textheight,keepaspectratio]{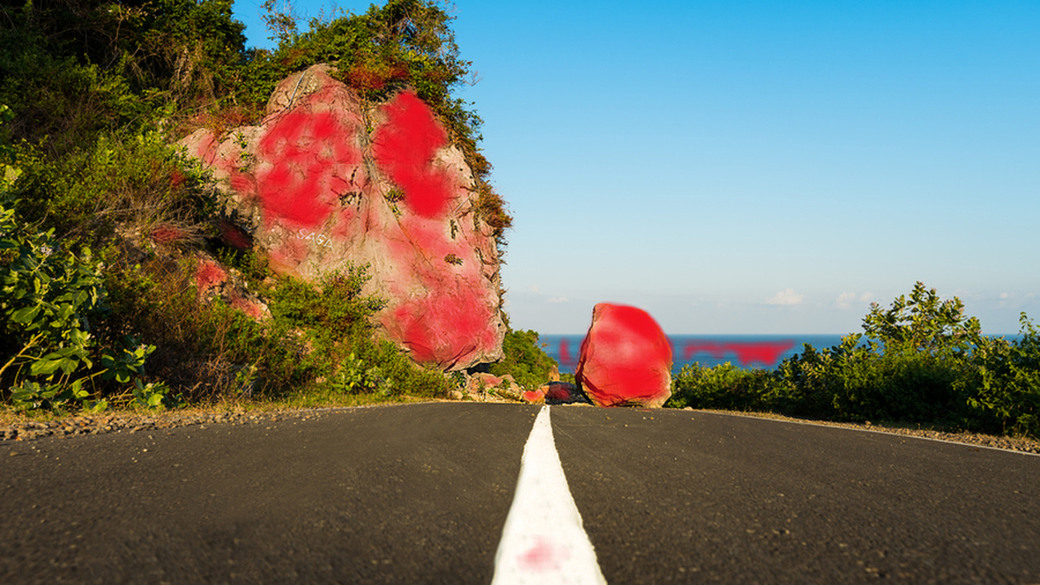}} &
        \raisebox{-.5\height}{\includegraphics[width=.237\textwidth,height=.14\textheight,keepaspectratio]{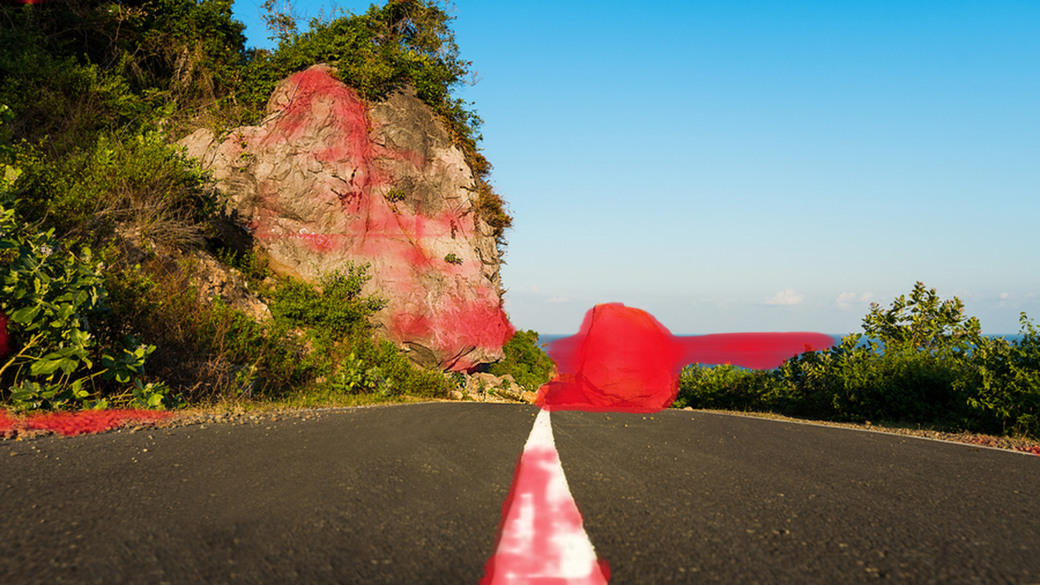}} &
        \raisebox{-.5\height}{\includegraphics[width=.237\textwidth,height=.14\textheight,keepaspectratio]{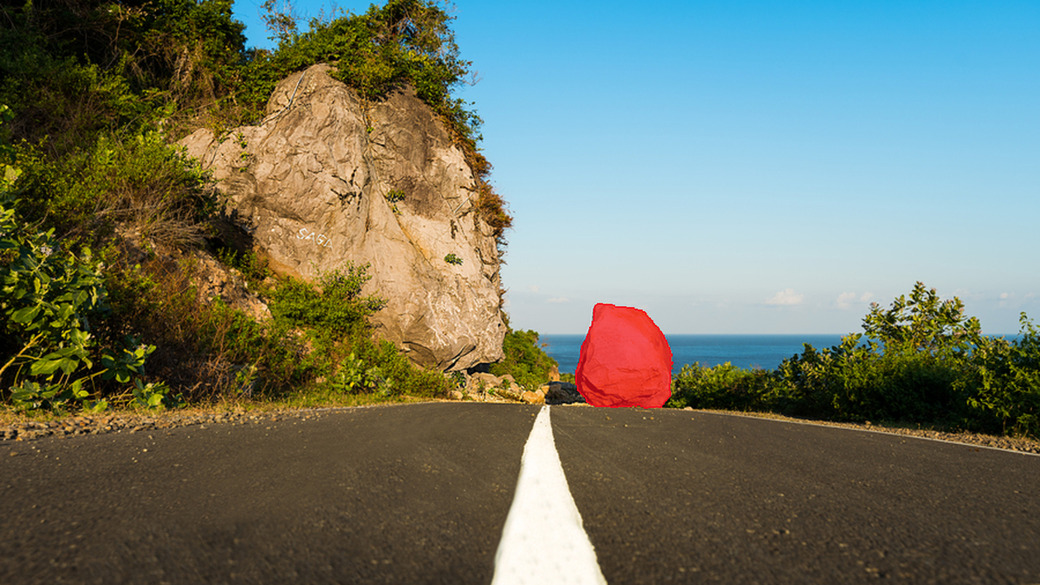}} \\[3pt]%
        \raisebox{-.5\height}{\includegraphics[width=.237\textwidth,height=.14\textheight,keepaspectratio]{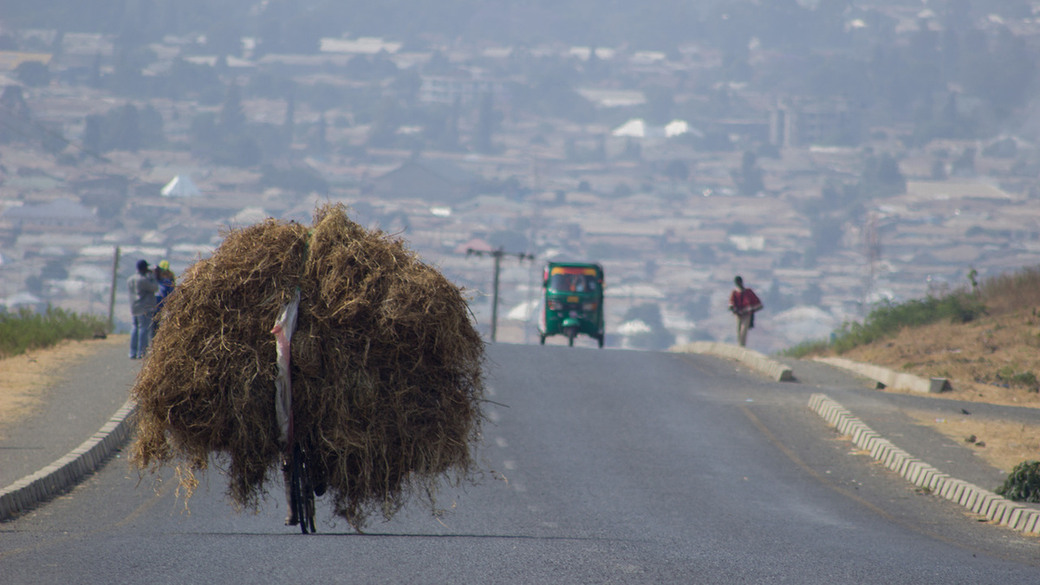}} &
        \raisebox{-.5\height}{\includegraphics[width=.237\textwidth,height=.14\textheight,keepaspectratio]{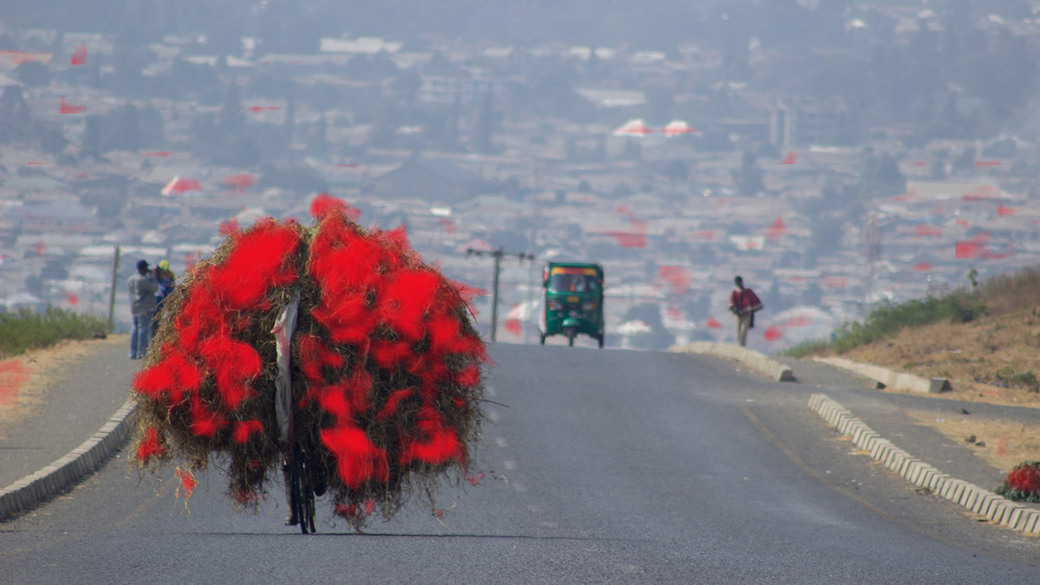}} &
        \raisebox{-.5\height}{\includegraphics[width=.237\textwidth,height=.14\textheight,keepaspectratio]{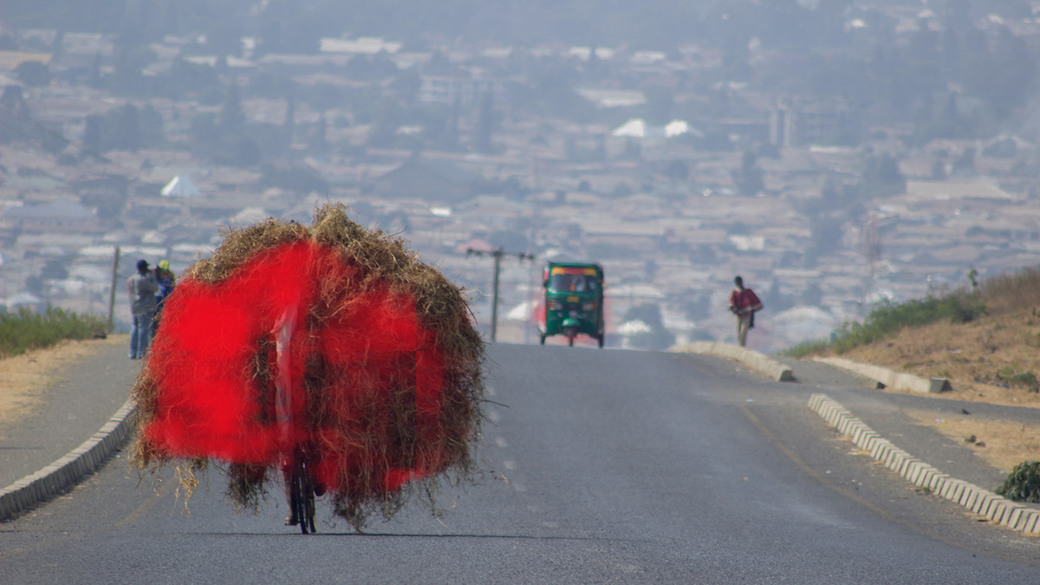}} &
        \raisebox{-.5\height}{\includegraphics[width=.237\textwidth,height=.14\textheight,keepaspectratio]{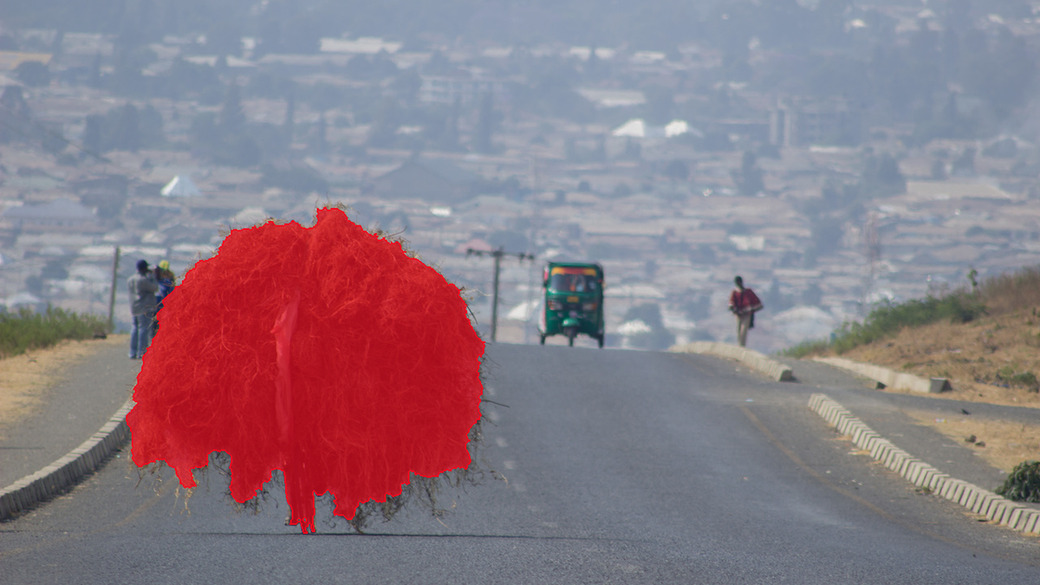}} \\[3pt]%
        \raisebox{-.5\height}{\includegraphics[width=.237\textwidth,height=.14\textheight,keepaspectratio]{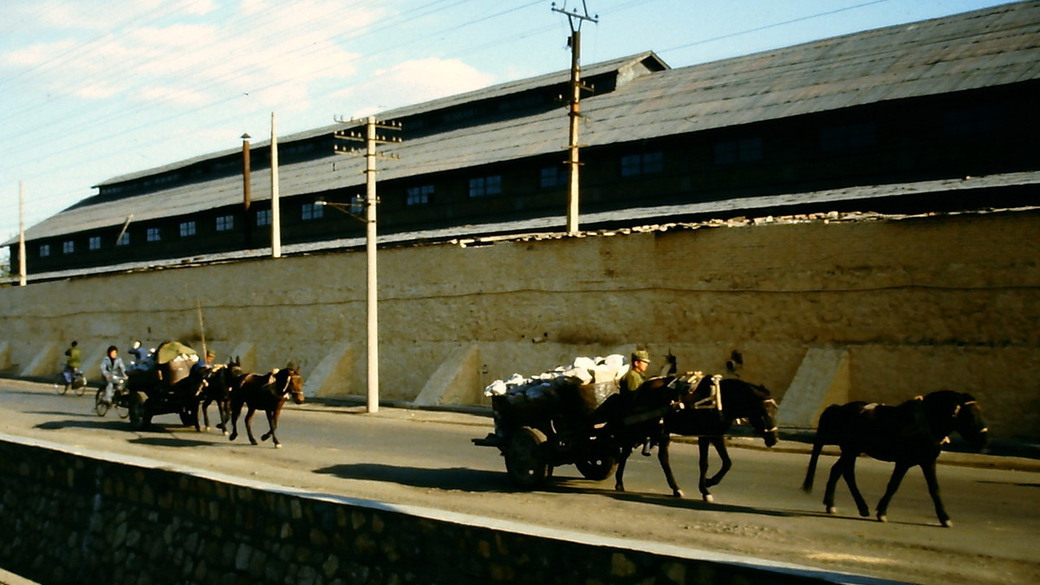}} &
        \raisebox{-.5\height}{\includegraphics[width=.237\textwidth,height=.14\textheight,keepaspectratio]{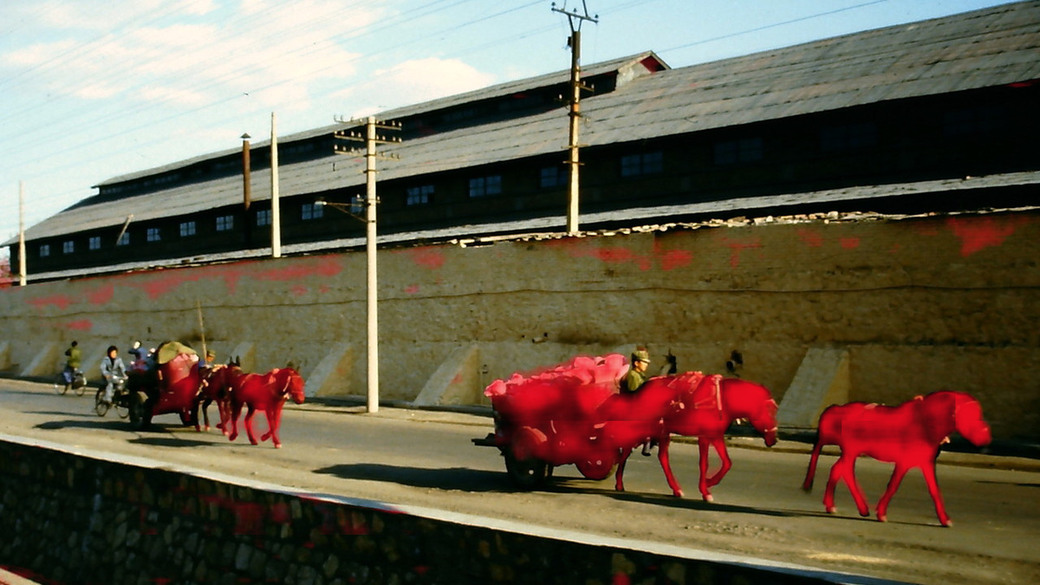}} &
        \raisebox{-.5\height}{\includegraphics[width=.237\textwidth,height=.14\textheight,keepaspectratio]{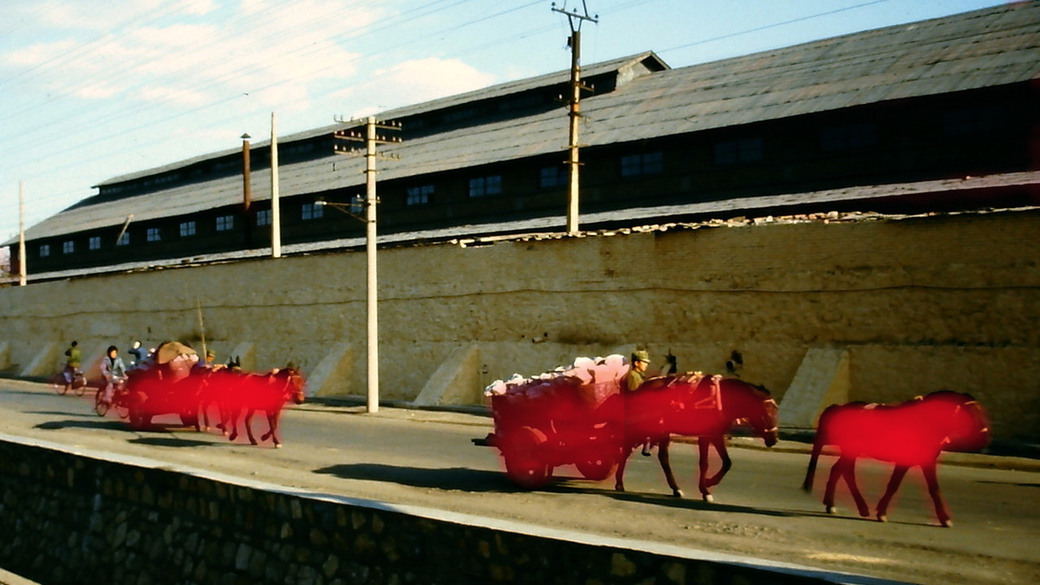}} &
        \raisebox{-.5\height}{\includegraphics[width=.237\textwidth,height=.14\textheight,keepaspectratio]{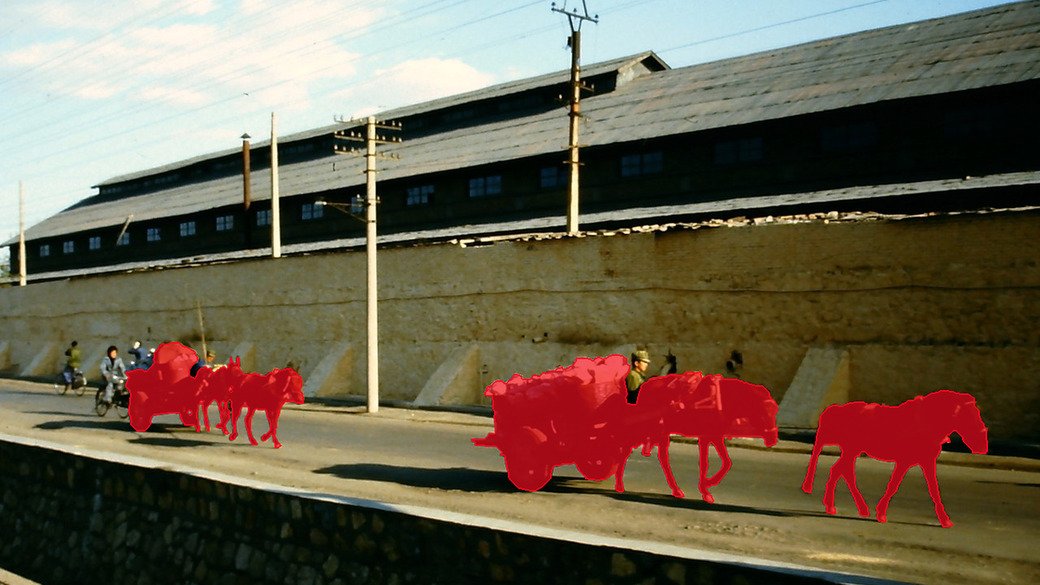}} \\[3pt]%
        \bottomrule
    \end{tabular}
\end{table*}

\begin{table*}[!tp]
    \centering
    \caption{Mapillary-POC comparisons between our method and UEM. Red shows high anomaly scores in the prediction columns and annotated anomalies in the ground-truth column.}
    \label{tab:supp_mapillary_poc}
    \small
    \begin{tabular}{@{}cccc@{}}
        \suppRoadHeader
        \raisebox{-.5\height}{\includegraphics[width=.237\textwidth,height=.14\textheight,keepaspectratio]{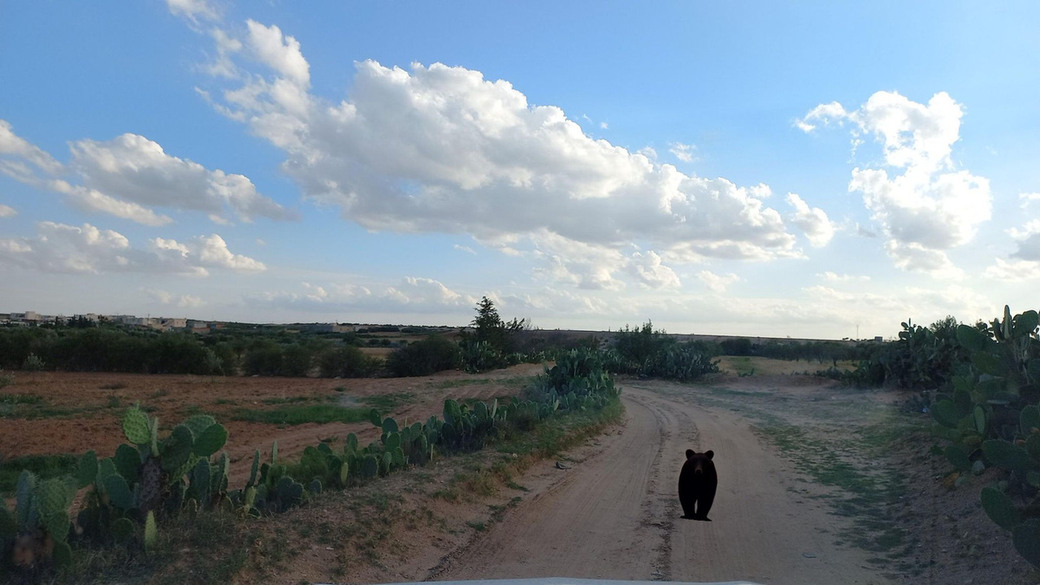}} &
        \raisebox{-.5\height}{\includegraphics[width=.237\textwidth,height=.14\textheight,keepaspectratio]{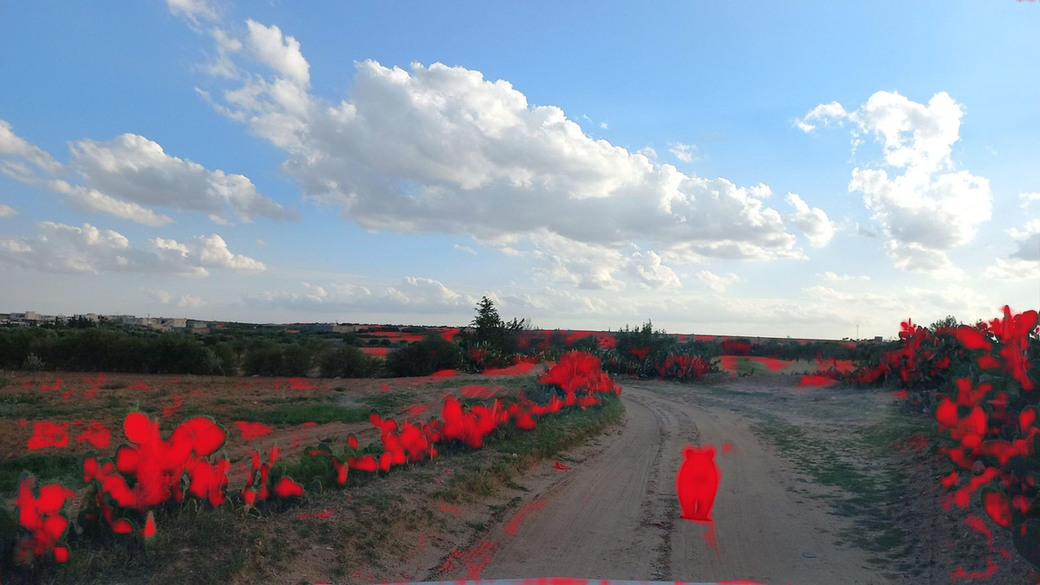}} &
        \raisebox{-.5\height}{\includegraphics[width=.237\textwidth,height=.14\textheight,keepaspectratio]{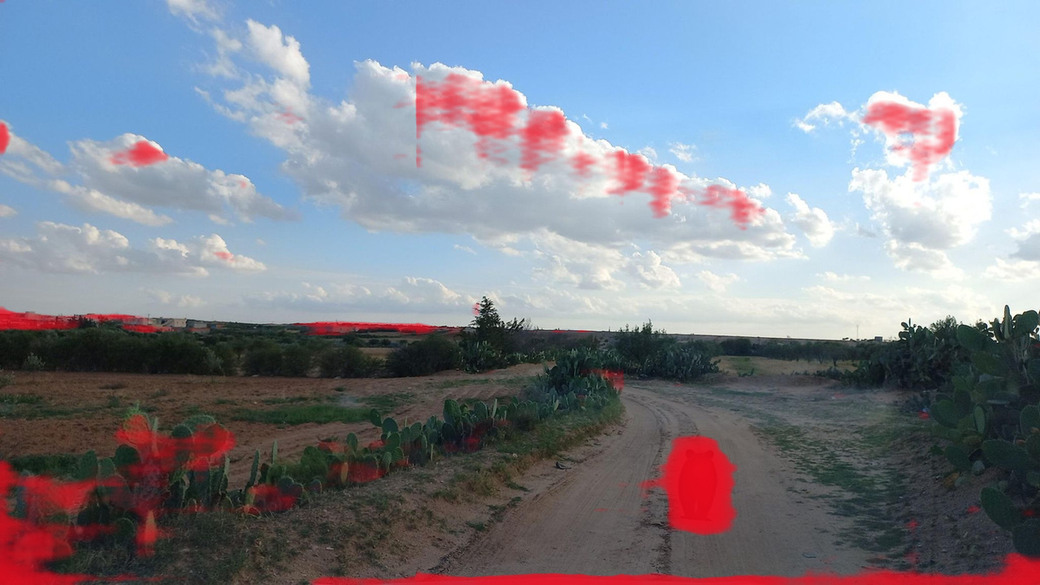}} &
        \raisebox{-.5\height}{\includegraphics[width=.237\textwidth,height=.14\textheight,keepaspectratio]{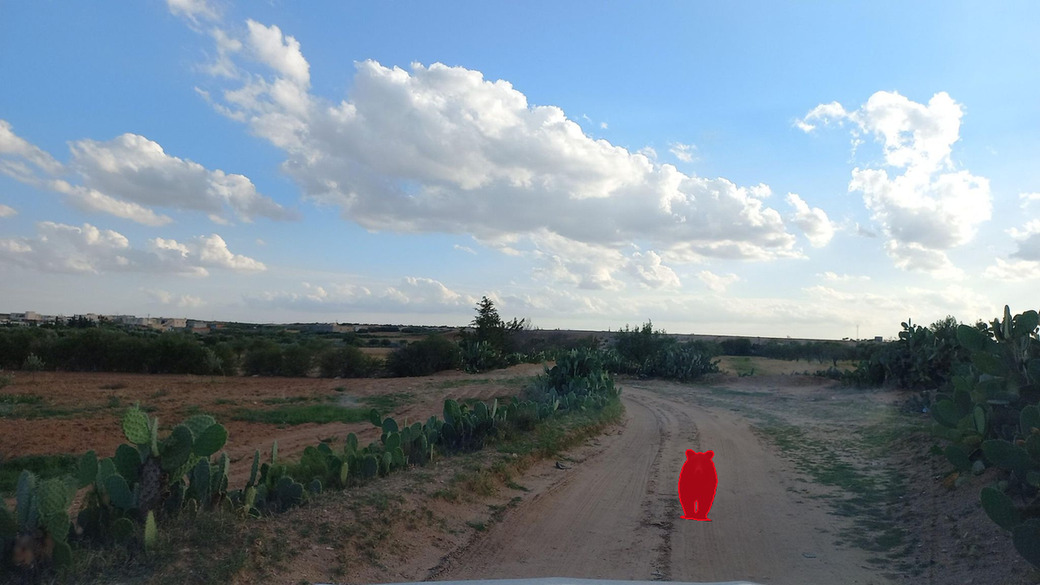}} \\[3pt]%
        \raisebox{-.5\height}{\includegraphics[width=.237\textwidth,height=.14\textheight,keepaspectratio]{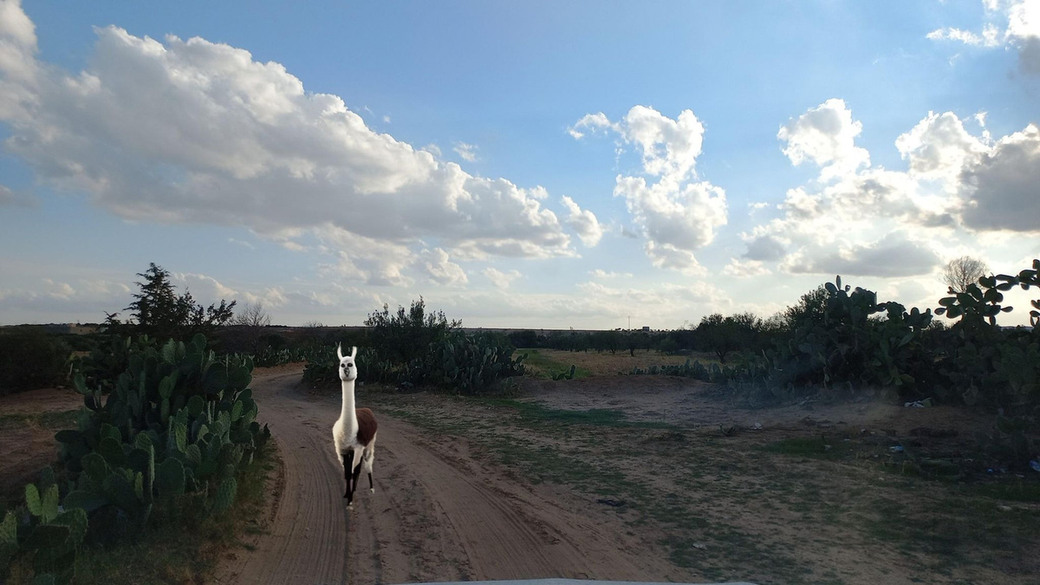}} &
        \raisebox{-.5\height}{\includegraphics[width=.237\textwidth,height=.14\textheight,keepaspectratio]{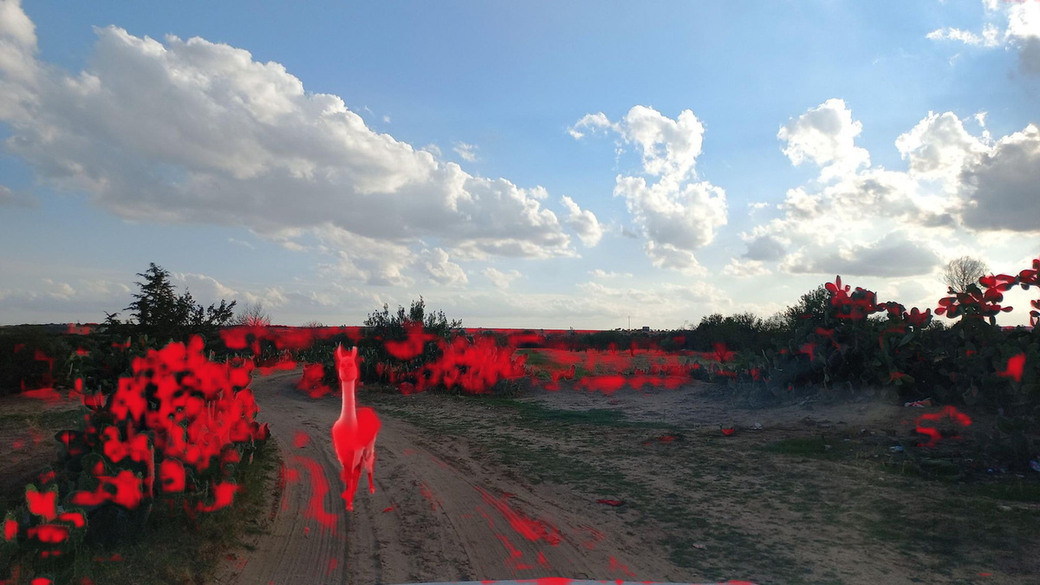}} &
        \raisebox{-.5\height}{\includegraphics[width=.237\textwidth,height=.14\textheight,keepaspectratio]{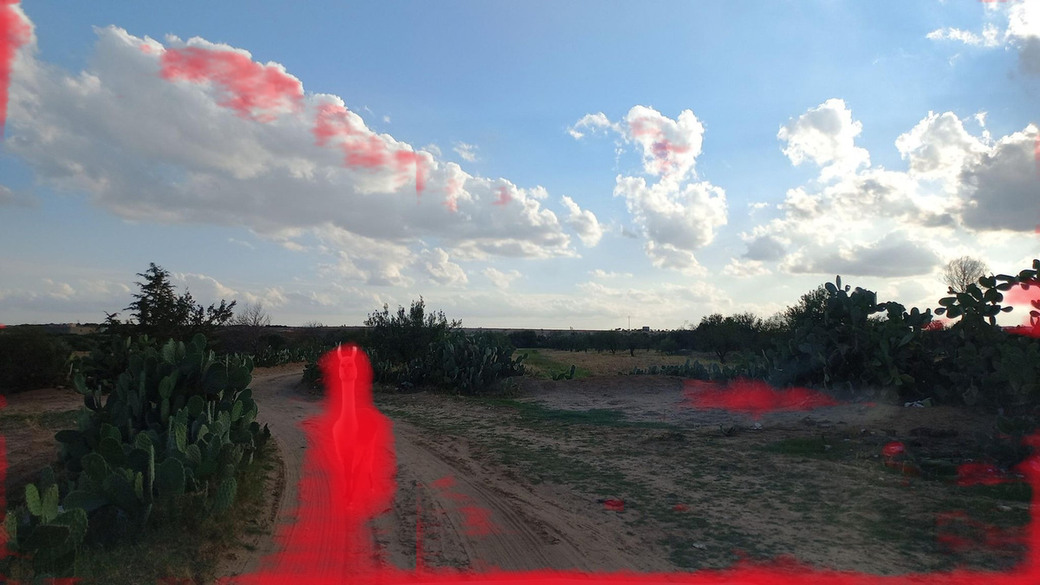}} &
        \raisebox{-.5\height}{\includegraphics[width=.237\textwidth,height=.14\textheight,keepaspectratio]{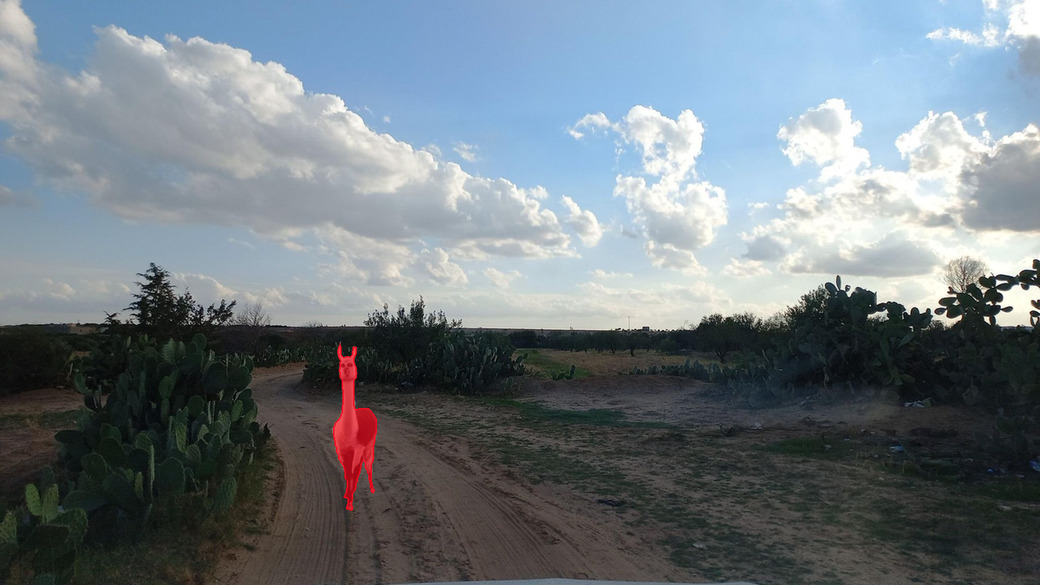}} \\[3pt]%
        \raisebox{-.5\height}{\includegraphics[width=.237\textwidth,height=.14\textheight,keepaspectratio]{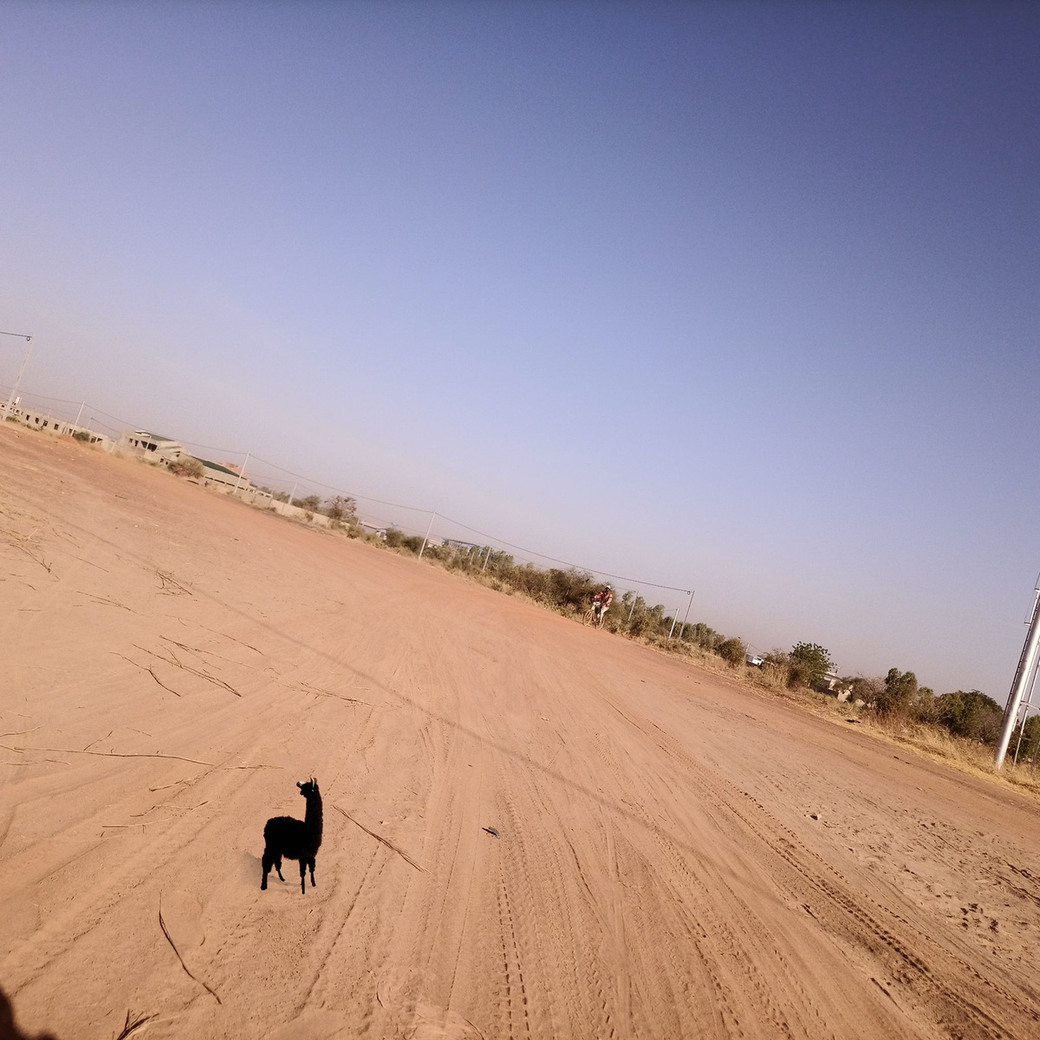}} &
        \raisebox{-.5\height}{\includegraphics[width=.237\textwidth,height=.14\textheight,keepaspectratio]{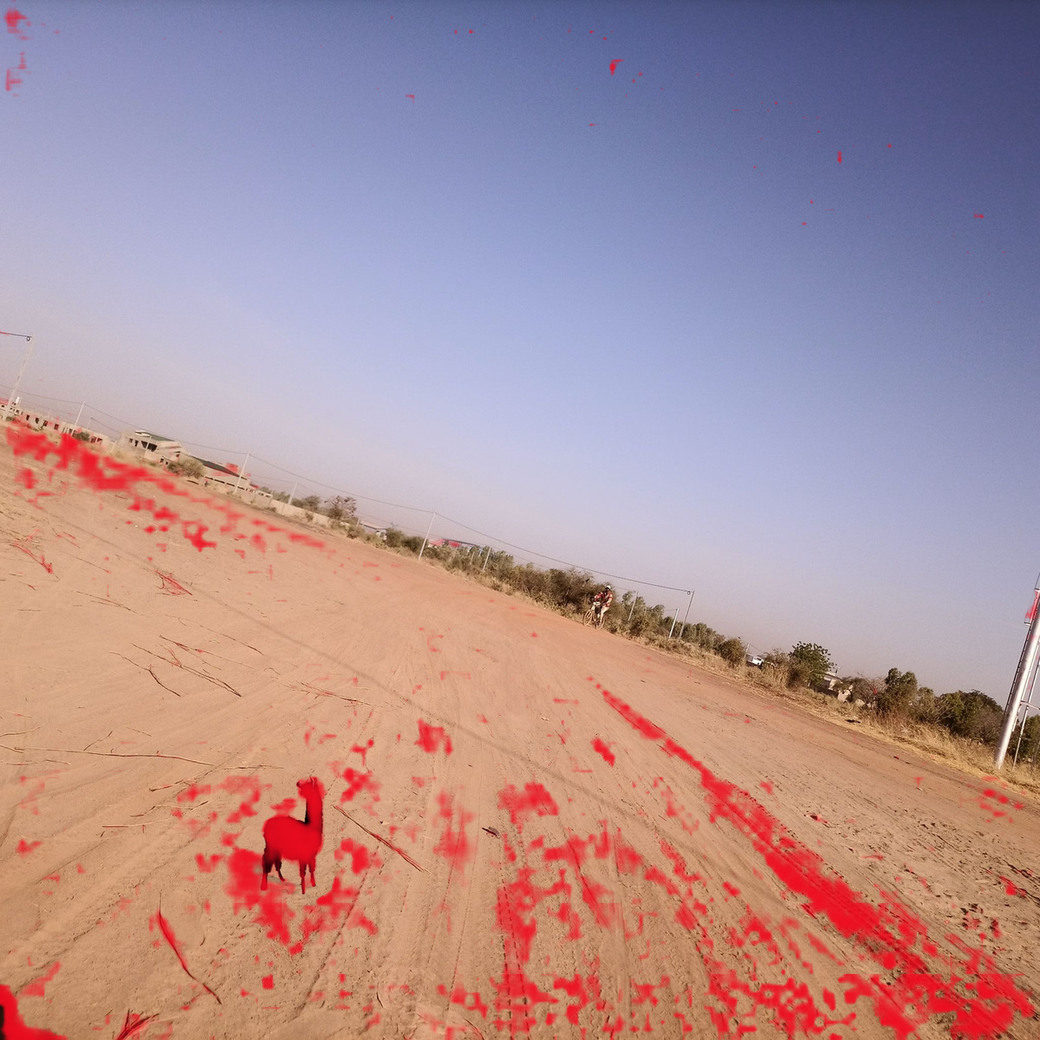}} &
        \raisebox{-.5\height}{\includegraphics[width=.237\textwidth,height=.14\textheight,keepaspectratio]{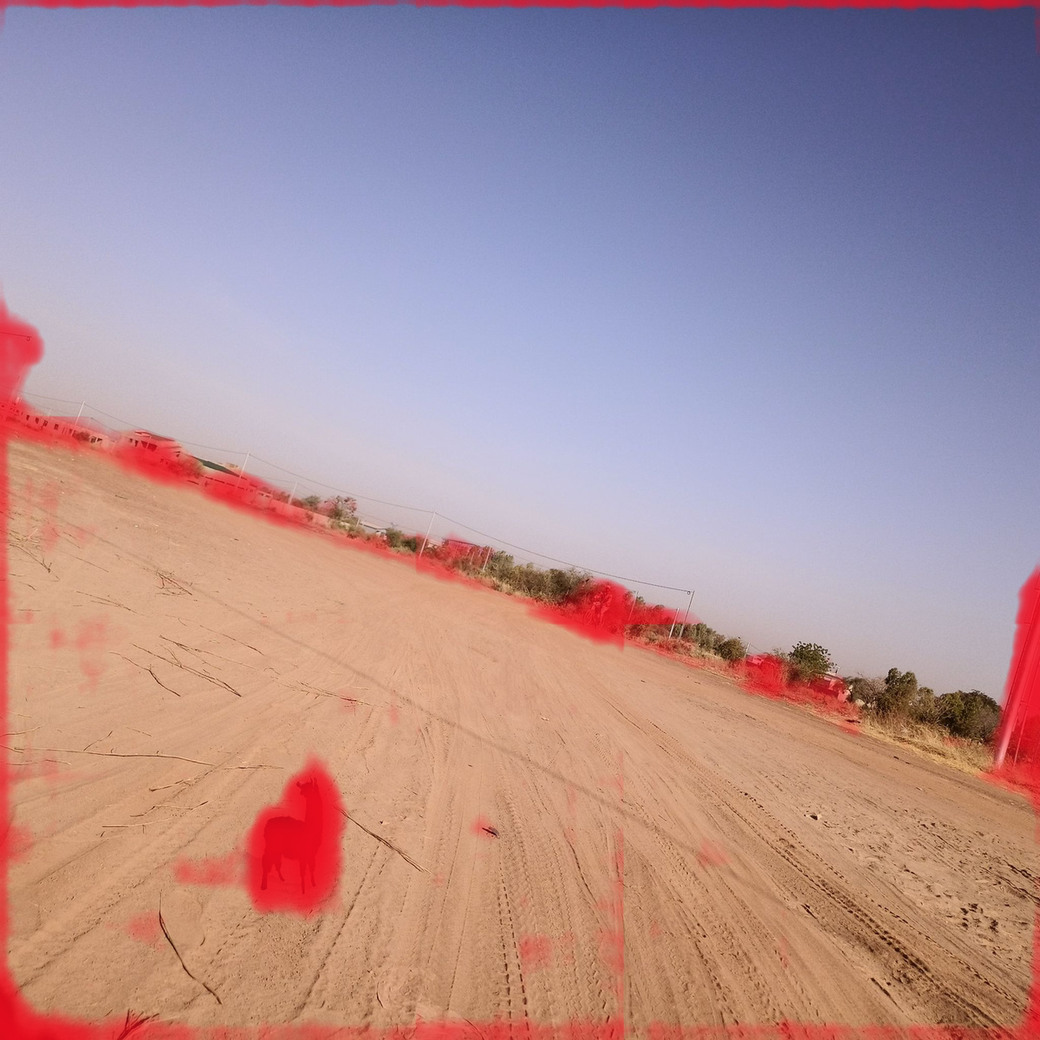}} &
        \raisebox{-.5\height}{\includegraphics[width=.237\textwidth,height=.14\textheight,keepaspectratio]{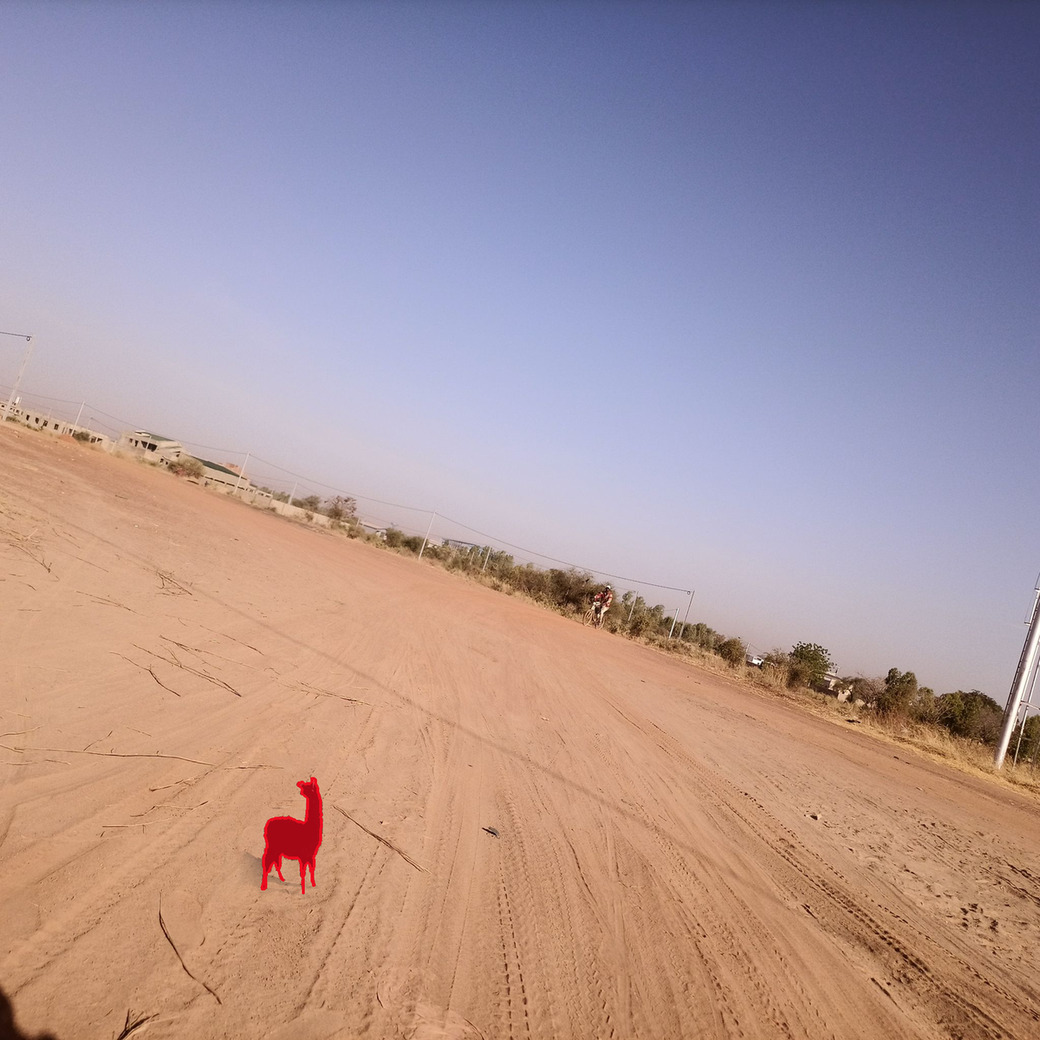}} \\[3pt]%
        \bottomrule
    \end{tabular}
\end{table*}

\begin{table*}[!tp]
    \centering
    \caption{KITTI-POC examples: Red shows high anomaly scores in the prediction columns and annotated anomalies in the ground-truth column.}
    \label{tab:supp_kitti_poc}
    \small
    \begin{tabular}{@{}cccc@{}}
        \suppRoadHeader
        \raisebox{-.5\height}{\includegraphics[width=.237\textwidth,height=.14\textheight,keepaspectratio]{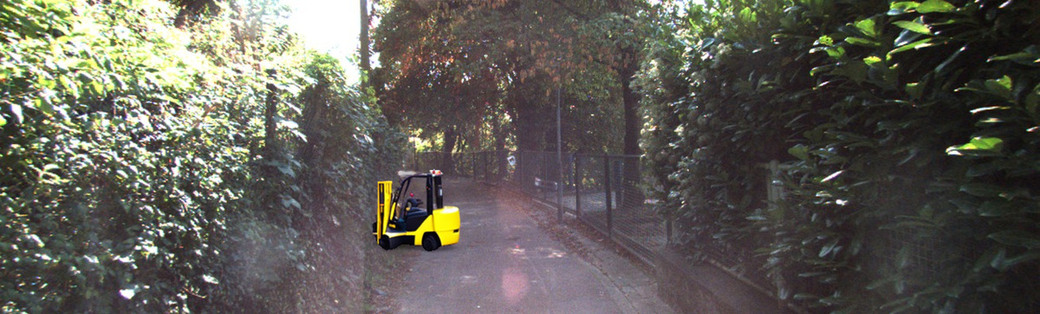}} &
        \raisebox{-.5\height}{\includegraphics[width=.237\textwidth,height=.14\textheight,keepaspectratio]{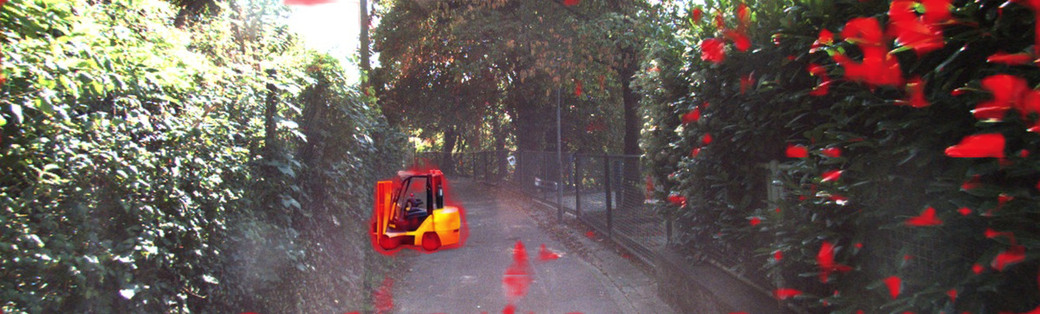}} &
        \raisebox{-.5\height}{\includegraphics[width=.237\textwidth,height=.14\textheight,keepaspectratio]{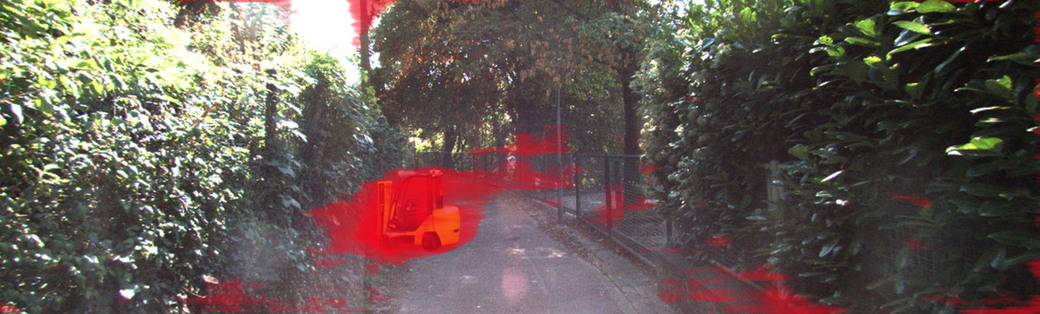}} &
        \raisebox{-.5\height}{\includegraphics[width=.237\textwidth,height=.14\textheight,keepaspectratio]{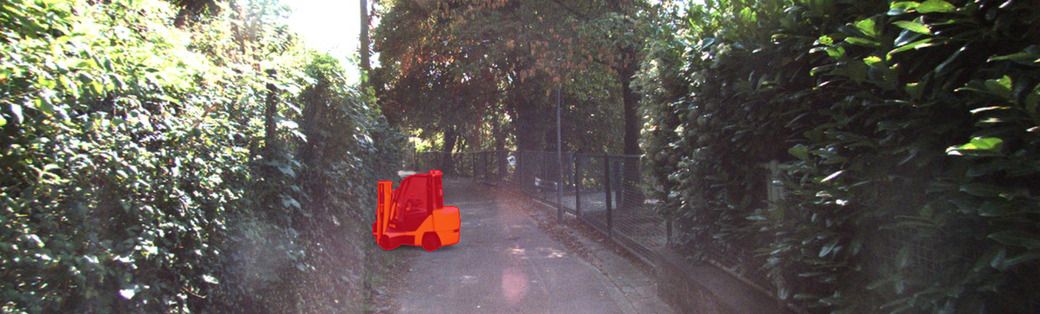}} \\[3pt]%
        \raisebox{-.5\height}{\includegraphics[width=.237\textwidth,height=.14\textheight,keepaspectratio]{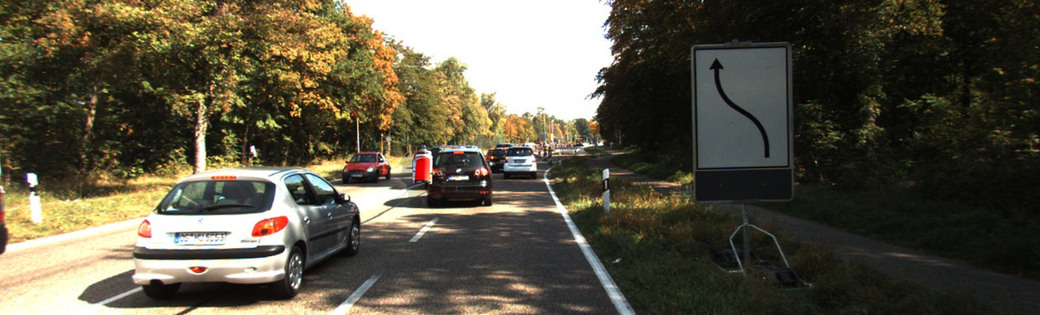}} &
        \raisebox{-.5\height}{\includegraphics[width=.237\textwidth,height=.14\textheight,keepaspectratio]{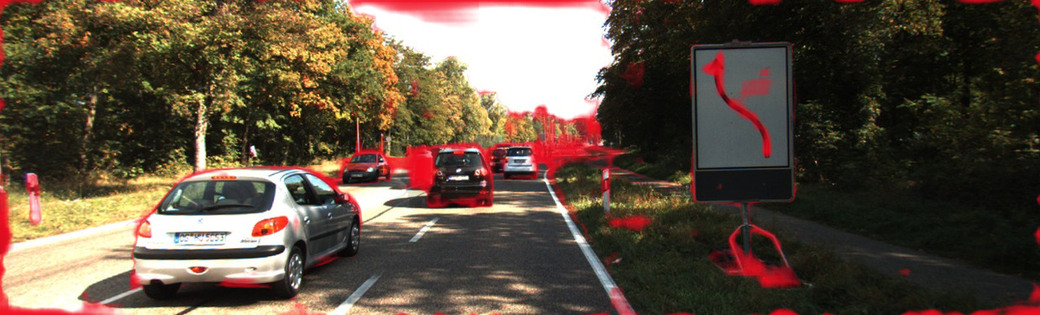}} &
        \raisebox{-.5\height}{\includegraphics[width=.237\textwidth,height=.14\textheight,keepaspectratio]{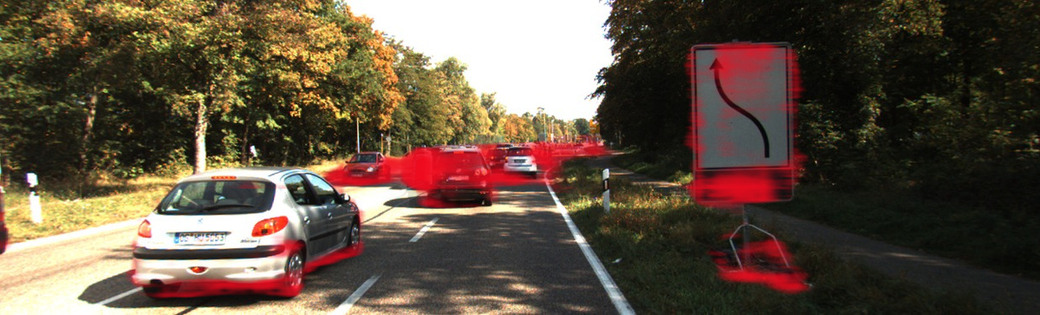}} &
        \raisebox{-.5\height}{\includegraphics[width=.237\textwidth,height=.14\textheight,keepaspectratio]{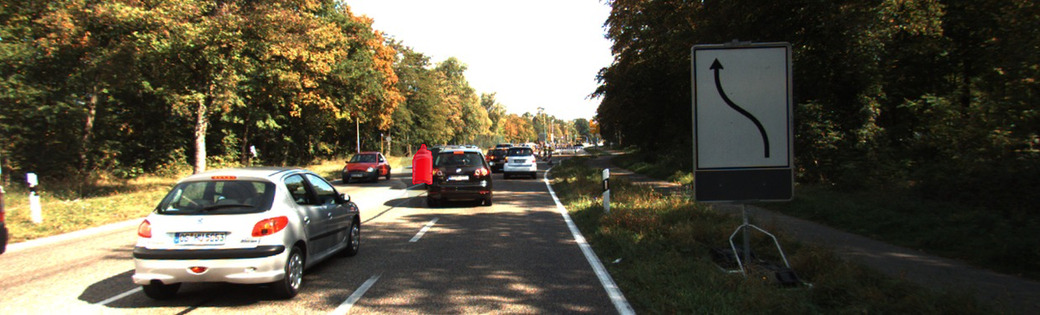}} \\[3pt]%
        \raisebox{-.5\height}{\includegraphics[width=.237\textwidth,height=.14\textheight,keepaspectratio]{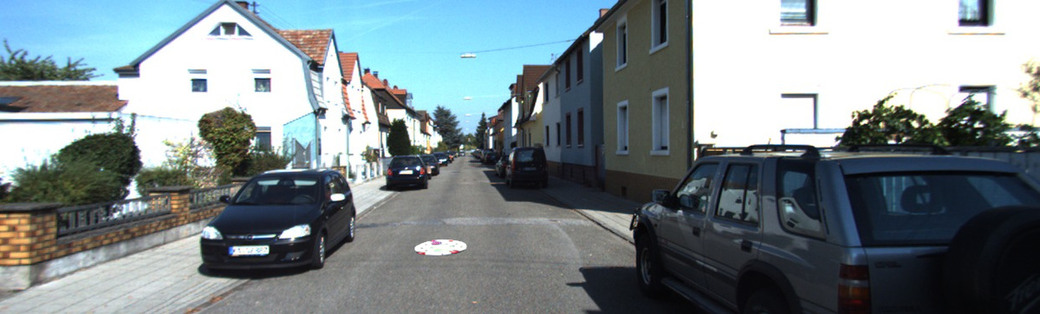}} &
        \raisebox{-.5\height}{\includegraphics[width=.237\textwidth,height=.14\textheight,keepaspectratio]{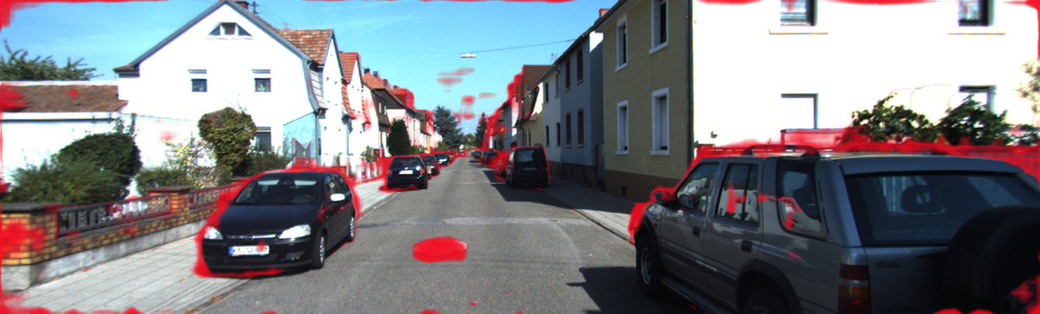}} &
        \raisebox{-.5\height}{\includegraphics[width=.237\textwidth,height=.14\textheight,keepaspectratio]{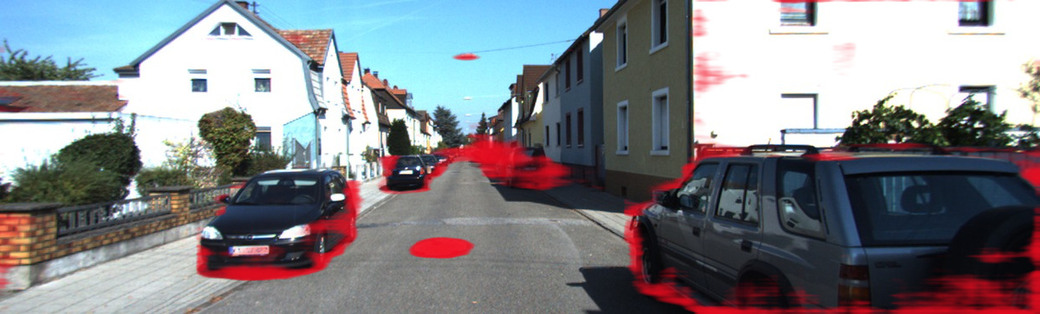}} &
        \raisebox{-.5\height}{\includegraphics[width=.237\textwidth,height=.14\textheight,keepaspectratio]{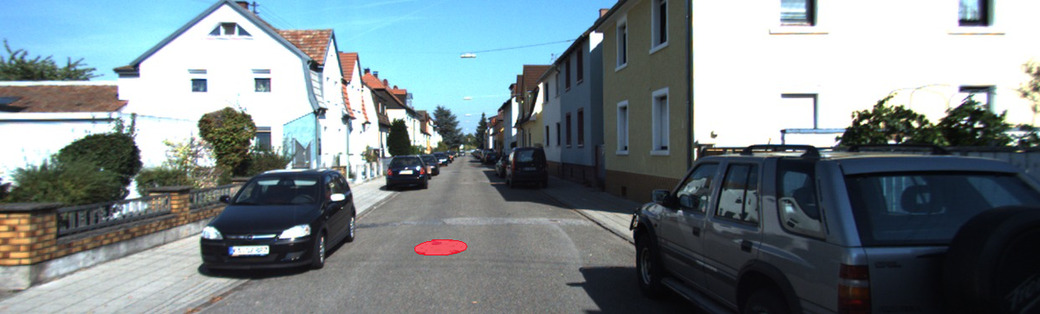}} \\[3pt]%
        \raisebox{-.5\height}{\includegraphics[width=.237\textwidth,height=.14\textheight,keepaspectratio]{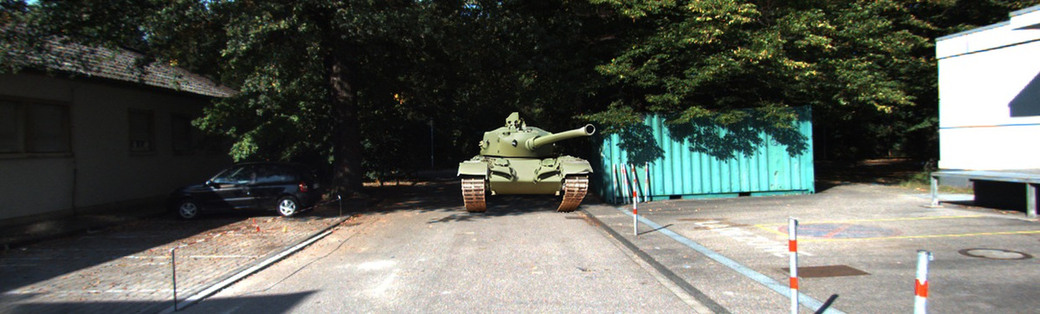}} &
        \raisebox{-.5\height}{\includegraphics[width=.237\textwidth,height=.14\textheight,keepaspectratio]{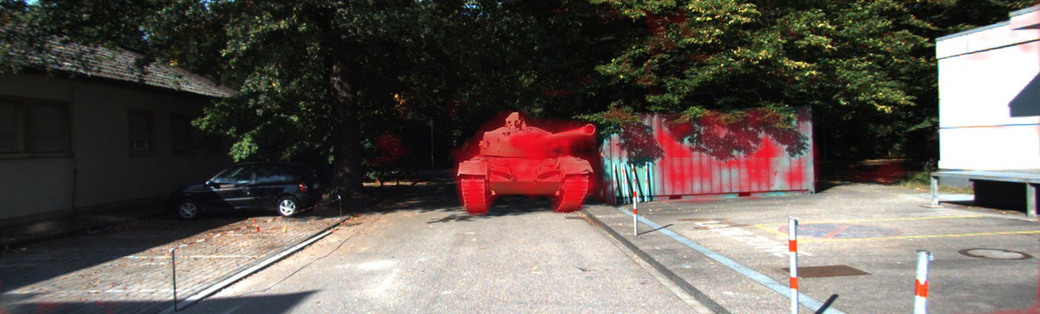}} &
        \raisebox{-.5\height}{\includegraphics[width=.237\textwidth,height=.14\textheight,keepaspectratio]{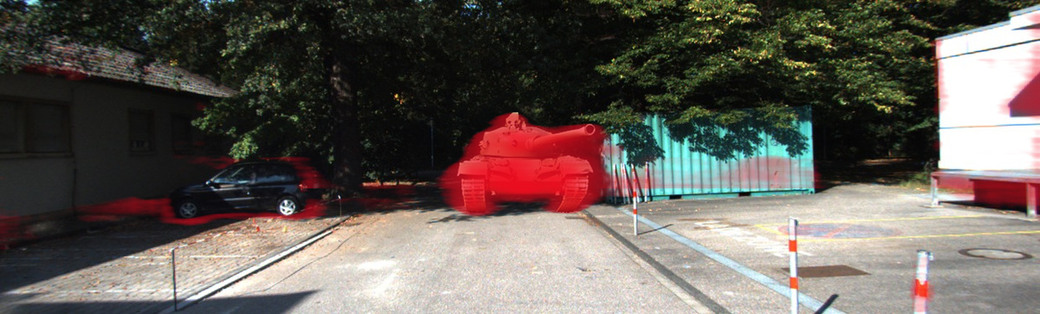}} &
        \raisebox{-.5\height}{\includegraphics[width=.237\textwidth,height=.14\textheight,keepaspectratio]{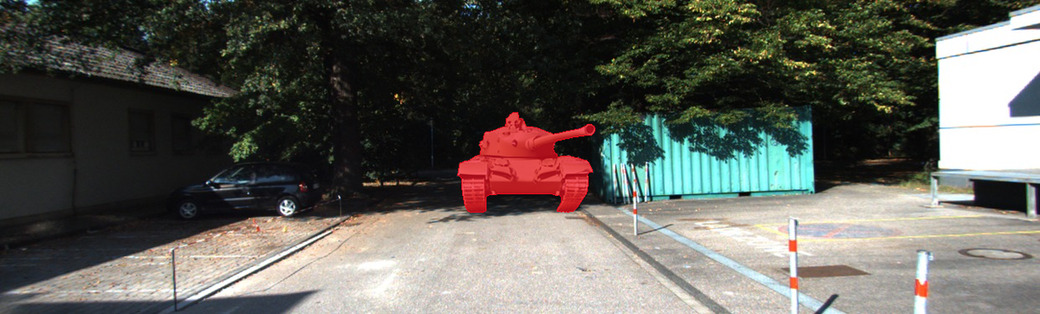}} \\[3pt]%
        \raisebox{-.5\height}{\includegraphics[width=.237\textwidth,height=.14\textheight,keepaspectratio]{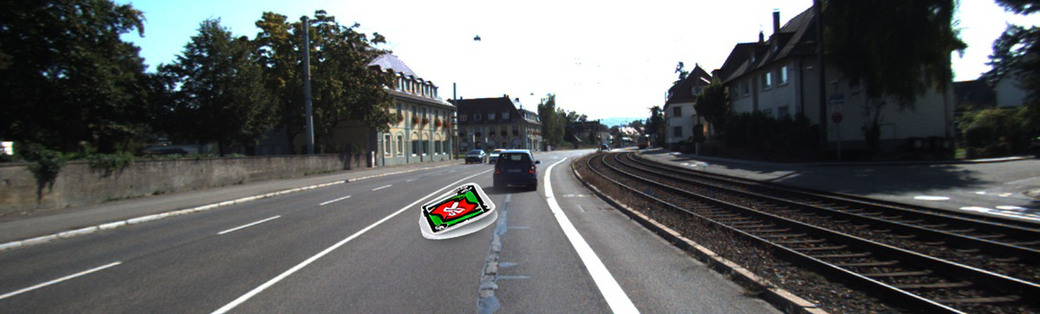}} &
        \raisebox{-.5\height}{\includegraphics[width=.237\textwidth,height=.14\textheight,keepaspectratio]{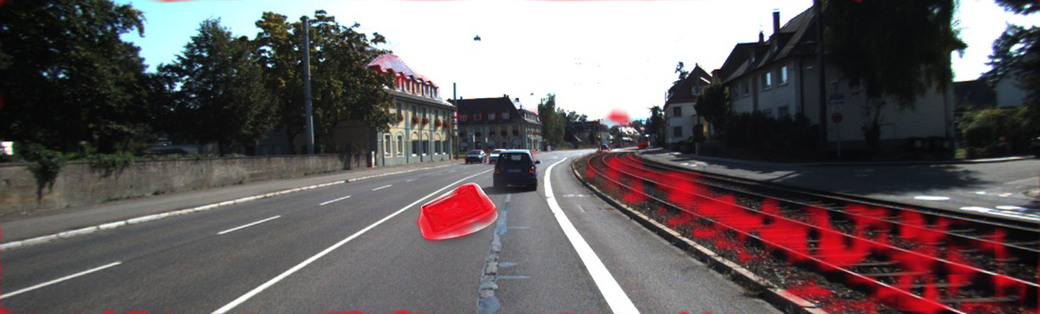}} &
        \raisebox{-.5\height}{\includegraphics[width=.237\textwidth,height=.14\textheight,keepaspectratio]{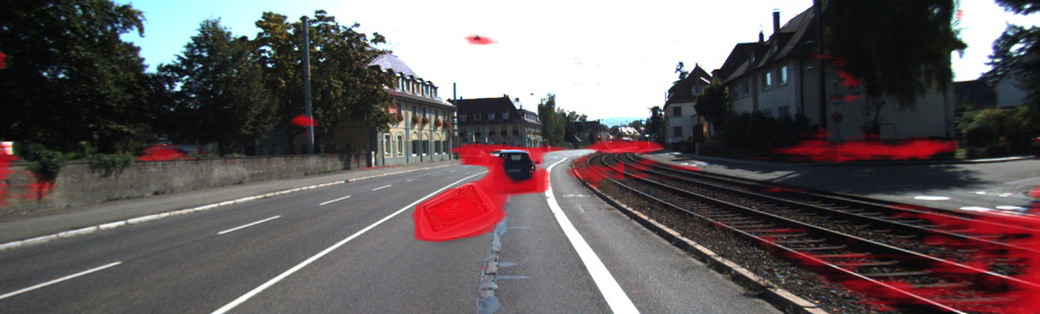}} &
        \raisebox{-.5\height}{\includegraphics[width=.237\textwidth,height=.14\textheight,keepaspectratio]{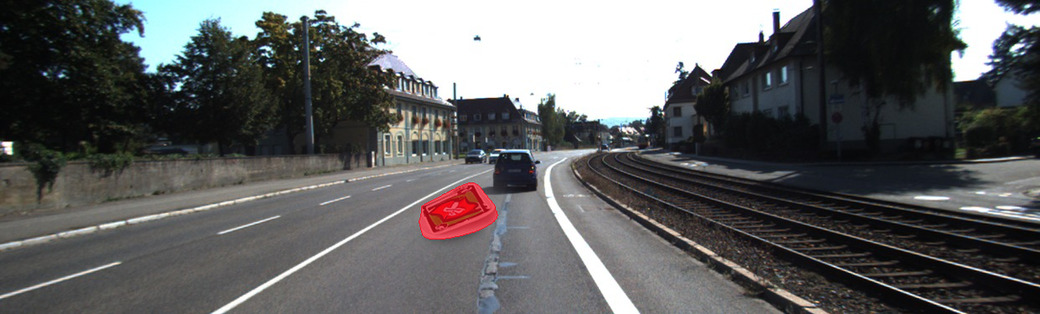}} \\[3pt]%
        \bottomrule
    \end{tabular}
\end{table*}

\begin{table*}[!tp]
    \centering
    \caption{ACDC-POC~\cite{ACDCPOC} examples: Red shows high anomaly scores in the prediction columns and annotated anomalies in the ground-truth column. UEM~\cite{UEM} achieves higher per-image AP than our model on some of these examples, including the mattress on the street.}
    \label{tab:supp_acdc_poc}
    \small
    \begin{tabular}{@{}cccc@{}}
        \suppRoadHeader
        \raisebox{-.5\height}{\includegraphics[width=.237\textwidth,height=.14\textheight,keepaspectratio]{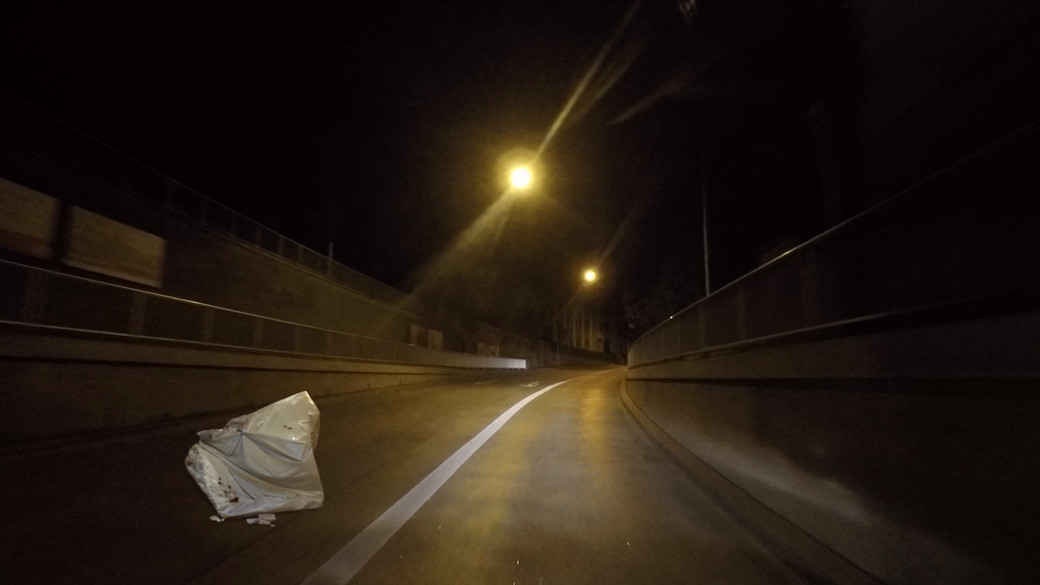}} &
        \raisebox{-.5\height}{\includegraphics[width=.237\textwidth,height=.14\textheight,keepaspectratio]{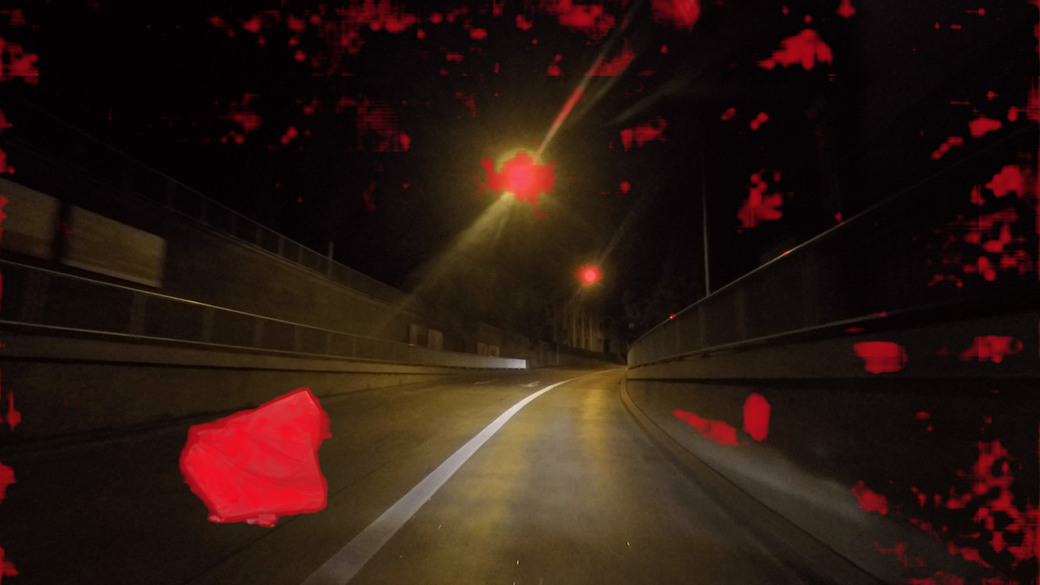}} &
        \raisebox{-.5\height}{\includegraphics[width=.237\textwidth,height=.14\textheight,keepaspectratio]{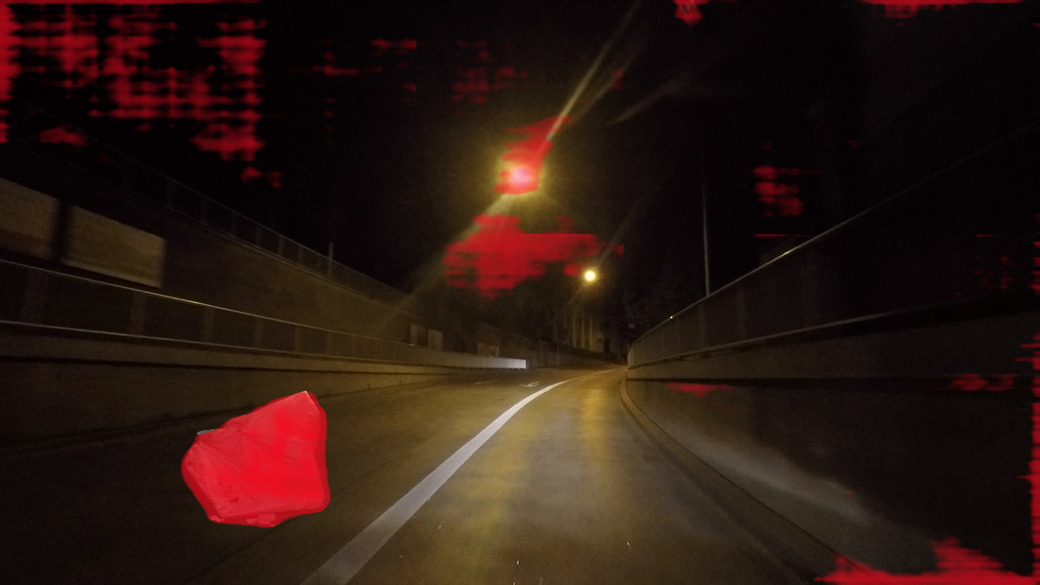}} &
        \raisebox{-.5\height}{\includegraphics[width=.237\textwidth,height=.14\textheight,keepaspectratio]{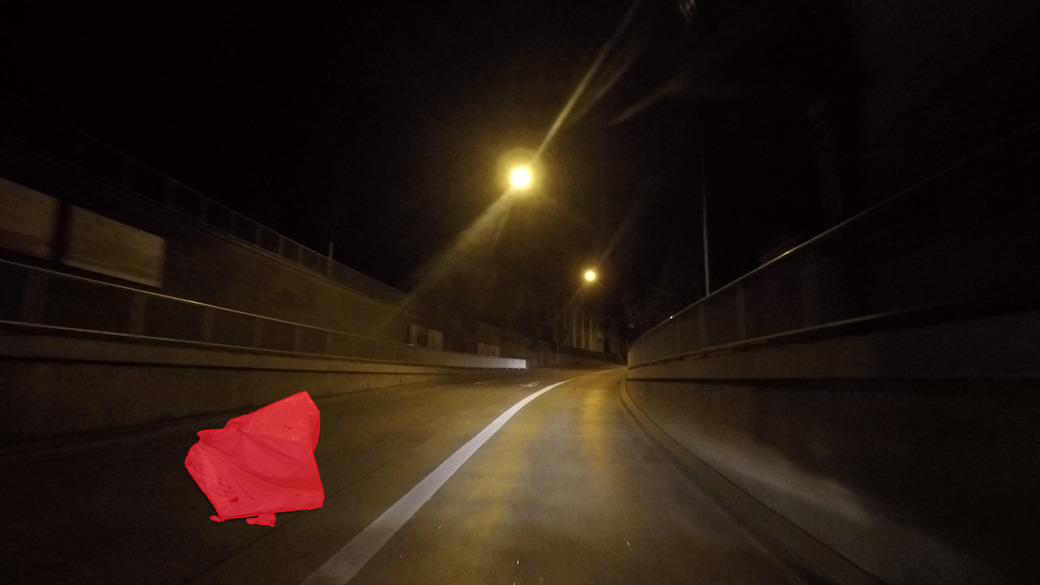}} \\[3pt]%
        \raisebox{-.5\height}{\includegraphics[width=.237\textwidth,height=.14\textheight,keepaspectratio]{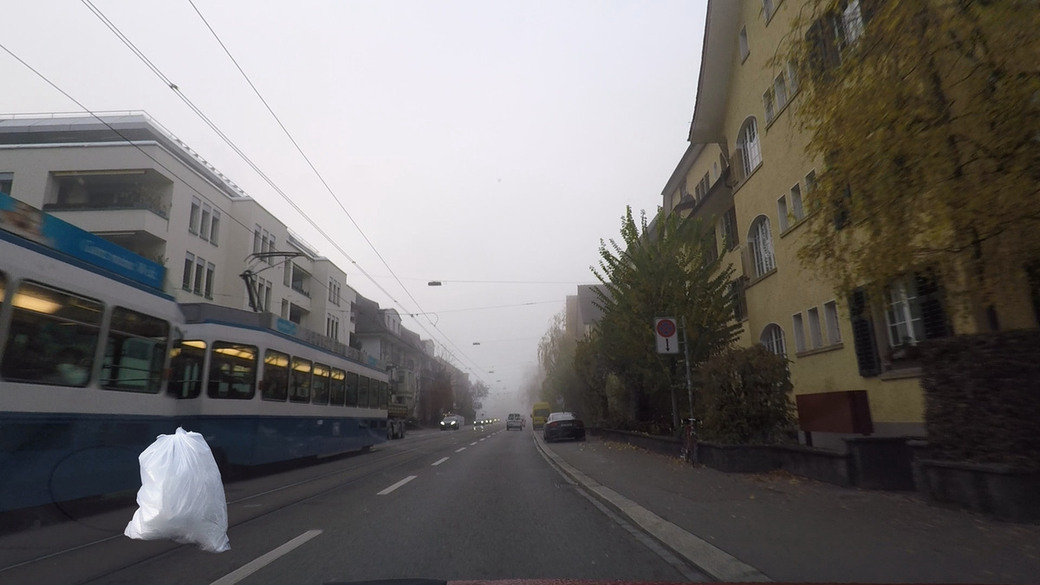}} &
        \raisebox{-.5\height}{\includegraphics[width=.237\textwidth,height=.14\textheight,keepaspectratio]{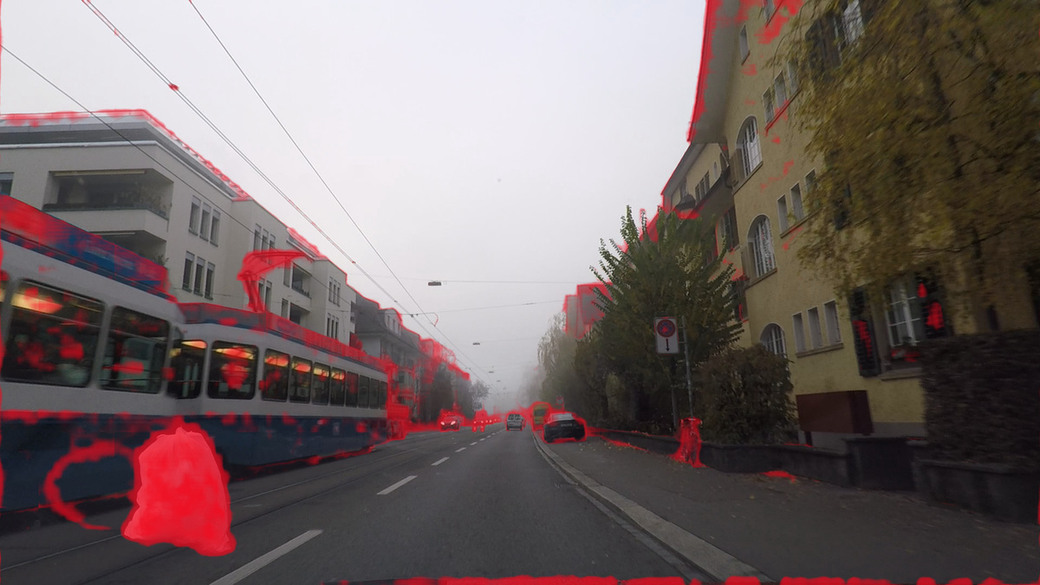}} &
        \raisebox{-.5\height}{\includegraphics[width=.237\textwidth,height=.14\textheight,keepaspectratio]{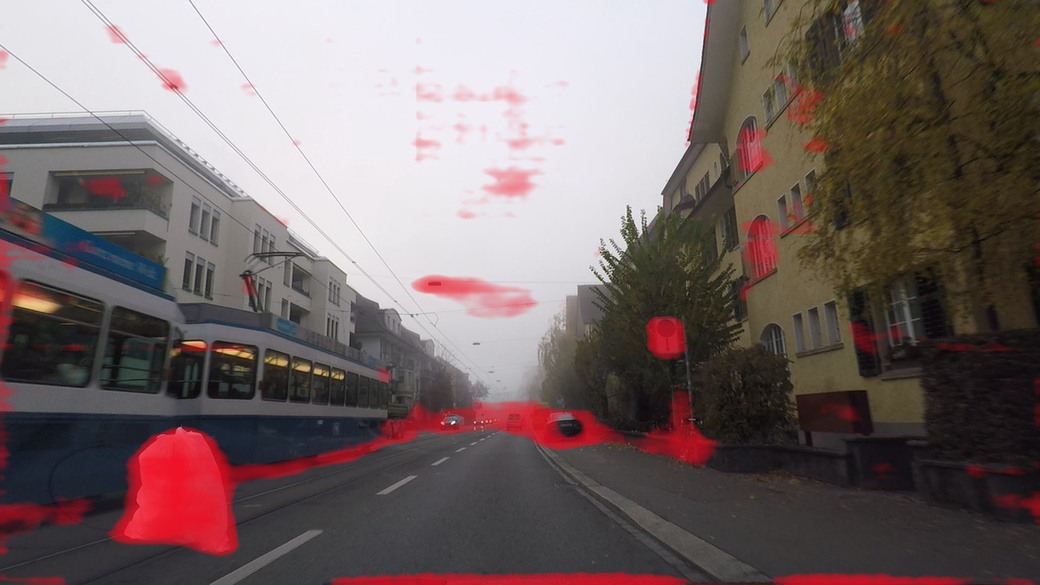}} &
        \raisebox{-.5\height}{\includegraphics[width=.237\textwidth,height=.14\textheight,keepaspectratio]{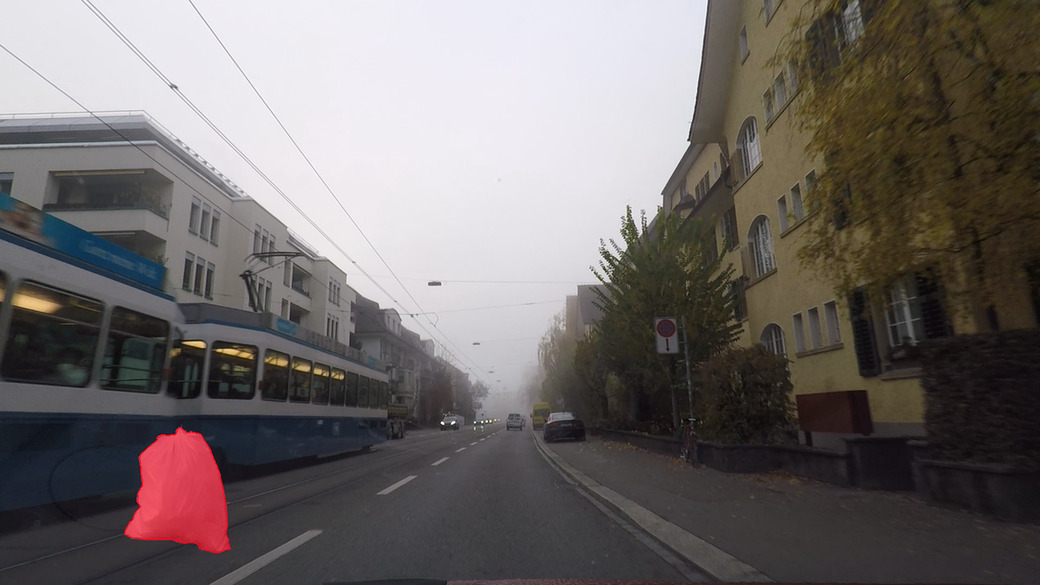}} \\[3pt]%
        \raisebox{-.5\height}{\includegraphics[width=.237\textwidth,height=.14\textheight,keepaspectratio]{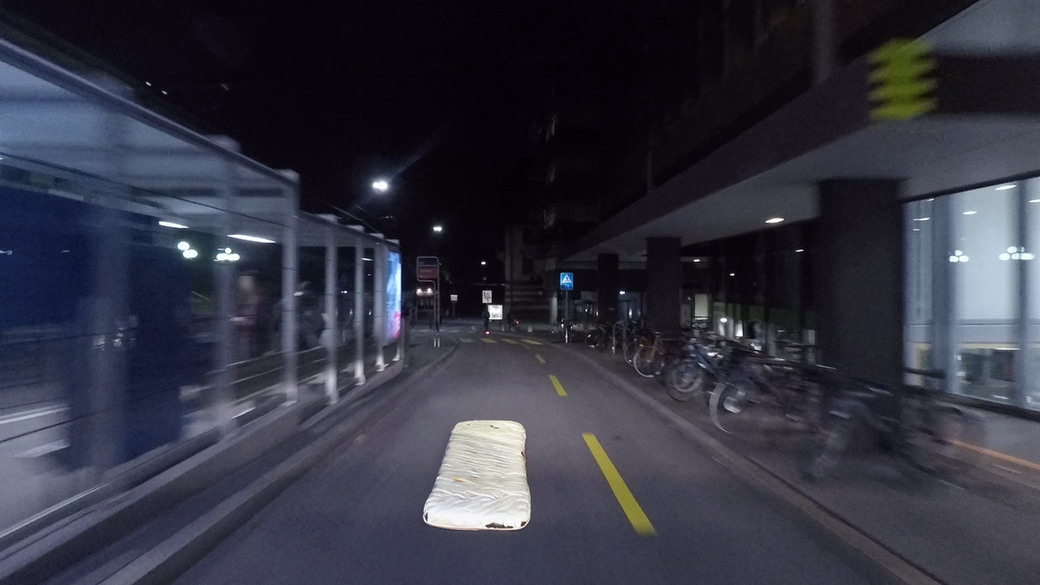}} &
        \raisebox{-.5\height}{\includegraphics[width=.237\textwidth,height=.14\textheight,keepaspectratio]{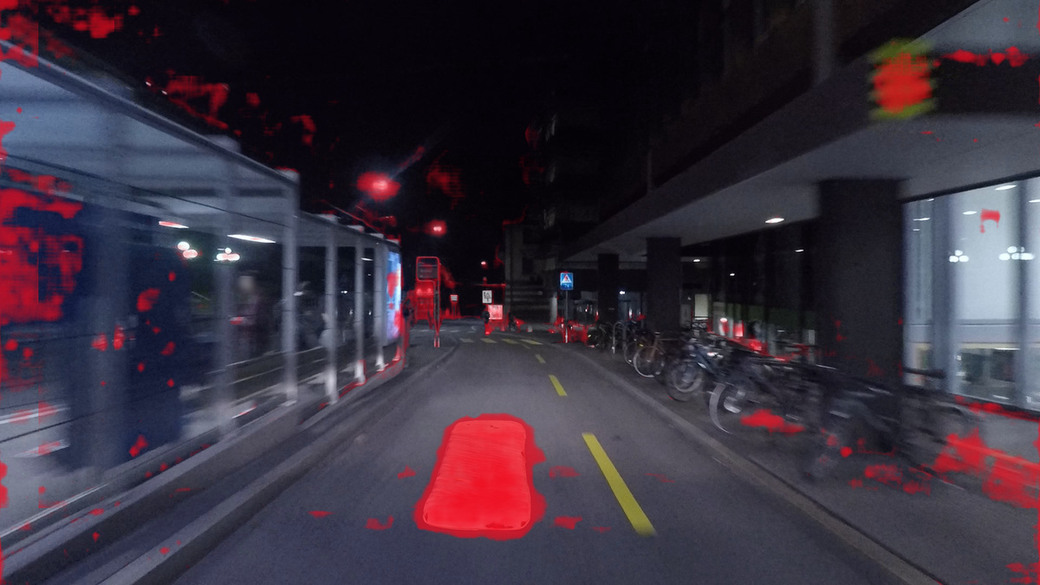}} &
        \raisebox{-.5\height}{\includegraphics[width=.237\textwidth,height=.14\textheight,keepaspectratio]{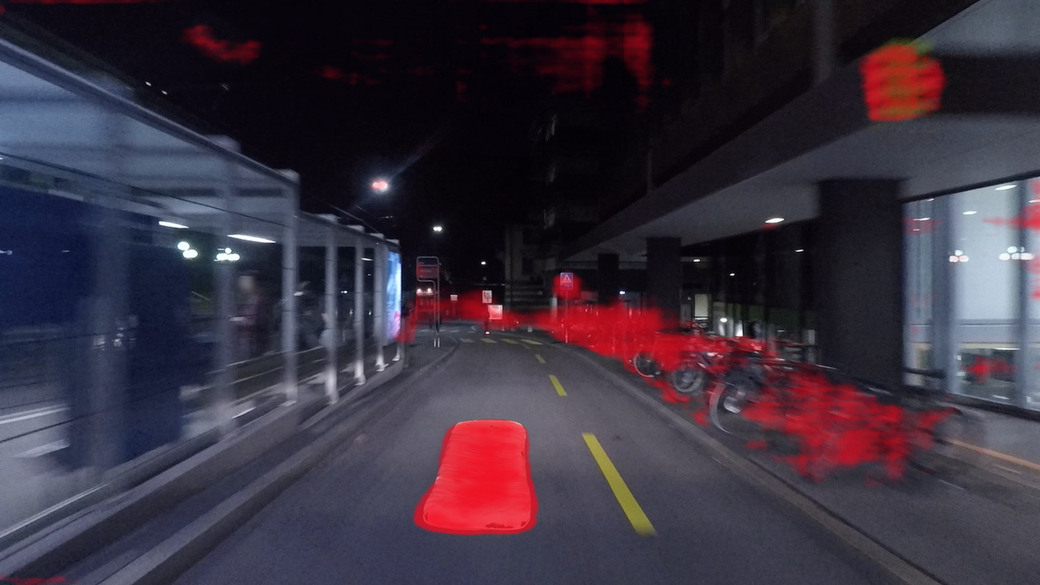}} &
        \raisebox{-.5\height}{\includegraphics[width=.237\textwidth,height=.14\textheight,keepaspectratio]{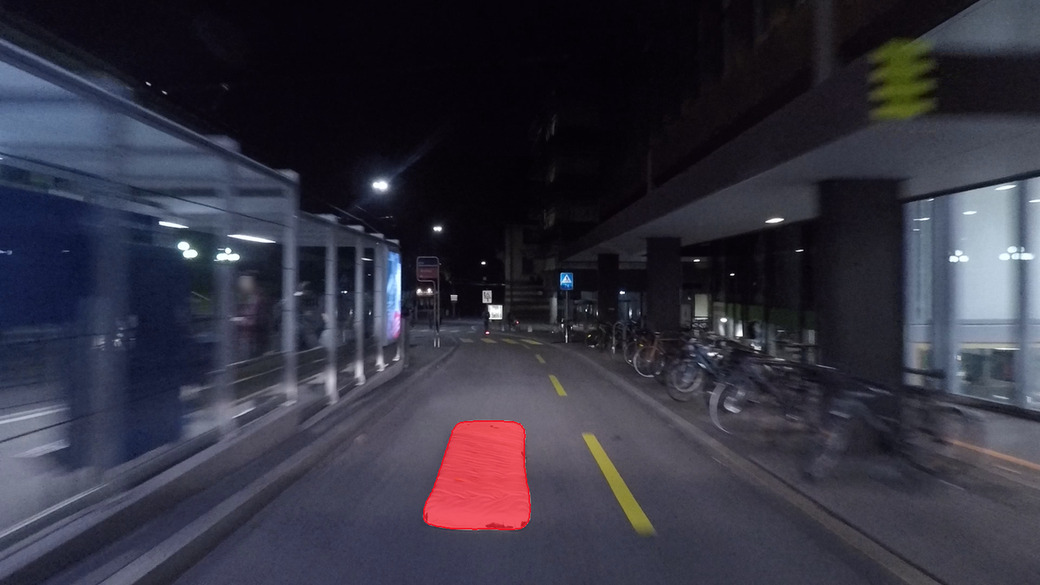}} \\[3pt]%
        \raisebox{-.5\height}{\includegraphics[width=.237\textwidth,height=.14\textheight,keepaspectratio]{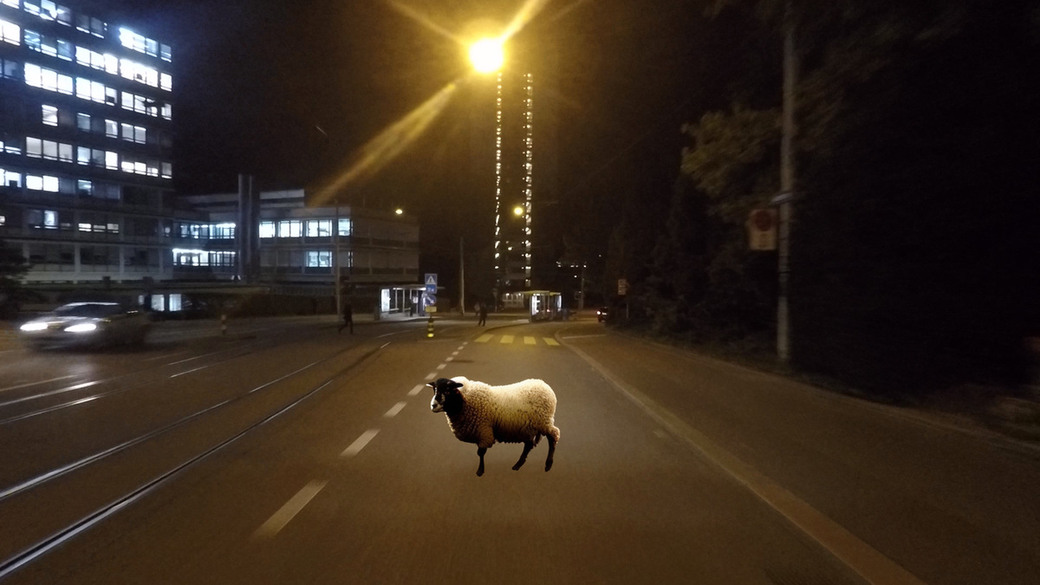}} &
        \raisebox{-.5\height}{\includegraphics[width=.237\textwidth,height=.14\textheight,keepaspectratio]{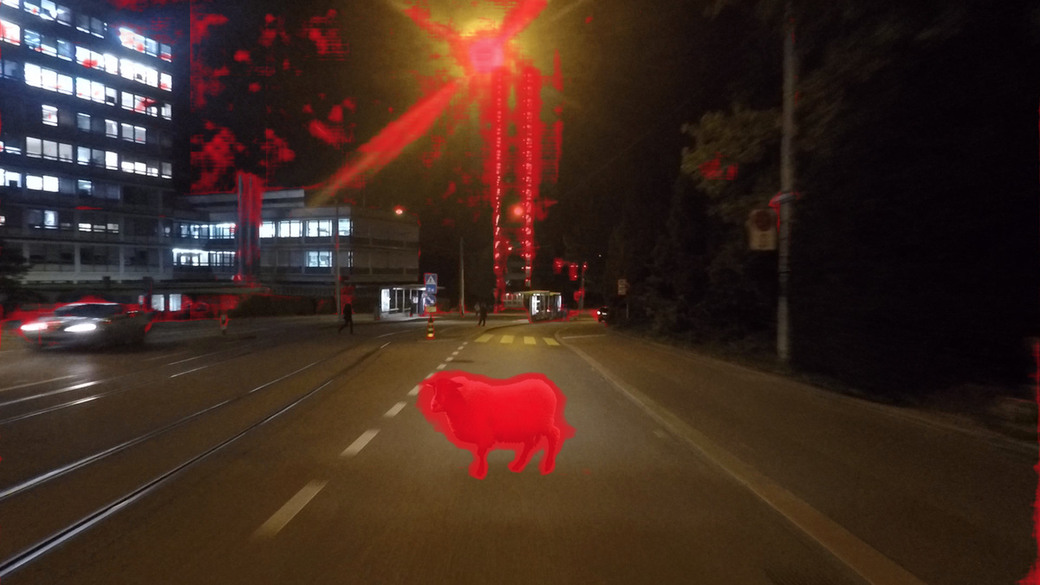}} &
        \raisebox{-.5\height}{\includegraphics[width=.237\textwidth,height=.14\textheight,keepaspectratio]{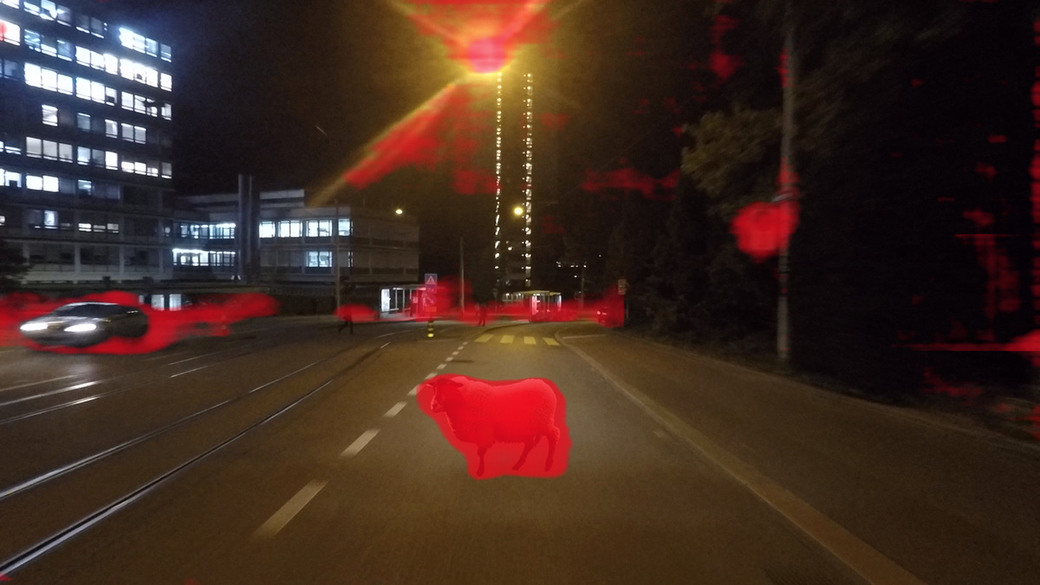}} &
        \raisebox{-.5\height}{\includegraphics[width=.237\textwidth,height=.14\textheight,keepaspectratio]{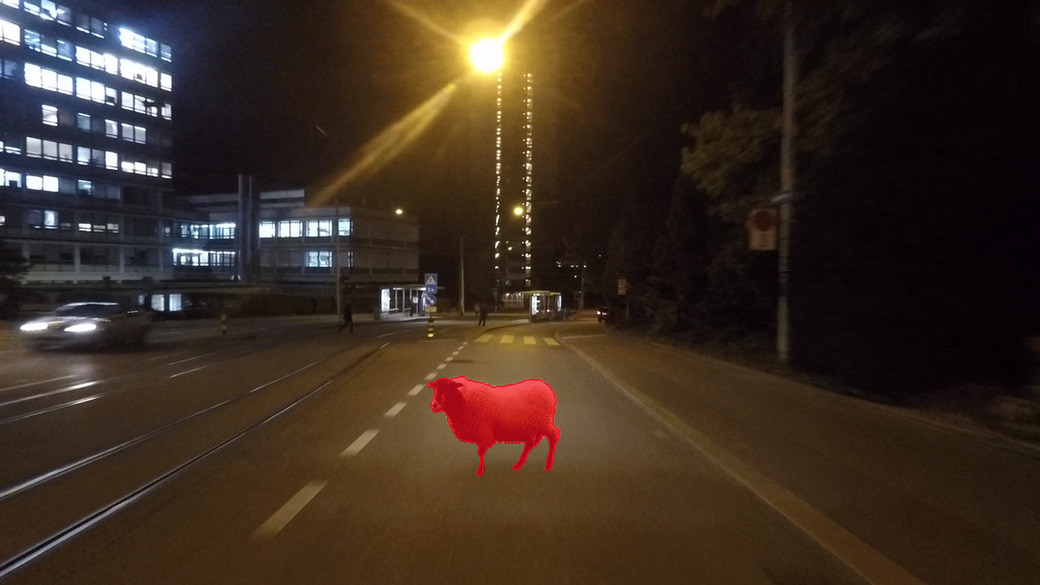}} \\[3pt]%
        \raisebox{-.5\height}{\includegraphics[width=.237\textwidth,height=.14\textheight,keepaspectratio]{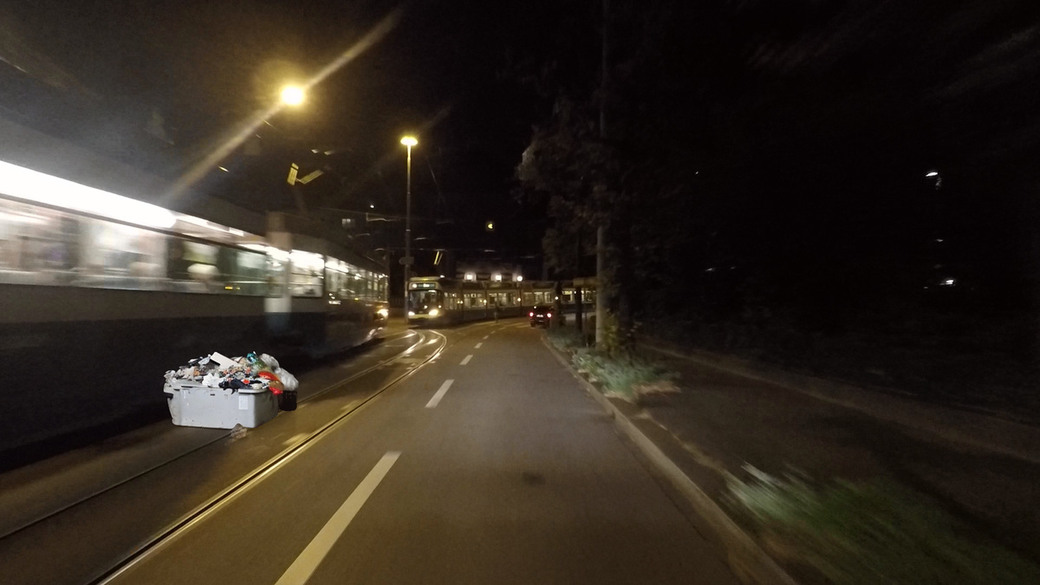}} &
        \raisebox{-.5\height}{\includegraphics[width=.237\textwidth,height=.14\textheight,keepaspectratio]{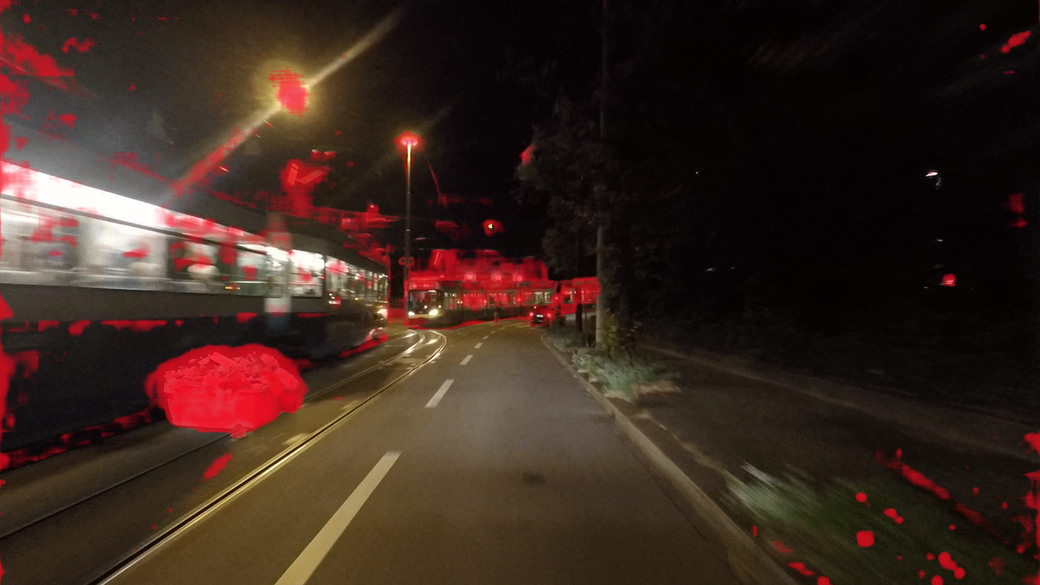}} &
        \raisebox{-.5\height}{\includegraphics[width=.237\textwidth,height=.14\textheight,keepaspectratio]{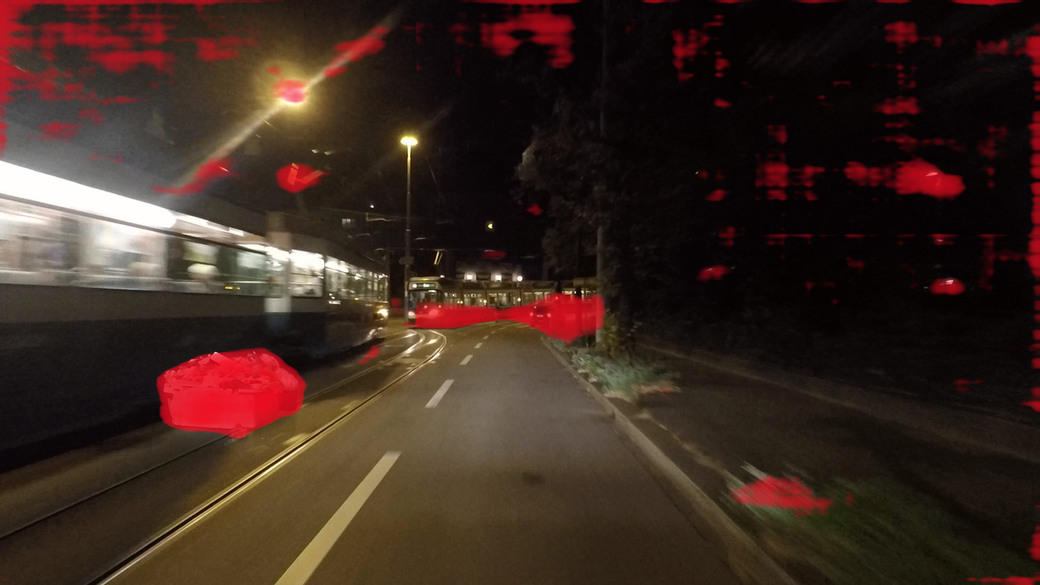}} &
        \raisebox{-.5\height}{\includegraphics[width=.237\textwidth,height=.14\textheight,keepaspectratio]{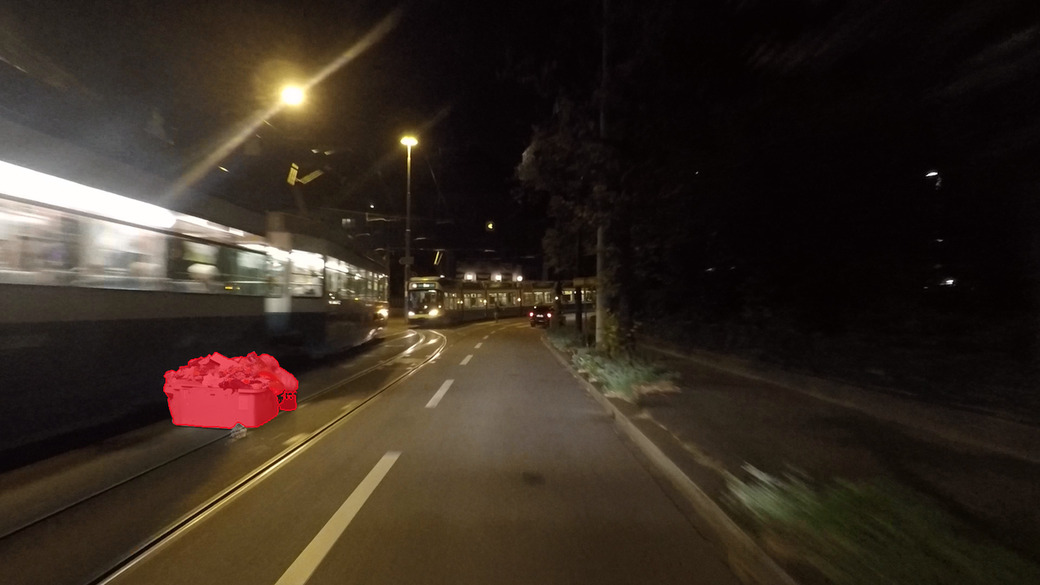}} \\[3pt]%
        \bottomrule
    \end{tabular}
\end{table*}
\endgroup

\clearpage

\clearpage
{\small
\bibliographystyle{ieeenat_fullname}
\bibliography{references}
}
\end{document}